%% file: main.tex
\documentclass[10pt,twocolumn,letterpaper]{article}

\usepackage[pagenumbers]{cvpr}

\input{preamble}

\definecolor{cvprblue}{rgb}{0.21,0.49,0.74}
\usepackage[breaklinks,colorlinks,allcolors=cvprblue]{hyperref}
\usepackage{graphicx}
\usepackage{caption}
\usepackage{xspace}
\usepackage{float}

\newcommand{\algname}{ExRaGS\xspace}

\title{ExRaGS: Explaining Radar Observations with Gaussian Splatting for Scene Reconstruction and Synthesis}

\author{Shuocheng Yang, Zikun Xu, Jiahao Wang, Jianqiang Wang\footnotemark[1], Shaobing Xu\thanks{Corresponding authors.\newline Project page: \url{https://yangsc4063.github.io/exrags/}}\\
School of Vehicle and Mobility, Tsinghua University\\
{\tt\small ysc24@mails.tsinghua.edu.cn, \{shaobxu, wjqlws\}@tsinghua.edu.cn}
}

\begin{document}
\maketitle
\input{sec/0_abstract}    
\input{sec/1_introduction}
\input{sec/2_related_works}
\input{sec/3_preliminary}
\input{sec/4_methods}
\input{sec/5_experiments}
\input{sec/6_conclusion}

\section*{LLM Usage Statement}
We used OpenAI ChatGPT and Codex to assist with code development and debugging, manuscript drafting and revision and literature search.
All AI-assisted outputs were manually verified and refined by the authors, and we take full responsibility for all code, text, figures, and experimental results in this paper.

{
    \small
    \bibliographystyle{ieeenat_fullname}
    \bibliography{main}
}

% Include the supplementary material after the references.
\input{sec/X_suppl}

\end{document}

%% file: preamble.tex
\usepackage{booktabs,multirow,colortbl}

%% file: sec/0_abstract.tex
\begin{abstract}
Scene reconstruction and novel view synthesis enable realistic sensor simulation for autonomous driving, where radar is particularly valuable for its robustness in adverse weather. However, building a reusable radar scene representation is challenging because raw measurements entangle static scene geometry with imaging effects, including motion distortion and structured artifacts. We introduce \algname, an end-to-end Gaussian splatting framework that explains radar observations through a unified forward model of direct-return formation and structured artifact generation. Our differentiable beamwise Gaussian rasterizer accounts for intra-scan motion and FMCW range shifts, allowing a shared scene geometry to explain direct returns across varying acquisition conditions. Within each beam, we model receiver saturation and repeated echoes from the same projected Gaussians via artifact propensities, linking artifact patterns to persistent scene sources rather than absorbing them into the underlying geometry. On Boreas and Oxford Radar RobotCar, \algname achieves state-of-the-art performance in both held-out view synthesis and geometric reconstruction, and improves PSNR by $2.17$ and $2.28\,\text{dB}$ over RadarSplat, respectively, when revisiting scenes without further optimization. Evaluations on our real-world recordings further validate consistent scene-level map reuse across distinct trajectories and driving speeds.
\end{abstract}

%% file: sec/1_introduction.tex
\section{Introduction}
\label{sec:intro}

\begin{figure}[t]
    \centering
    \includegraphics[width=\columnwidth]{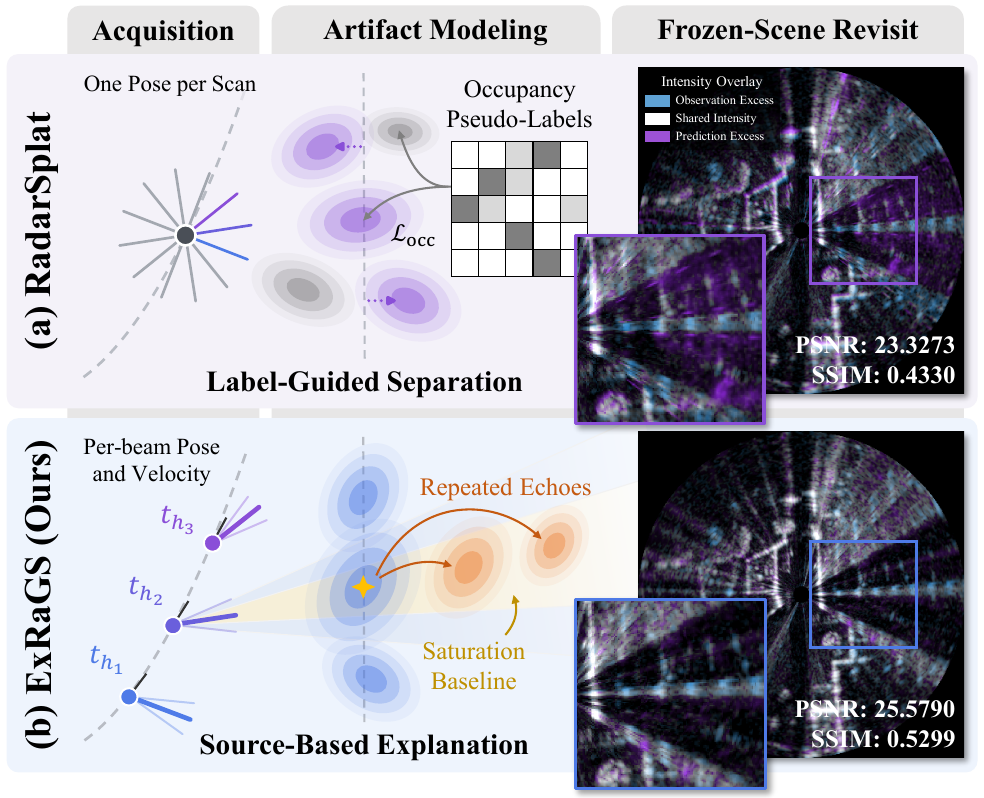}
    \caption{\textbf{Comparison of Radar Scene Reconstruction Frameworks.}
    (a) RadarSplat assumes a single pose per scan and relies on external occupancy pseudo-labels to separate scene returns from noise.
    (b) \algname jointly explains direct returns and structured artifacts from shared Gaussian sources under beamwise acquisition conditions, enabling faithful revisit synthesis with frozen scene and artifact-source parameters.}
    \label{fig:teaser}
\end{figure}

Realistic sensor simulation is essential for safely developing and evaluating autonomous driving systems~\cite{manivasagamLiDARsimRealisticLiDAR2020a,yangUniSimNeuralClosedLoop2023b}.
Reconstructing scenes from recorded sensor data enables observation synthesis along novel trajectories and under unseen acquisition conditions~\cite{tonderskiNeuRADNeuralRendering2024a,zhengLiDAR4DDynamicNeural2024a,hessSplatADRealTimeLidar2025}.
Extending this capability to radar is particularly valuable given its robustness in adverse weather and its complementarity to optical sensors~\cite{bijelicSeeingFogSeeing2020,bortsRadarFieldsFrequencySpace2024}.
Yet, unlike optical measurements, radar observations are strongly governed by imaging effects, so observed responses do not necessarily correspond directly to physical scene structure.
Synthesizing observations from a reusable scene therefore requires explaining how the shared scene produces the measured returns under specific acquisition conditions.

In this work, we focus on mechanically scanning frequency-modulated continuous-wave (FMCW) radar~\cite{bortsRadarFieldsFrequencySpace2024,kungRadarSplatRadarGaussian2025b,zhangRF4DNeuralRadar2026}, which forms a polar image by collecting range profiles as its antenna rotates. 
Modeling this imaging process presents physical challenges at two interconnected levels.
First, \emph{direct scene returns cannot be explained by static scene geometry alone}: continuous ego-motion during the sweep changes each beam's geometric projection, while radial velocity shifts apparent range via FMCW range--Doppler coupling~\cite{burnettWeNeedCompensate2021a,burnettContinuousTimeRadarInertialLidarInertial2025}. 
Second, \emph{raw radar observations cannot be explained by direct scene returns alone}: strong returns can saturate the receiver to produce an elevated baseline across a beam's range profile~\cite{kungRadarSplatRadarGaussian2025b}, while reflectors with certain shapes and material properties can induce repeated echoes~\cite{zhangScanDenoisingNormal2023a}.
Although existing reconstruction and synthesis methods incorporate radar signal formation and artifact modeling~\cite{bortsRadarFieldsFrequencySpace2024,kungRadarSplatRadarGaussian2025b}, they fail to jointly explain both levels of observation formation from a single shared scene representation.
Without accounting for these coupled formation mechanisms, inverse rendering can bake motion distortions and sensing artifacts into scene geometry and reflectance, compromising both reconstruction quality and synthesis under changed acquisition conditions.

Prior evaluations use held-out frames from the training trajectory~\cite{bortsRadarFieldsFrequencySpace2024,kungRadarSplatRadarGaussian2025b}, where nearby training views and motion states allow local interpolation. This setting cannot fully assess scene reuse under new viewpoints and ego-motion.

We present \algname, an end-to-end scene reconstruction framework that \textbf{Ex}plains \textbf{Ra}dar observations with \textbf{G}aussian \textbf{S}platting through a unified forward model of direct-return formation and structured-artifact generation~(\cref{fig:teaser}).
Specifically, we design a differentiable beamwise Gaussian rasterizer that conditions projection and FMCW range shifts on each beam's pose, direction, and radial velocity, allowing a shared scene geometry to explain direct returns under different acquisition conditions.
To avoid the prohibitive compute and memory overhead of exhaustive Gaussian--beam pairing, we structure the rasterizer to keep beamwise rendering and training tractable.
From the same projected Gaussians, we generate saturation-like baselines and repeated echoes using each Gaussian's direct-return contribution and learned artifact propensities, linking artifact patterns to persistent scene sources.
We fit the combined direct and artifact predictions to raw polar radar intensities and use gradient constraints and regularization to prevent sensing effects from corrupting scene geometry. Unlike RadarSplat~\cite{kungRadarSplatRadarGaussian2025b}, our framework requires neither denoising preprocessing nor occupancy pseudo-label supervision.

We evaluate \algname on Boreas~\cite{burnettBoreasMultiseasonAutonomous2023} and Oxford Radar RobotCar~\cite{barnesOxfordRadarRobotCar2020a}, achieving state-of-the-art performance in both held-out view synthesis and geometric reconstruction.
Beyond within-trajectory evaluation, we establish a \emph{frozen-scene revisit} protocol across multi-pass traversals with all scene and artifact-source parameters frozen~(\cref{fig:teaser}, right), where \algname improves PSNR over RadarSplat by $2.17\,\text{dB}$ on Boreas and $2.28\,\text{dB}$ on Oxford. We further scale this evaluation to full scene-level reconstruction on our real-world Nankou recordings, where reusing a single frozen map per scene consistently outperforms prior art across distinct trajectories and driving speeds.
Our contributions are summarized as follows:
\begin{itemize}
    \item An efficient beamwise Gaussian rasterizer that explains direct-return formation under continuous acquisition motion and FMCW coupling with low computational and memory overhead.
    \item A physically grounded structured-artifact model that explains saturation-like baselines and repeated echoes through shared Gaussian sources, direct-return contributions, and learned artifact propensities.
    \item Extensive experiments demonstrating state-of-the-art held-out synthesis and reconstruction, alongside a frozen-scene revisit protocol and scene-level evaluations on our real-world recordings that validate scene reuse across novel trajectories and speeds without target-view optimization.
\end{itemize}

%% file: sec/2_related_works.tex
\begin{figure*}[t]
    \centering
    \includegraphics[width=\textwidth]{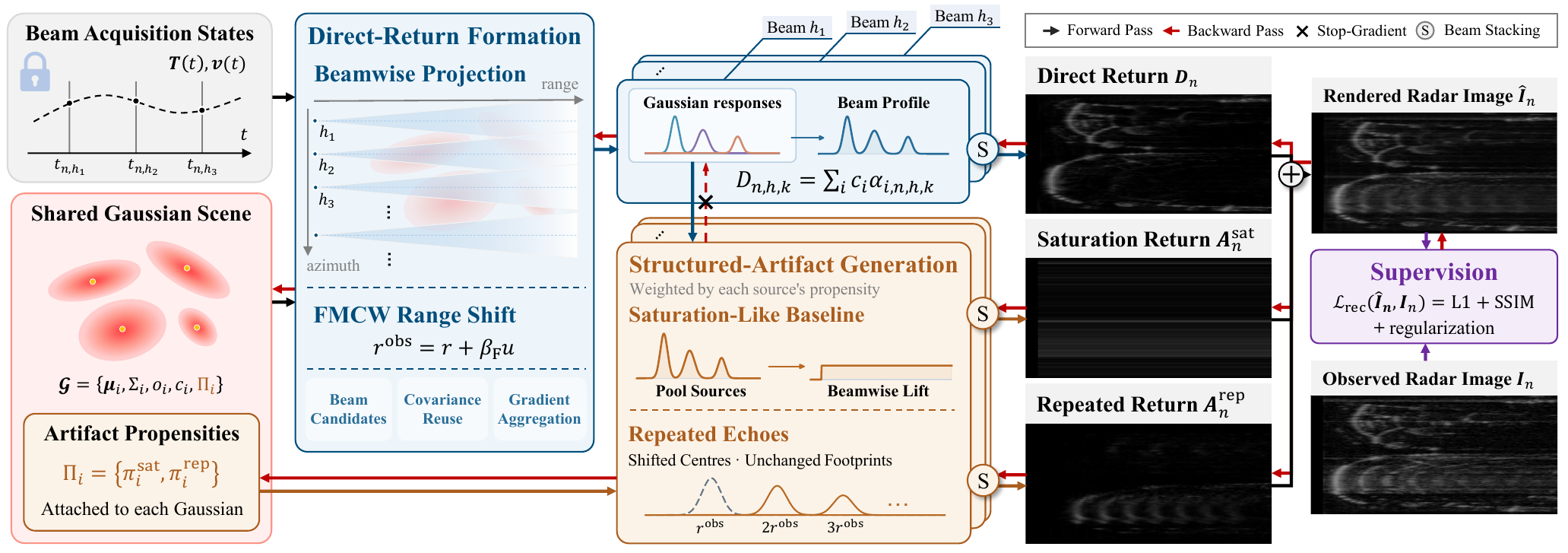}
    \caption{\textbf{Overview of \algname.} Beamwise projection and FMCW range shifts form direct returns from a shared Gaussian scene. The same projected sources generate saturation-like baselines and repeated echoes with learned per-Gaussian propensities. The combined prediction is fitted to raw radar intensities, while gradients through the artifact branches update only the source propensities.}
    \label{fig:overview}
\end{figure*}

\section{Related Work}
\label{sec:related-works}

\subsection{Neural Sensor Simulation}

Neural radiance fields enable differentiable scene reconstruction and novel-view synthesis~\cite{mildenhallNeRFRepresentingScenes2021b}.
Multiresolution hash encodings and Gaussian splatting improve training and rendering efficiency~\cite{mullerInstantNeuralGraphics2022,kerbl3DGaussianSplatting2023d}.
These approaches have been extended to data-driven LiDAR simulation~\cite{manivasagamLiDARsimRealisticLiDAR2020a}, joint camera--LiDAR rendering~\cite{yangUniSimNeuralClosedLoop2023b,tonderskiNeuRADNeuralRendering2024a,hessSplatADRealTimeLidar2025}, and LiDAR view synthesis with sensor-specific return models~\cite{huangNeuralLiDARFields2023,taoLiDARNeRFNovelLiDAR2024,zhouLiDARRTGaussianbasedRay2025}.
Related extensions address dynamic scenes~\cite{zhengLiDAR4DDynamicNeural2024a,wuDynamicLiDARReSimulation2024,yanStreetGaussiansModeling2025} and imaging sonar~\cite{sethuramanSonarSplatNovelView2025}.
Together, these methods show that reusable sensor simulation requires both a scene representation and a modality-specific forward model.

\subsection{Observation Formation Modeling}

Neural reconstruction methods address motion blur~\cite{maDeblurNeRFNeuralRadiance2022,wangBADNeRFBundleAdjusted2023} and rolling-shutter distortion~\cite{liUSBNeRFUnrollingShutter2024,niuRSNeRFNeuralRadiance2025,seiskariGaussianSplattingMove2025} by modeling image formation over the acquisition interval.
LiDAR and radar odometry methods also model sequential acquisition and motion effects~\cite{dellenbachCTICPRealtimeElastic2022a,burnettWeNeedCompensate2021a,burnettContinuousTimeRadarInertialLidarInertial2025}.

Propagation and imaging effects also shape the observed responses.
Inverse-rendering methods disentangle scene structure from appearance factors~\cite{zhangNeRFactorNeuralFactorization2021,martin-bruallaNeRFWildNeural2021}.
NeRFReN decomposes observations into transmitted and reflected components~\cite{guoNeRFReNNeuralRadiance2022a}.
Media-aware reconstruction methods model scattering in fog~\cite{ramazzinaScatterNeRFSeeingFog2023} and attenuation and backscatter underwater~\cite{levySeaThruNeRFNeuralRadiance2023,liWaterSplattingFastUnderwater2025,yangSeaSplatRepresentingUnderwater2025}.
Explicitly modeling these responses helps distinguish scene structure from observation-process effects.

\subsection{Radar Reconstruction and Synthesis}

Radar research spans perception and mapping~\cite{harlowNewWaveRobotics2024a}, physics-based simulation~\cite{hirsenkornRayLaunchingApproach2017,bialerRadSimRealBridgingGap2024a}, and LiDAR-supervised occupancy prediction~\cite{kungRadarOccupancyPrediction2022a}.
Recent work also reconstructs geometry from radio-frequency signals~\cite{luGeRaFNeuralGeometry2025} and combines radar with camera or LiDAR data for neural rendering~\cite{rafidashtiNeuRadarNeuralRadiance2025,bortsCaRaFeCameraRadarRadiance2026,chenRadarSimSimulatingSingleChip2026}.

Among radar-specific inverse-rendering methods, DART~\cite{huangDARTImplicitDoppler2024} reconstructs scenes and synthesizes range--Doppler measurements using sensor pose and velocity.
For mechanically scanning radar, Radar Fields~\cite{bortsRadarFieldsFrequencySpace2024} combines an FMCW forward model with implicit occupancy and reflectance fields. Its distance--frequency mapping assumes zero Doppler shift.
RF4D~\cite{zhangRF4DNeuralRadar2026} models dynamic scenes through time-conditioned fields and scene-flow regularization across adjacent frames.
However, existing formulations do not explicitly model how intra-scan changes in acquisition pose and velocity affect direct returns.

RadarSplat~\cite{kungRadarSplatRadarGaussian2025b}, the method most closely related to ours, introduces Gaussian splatting for radar reconstruction and synthesis. It provides an explicit scene representation that accommodates additional properties.
The method explicitly decomposes radar observations into direct returns, noise, and multipath responses, enabling these components to be rendered separately.
However, its multipath source map is estimated separately and lacks an explicit generative link to the Gaussian contributions that produce direct returns. This separation may limit the fidelity of artifact synthesis when acquisition conditions change.
Its occupancy supervision also relies on noise detection and denoising, adding cumbersome preprocessing and making geometry learning dependent on the accuracy of the resulting pseudo-labels.

%% file: sec/3_preliminary.tex
\section{Preliminaries}
\label{sec:preliminary}

A mechanically scanning frequency-modulated continuous-wave (FMCW) radar acquires a range profile at each sampled antenna azimuth.
The transmit frequency is swept over time, and mixing the received echo with the transmitted signal yields a beat signal whose spectrum encodes target range~\cite{bortsRadarFieldsFrequencySpace2024}.
Stacking these sequentially acquired profiles over one rotation yields a polar image $I\in\mathbb{R}^{H\times W}$, as shown in \cref{fig:overview}.
Here, $H$ and $W$ denote the numbers of azimuth beams and range bins, respectively.
Each entry records the sensor-processed return intensity at a sampled azimuth and apparent range.

Because a mechanical scan collects beam profiles over a finite rotation period, ego-motion changes the acquisition geometry.
Our trajectory analysis shows an average sensor displacement of $2.10$~m per $0.25$~s scan, causing noticeable geometric distortion when all beams are interpreted from a single pose. Moreover, with an FMCW range--Doppler coupling coefficient of $0.049$~s~\cite{burnettWeNeedCompensate2021a}, the recorded velocities induce a mean absolute shift of 0.26~m in apparent range across beams, equivalent to approximately 4.4 range bins. These kinematic effects are substantial at the radar's sampling scale.
Aside from direct scene geometry, measured profiles also contain structured responses associated with scene reflectors. Strong reflections saturate the receiver, elevating the baseline across a beam's range profile~\cite{kungRadarSplatRadarGaussian2025b}.
Multipath propagation can produce secondary echoes at larger apparent ranges~\cite{yangNoiseRemovalFMCW2023,zhangScanDenoisingNormal2023a}. \Cref{fig:return_decomposition} illustrates the decomposition of beam profiles into direct returns and artifacts.

%% file: sec/4_methods.tex
\section{Method}
\label{sec:methods}

\subsection{Problem Formulation}
\label{subsec:problem_formulation}

Given $N$ polar radar scans $\{I_n\}_{n=1}^{N}$, we aim to reconstruct a shared static scene representation that explains the recorded observations and supports synthesis under new acquisition conditions.
The $h$-th beam of scan $n$ is acquired at timestamp $t_{n,h}$ and azimuth $\theta_{n,h}$.
Querying the supplied trajectory at $t_{n,h}$ yields the radar pose $T(t_{n,h})$ and velocity $\mathbf v(t_{n,h})$, which together define the fixed per-beam acquisition state $\mathbf a_{n,h}=(T(t_{n,h}),\theta_{n,h},\mathbf v(t_{n,h}))$.

We represent the scene as a set of Gaussians $\mathcal G=\{(\boldsymbol\mu_i,\Sigma_i,o_i,c_i)\}_{i=1}^{N_G}$, where $\boldsymbol\mu_i$, $\Sigma_i$, $o_i$, and $c_i$ denote position, covariance, opacity, and direct-return intensity, respectively.
Each Gaussian additionally carries saturation and repeat source propensities, collected in $\Pi=\{(\pi_i^{\mathrm{sat}},\pi_i^{\mathrm{rep}})\}_{i=1}^{N_G}$.

Conditioned on the acquisition state, our forward model predicts each beam's range profile as
\begin{equation}
    \begin{aligned}
        \widehat{\mathbf I}_{n,h}
        &= \mathcal S(\mathcal G,\Pi;\mathbf a_{n,h}) \\
        &= \mathbf D_{n,h}
        + \mathbf A^{\mathrm{sat}}_{n,h}
        + \mathbf A^{\mathrm{rep}}_{n,h},
    \end{aligned}
    \label{eq:beam_observation}
\end{equation}
where the three terms denote direct returns, a saturation-like baseline, and repeated echoes, respectively. We jointly learn $(\mathcal G,\Pi)$ from raw radar intensities.

\subsection{Direct-Return Formation}
\label{subsec:direct_return_formation}

We form direct returns by projecting the shared Gaussian scene under each beam's acquisition state. 
Following Gaussian splatting~\cite{kerbl3DGaussianSplatting2023d,kungRadarSplatRadarGaussian2025b}, we transform Gaussian $i$ into the radar frame using $T(t_{n,h})$ and linearize the Cartesian-to-polar map about its transformed center. This yields the geometric range $r_{i,n,h}$ and azimuth $\varphi_{i,n,h}$, together with a projected covariance $C_{i,n,h}$ expressed in range--azimuth bin coordinates. Radar motion therefore changes a Gaussian's projected center and footprint across beams within the same scan.

Beyond the geometric projection, sensor motion shifts apparent range through FMCW range--Doppler coupling~\cite{burnettWeNeedCompensate2021a}. For a static scene, let $\mathbf d_{n,h}=(\cos\theta_{n,h},\sin\theta_{n,h})^{\top}$ denote the beam direction and $\mathbf v(t_{n,h})$ the radar velocity. Both are expressed in the radar frame.
The resulting per-beam range rate and apparent range of Gaussian $i$ are
\begin{equation}
    \begin{aligned}
        u_{n,h} &= -\mathbf d_{n,h}^{\top}\mathbf v(t_{n,h}), \\
        r^{\mathrm{obs}}_{i,n,h}
        &= r_{i,n,h}+\beta_{\mathrm F}u_{n,h},
    \end{aligned}
    \label{eq:beam_doppler_shift}
\end{equation}
where $u_{n,h}>0$ denotes increasing range and $\beta_{\mathrm F}$ is a fixed coupling coefficient. This beamwise offset shifts the projected range centers while retaining their geometric azimuths and covariances.
The coupling coefficient and derivation are detailed in the supplementary material (\cref{subsec:supp_fmcw_range_shift}).

At range bin $k\in\{0,\ldots,W-1\}$ of beam $h$, the Gaussian response is $K_{i,n,h,k}=\exp(-\tfrac12\mathbf e_{i,n,h,k}^{\top}C_{i,n,h}^{-1}\mathbf e_{i,n,h,k})$, where $\mathbf e_{i,n,h,k}$ is the range--azimuth residual in bin coordinates, defined in \cref{subsec:supp_beamwise_polar_projection}.
Each Gaussian contributes according to its opacity $o_i$ and direct-return intensity $c_i$:
\begin{equation}
    \begin{aligned}
        \alpha_{i,n,h,k}
        &= \min\!\left(0.99,\,o_iK_{i,n,h,k}\right), \\
        D_{n,h,k}
        &= \sum_i c_i\alpha_{i,n,h,k}.
    \end{aligned}
    \label{eq:direct_beam_rendering}
\end{equation}
Stacking these beam profiles yields the direct-return image $D_n$.

\begin{figure}[t]
    \centering
    \includegraphics[width=\columnwidth]{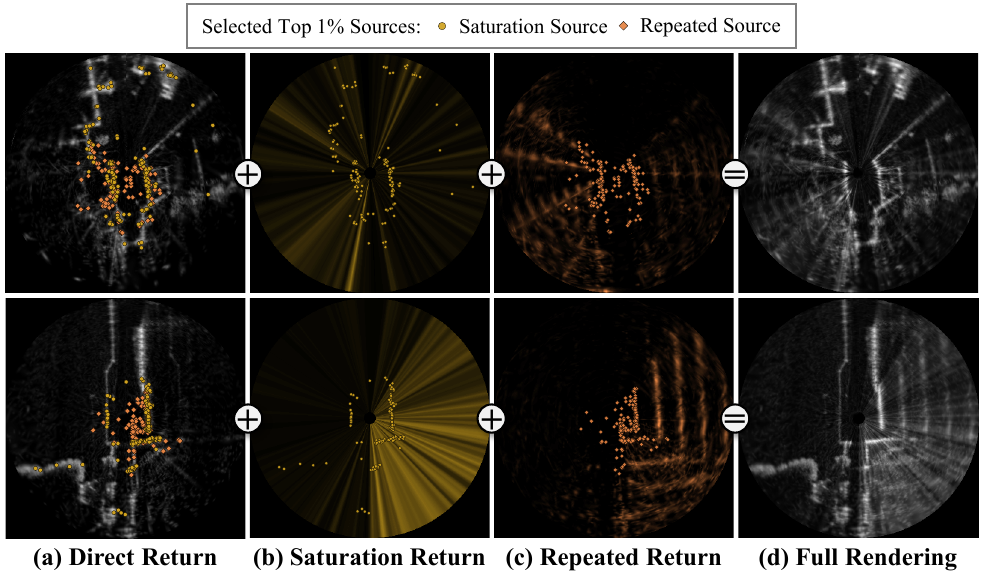}
    \caption{\textbf{Scene-attached artifact sources.} Marked on the direct return (a), the top-contributing 1\% of saturation (yellow circles) and repeat (orange diamonds) sources generate artifact responses (b, c) that extend far beyond the local source locations. Summing the direct and artifact components yields the full rendering (d).}
    \label{fig:artifact_sources}
\end{figure}

\paragraph{Efficient Rasterization.}
To avoid evaluating all $N_G H$ Gaussian--beam pairs per scan, we first prune Gaussian--beam pairs into candidate bands via sparse probe poses, then project only the retained pairs $(i,h)$ under their actual beam acquisition state. During the forward pass, we compute and cache each Gaussian's scene-frame covariance $\Sigma_i$ and reuse it across beam candidates. In the backward pass, we accumulate candidate gradients into $\partial\mathcal{L}/\partial\Sigma_i$ before backpropagating to scales and rotation once per Gaussian. Within each single-beam range tile, warp-level register reductions aggregate pixel contributions to each candidate's gradient, reducing synchronization and shared-memory usage.
More details are provided in \cref{subsec:supp_efficient_rasterization}.

\subsection{Structured Artifact Generation}
\label{subsec:structured_generation}

Motivated by their physical origins, we model structured artifacts as responses from scene-attached sources (\cref{fig:artifact_sources}). These responses derive from the per-Gaussian direct-return contributions in \cref{eq:direct_beam_rendering}, weighted by propensities $\pi_i^{\mathrm{sat}}$ and $\pi_i^{\mathrm{rep}}$ shared across observations.

For an integer order $m\geq1$, let $\alpha^{(m)}_{i,n,h,k}$ denote the opacity-weighted kernel with range center $m r^{\mathrm{obs}}_{i,n,h}$ while retaining the projected covariance $C_{i,n,h}$ and azimuth center $\varphi_{i,n,h}$.
For branch $b\in\{\mathrm{sat},\mathrm{rep}\}$, we define the order-$m$ source response as
\begin{equation}
    L^{(b,m)}_{n,h,k}
    = \sum_i \pi_i^b\,
      \operatorname{sg}\!\left(c_i\alpha^{(m)}_{i,n,h,k}\right),
    \label{eq:artifact_source_response}
\end{equation}
where $\operatorname{sg}$ denotes stop-gradient, so gradients through the artifact branches update only the source propensities $\Pi$.

\paragraph{Saturation-like Baseline.}
The source profile $\mathbf L^{(\mathrm{sat},1)}_{n,h}$ is evaluated at the apparent ranges of the direct returns.
We pool its strongest responses and map them to a bounded lift:
\begin{equation}
    \begin{aligned}
        z_{n,h}
        &= \operatorname{TopMean}_{q}\!\left(
            \mathbf V_n\odot\mathbf L^{(\mathrm{sat},1)}_{n,h}
        \right), \\
        A^{\mathrm{sat}}_{n,h,k}
        &= V_{n,k}\left(1-\exp(-z_{n,h})\right),
    \end{aligned}
    \label{eq:saturation_baseline}
\end{equation}
where $\mathbf V_n$ masks the sensor's near-range blind zone and $\operatorname{TopMean}_{q}$ averages the $q$ largest entries.

\paragraph{Repeated Echoes.}
We model repeated echoes by placing repeat lobes at integer multiples of the apparent source range:
\begin{equation}
    A^{\mathrm{rep}}_{n,h,k}
    = \sum_{m\in\mathcal M} w_m L^{(\mathrm{rep},m)}_{n,h,k},
    \label{eq:repeat_response}
\end{equation}
where $\mathcal M\subset\{2,3,\ldots\}$ and $\{w_m\}$ specify the fixed repeat orders and weights, respectively.

\subsection{Optimization and Inference}
\label{subsec:optimization_inference}

The reconstruction loss $\mathcal L_{\mathrm{rec}}$ combines $L_1$ and SSIM terms that compare the full prediction in \cref{eq:beam_observation} with raw radar intensities, requiring no clean-return, occupancy, or LiDAR supervision. However, since agreement with the summed observation alone does not enforce the intended allocation between direct and artifact responses, we introduce the following
regularizers to guide this decomposition.

\paragraph{Scene Support Regularization.}
We derive bounded occupancy from the accumulated opacity mass:
\begin{align}
    M_{n,h,k}
    &= \sum_i\alpha_{i,n,h,k},
    \label{eq:occupancy_readout} \\
    O_{n,h,k}
    &= 1-\exp\!\left(-\beta_{\mathrm O}M_{n,h,k}\right),
    \qquad \beta_{\mathrm O}>0,
    \label{eq:bounded_occupancy}
\end{align}
where $\beta_{\mathrm O}$ is fixed.
We regularize scene support with sparsity and binary entropy, $\mathcal L_{\mathrm{occ}}=\lambda_{\mathrm{sp}}\langle O\rangle_V+\lambda_{\mathrm{ent}}\langle H_2(O)\rangle_V$,
where $H_2$ is the binary entropy. The operator $\langle\cdot\rangle$ denotes spatial averaging within each scan followed by aggregation over the training scans; the subscript $V$ excludes the near-range blind zone.
The sparsity term suppresses diffuse spatial support, while the entropy term encourages bimodal (0 or 1) occupancy.

\begin{figure}[t]
    \centering
    \includegraphics[width=\columnwidth]{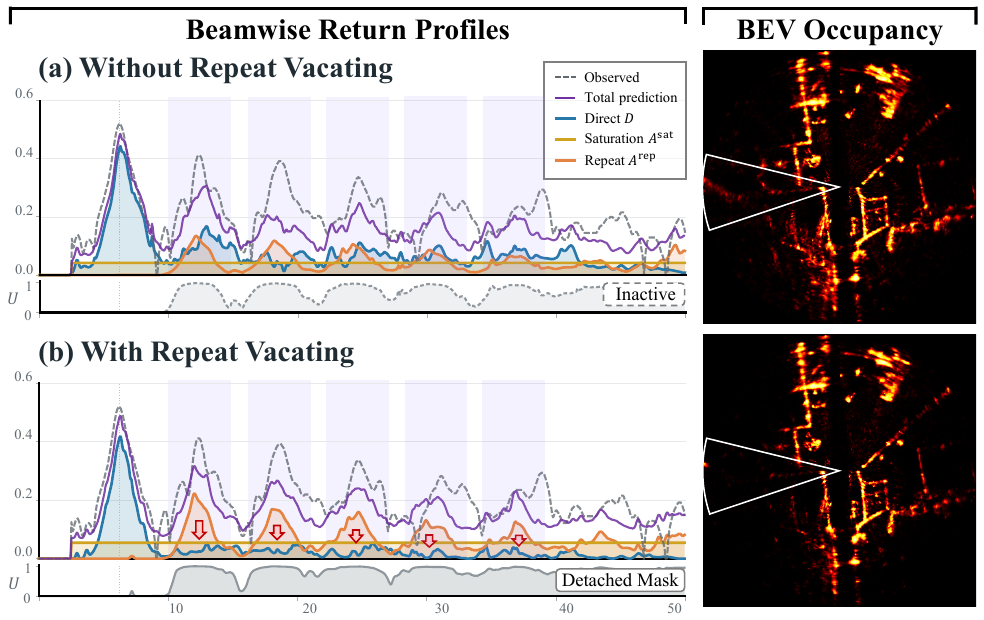}
    \caption{\textbf{Effect of repeat vacating.} (a) Without the constraint, the direct branch partly explains repeated echoes, introducing spurious scene support. (b) The detached mask $U$ penalizes direct responses in regions explained by the repeat branch, reducing spurious BEV occupancy. Red arrows highlight suppressed direct responses; the wedges mark the visualized beam.}
    \label{fig:repeat_vacating}
\end{figure}

\paragraph{Artifact Regularization.}
We penalize the saturation propensities using $\mathcal L_{\mathrm{sat}}=N_G^{-1}\sum_i\pi_i^{\mathrm{sat}}$ to discourage widespread activation of saturation sources and unnecessary baseline explanations.
For repeated echoes, we discourage the direct branch from also explaining regions with strong repeat responses:
\begin{equation}
    \begin{aligned}
        U_{n,h,k}
        &= \operatorname{sg}\!\left(
        \frac{(A^{\mathrm{rep}}_{n,h,k})^2}
             {(A^{\mathrm{rep}}_{n,h,k})^2+\tau_{\mathrm v}^2}
        \right), \\
        \mathcal L_{\mathrm{vac}} &= \langle U D\rangle,
    \end{aligned}
    \label{eq:repeat_vacating}
\end{equation}
where $\tau_{\mathrm v}>0$ controls the transition of the soft mask. Detaching $U$ directs this penalty exclusively through $D$, preventing this loss from being reduced by suppressing the repeat propensities.

The complete objective is
\begin{equation}
    \begin{aligned}
        \mathcal L
        &= \mathcal L_{\mathrm{rec}}+\mathcal L_{\mathrm{occ}}
         + \lambda_{\mathrm{vac}}\mathcal L_{\mathrm{vac}} \\
        &\quad + \lambda_{\mathrm{sat}}\mathcal L_{\mathrm{sat}}
         + \mathcal L_{\mathrm{scale}}.
    \end{aligned}
    \label{eq:learning_objective}
\end{equation}
The exact normalization, scale penalties $\mathcal L_{\mathrm{scale}}$, and optimization settings are provided in the supplementary material (\cref{sec:supp_learning}).

\paragraph{Reconstruction and Synthesis.}
For observation synthesis, we freeze $(\mathcal G,\Pi)$ and evaluate \cref{eq:beam_observation} under the target beam acquisition states, without target-view optimization.
For geometry reconstruction, we set all beams to a common reference pose, disable Doppler shifts, and resample $O$ onto a Cartesian BEV grid. Because $O_{n,h,k}$ depends solely on spatial covariance and opacity $(\boldsymbol\mu_i, \Sigma_i, o_i)$, this geometry readout is naturally decoupled from direct-return intensities and artifact amplitudes.

%% file: sec/5_experiments.tex
\section{Experiments}
\label{sec:experiments}

\subsection{Experimental Setup}
\label{subsec:experimental_setup}

\paragraph{Datasets.}
We evaluate \algname on two public benchmarks, Boreas~\cite{burnettBoreasMultiseasonAutonomous2023} and Oxford Radar RobotCar (Oxford)~\cite{barnesOxfordRadarRobotCar2020a}, using 13 segments of 40 consecutive radar scans from each dataset. Boreas covers diverse weather and lighting conditions, while Oxford provides complex urban traffic scenarios. To extend evaluation from short driving segments to scene-level reconstruction, we further introduce our own Nankou recordings of two outdoor scenes, Alleyway and Plaza, each recorded across three traversals along distinct trajectories at low, medium, and high speeds.
Across Boreas, Oxford, and Nankou, data are acquired using three distinct scanning-radar models: Navtech CIR304-H, CTS350-X, and RAS3, respectively.

\paragraph{Evaluation Protocols.}
For standard held-out evaluation, we follow RadarSplat~\cite{kungRadarSplatRadarGaussian2025b} and reserve every fifth scan for testing.
For \emph{frozen-scene revisit}, we train a model on all scans of the source segment and evaluate it on a temporally disjoint traversal of the same location within the same sequence, keeping all Gaussian and artifact-source parameters fixed. We also report target-window references, which follow the held-out protocol within each target segment and are evaluated on the same target scans, indicating reconstruction quality achievable when observations from the target traversal are available for training.
For each Nankou scene, we reconstruct a shared Gaussian map from the first traversal and evaluate it on the remaining two traversals without further optimization.

\paragraph{Metrics.}
Following prior work~\cite{kungRadarSplatRadarGaussian2025b}, we evaluate polar radar synthesis using PSNR, SSIM, and LPIPS, and geometry reconstruction using RMSE and relative Chamfer distance (R-CD) against synchronized LiDAR. Rather than reporting point-level accuracy (Acc), we adopt the F1 score at a $0.5$~m matching threshold to balance geometric precision and recall without explicit point-count weighting. To specifically evaluate artifact modeling, we also report $\mathrm{PSNR}_{\mathrm{sat}}$ and $\mathrm{PSNR}_{\mathrm{rep}}$ for the complete prediction over valid range bins of saturation- and repeat-affected beams (identified in the measured scans using the preprocessing detectors from RadarSplat).
All reconstruction metrics are averaged over five independent training runs; standard deviations remain consistently small across methods and are provided in the supplementary material.

\paragraph{Implementation Details.}
We optimize each scene with Adam for 2,000 iterations over all training scans at each step, initializing 500 Gaussians per training scan on Boreas and Oxford, and 50 on Nankou.
All reconstructions within each dataset share a fixed set of hyperparameters.
On a representative Boreas scene comprising 16,000 Gaussians, complete scan synthesis achieves approximately 282~FPS on a single NVIDIA RTX~4090 GPU.
Further details on evaluation protocols and hyperparameters are provided in \cref{subsec:supp_evaluation_protocols,subsec:supp_implementation_details}.

\subsection{Benchmark Results}
\label{subsec:benchmark_results}

\input{tab/heldout_benchmark}

In \cref{tab:heldout_benchmark}, we compare \algname against Radar Fields~\cite{bortsRadarFieldsFrequencySpace2024} and RadarSplat~\cite{kungRadarSplatRadarGaussian2025b} under the standard held-out protocol.
We omit RF4D~\cite{zhangRF4DNeuralRadar2026} as its official implementation remains incomplete (marked as ``still under checking'' in the public repository).
To verify that our improvements extend beyond explicit motion compensation, we additionally evaluate RadarSplat$^{\dagger}$, which augments RadarSplat with beamwise pose and Doppler precorrection.
Across both Boreas and Oxford, \algname achieves state-of-the-art performance in both novel view synthesis and geometric reconstruction, outperforming all baselines across all 6 metrics.

\input{tab/revisit_benchmark}

\begin{figure}[t]
    \centering
    \includegraphics[width=\columnwidth]{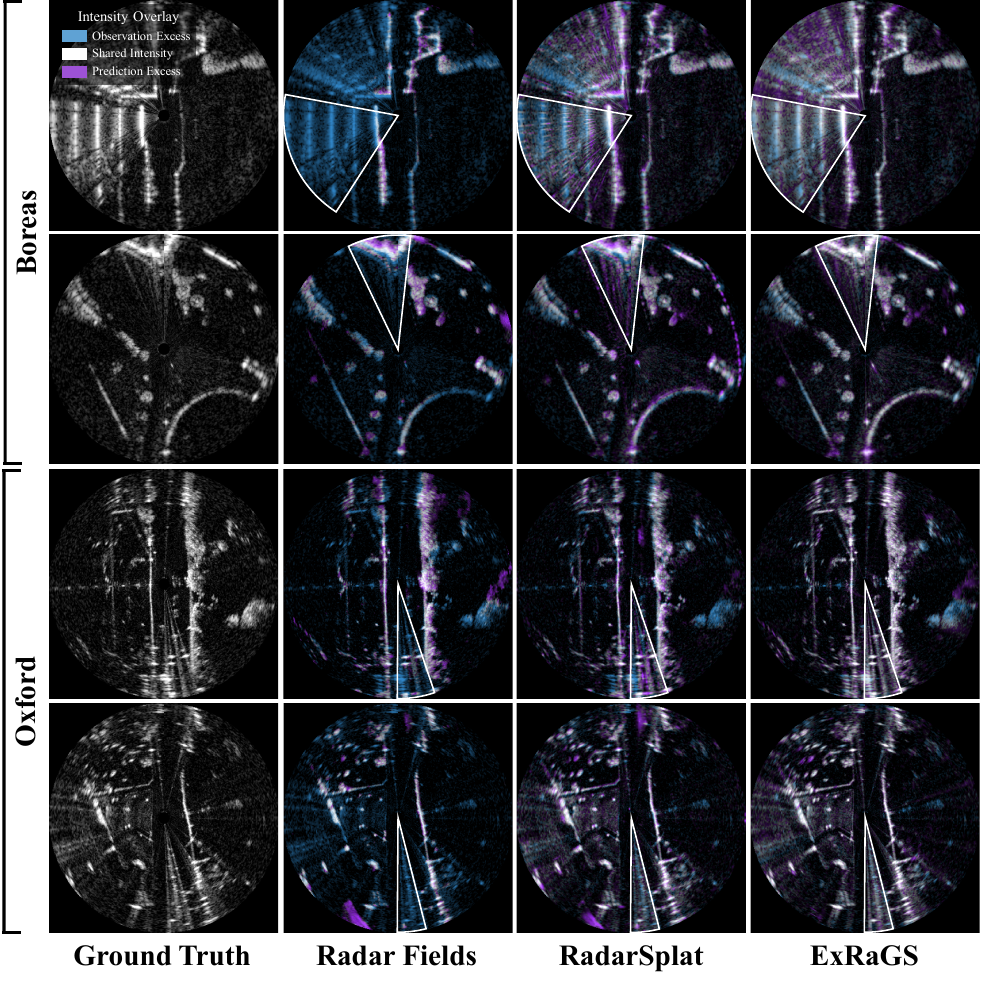}
    \caption{\textbf{Frozen-scene revisit synthesis on Boreas and Oxford.}
    Predictions are overlaid with observations: (white: shared intensity; blue: observation excess; purple: prediction excess). While Radar Fields underestimates intensities and RadarSplat yields excess radial responses, \algname closely matches the observed structures and spatial extent.}
    \label{fig:revisit_visualization}
\end{figure}

Under the more challenging frozen-scene revisit protocol (\cref{tab:revisit_benchmark}), \algname further widens its overall PSNR advantage over both RadarSplat variants.
Our method achieves the best results across all 5 synthesis metrics on both datasets, including substantial gains on saturation- and repeat-affected beams ($\mathrm{PSNR}_{\mathrm{sat}}$ and $\mathrm{PSNR}_{\mathrm{rep}}$).
Beyond achieving the highest target-window reference quality, \algname experiences smaller performance drops than RadarSplat variants from the reference to the revisit traversal in both overall PSNR and SSIM, demonstrating superior generalization when all scene and artifact-source parameters are frozen.
The overlays in \cref{fig:revisit_visualization} illustrate closer agreement with measured return structures and artifact patterns.

\begin{figure}[t]
    \centering
    \includegraphics[width=\columnwidth]{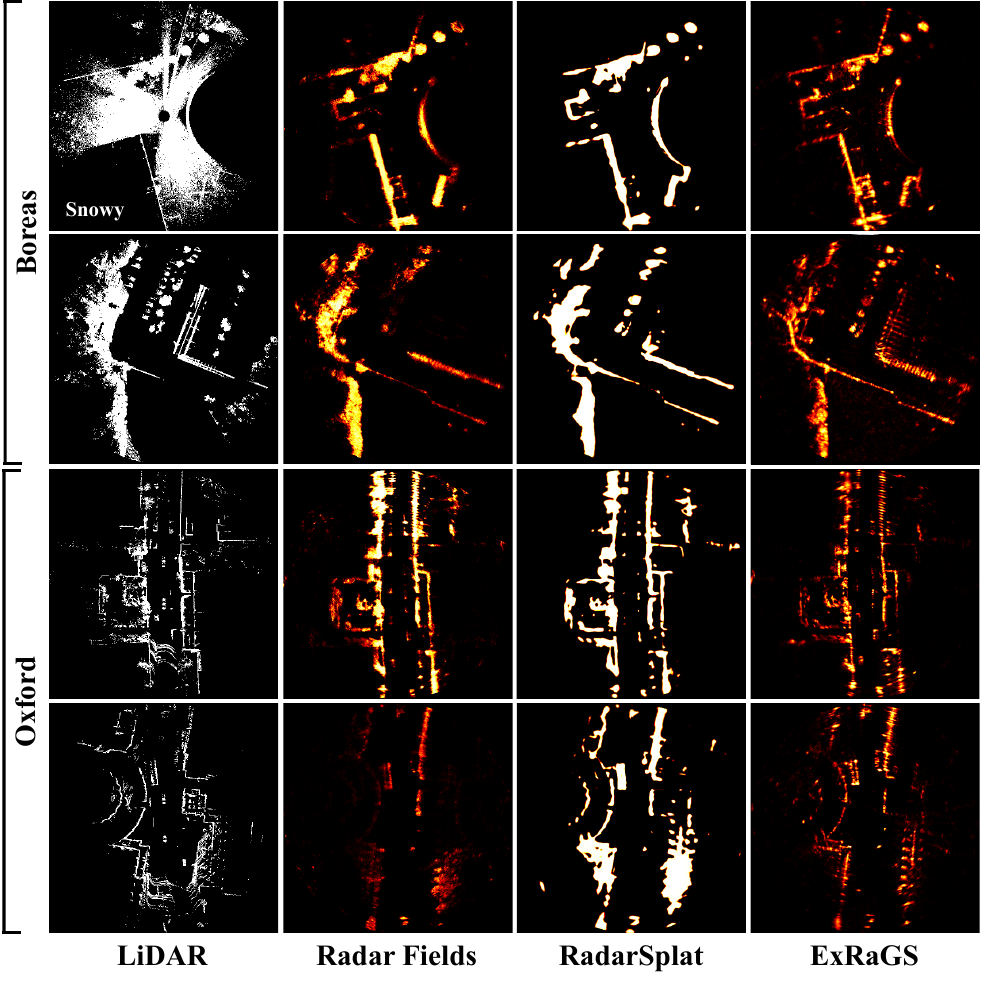}
    \caption{\textbf{Geometric reconstruction on Boreas and Oxford.} BEV reconstructions compared with LiDAR observations. While Radar Fields misses fine structures and RadarSplat produces overly thick boundaries, \algname preserves finer scene details and separates nearby structures more clearly without occupancy pseudo-label supervision. In the snowy example (top row), LiDAR exhibits substantial clutter, while radar-based reconstructions retain clear scene structure.}
    \label{fig:reconstruction_visualization}
\end{figure}

\input{tab/nankou_benchmark}

\begin{figure}[t]
    \centering
    \includegraphics[width=\columnwidth]{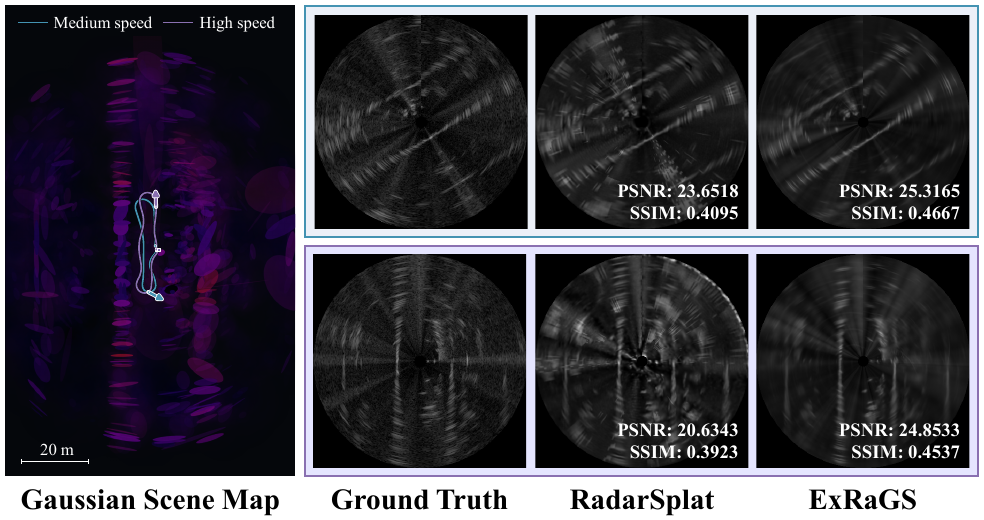}
    \caption{\textbf{Scene-level reconstruction and reuse on Nankou.}
    Medium- (blue) and high-speed (purple) revisit trajectories, with marked poses corresponding to the two displayed scans. From the same frozen Gaussian scene and artifact-source parameters, \algname reproduces linear returns more continuously than RadarSplat across both views.}
    \label{fig:nankou_visualization}
\end{figure}

On the scene-level Nankou benchmark (\cref{tab:nankou_benchmark}), when reusing a single frozen map per scene, \algname outperforms RadarSplat across all 4 revisit sequences in both synthesis and geometry.
\Cref{fig:nankou_visualization} shows the reconstructed Gaussian scene and its reuse for synthesis along both revisit trajectories.
Notably, \algname maintains a mean PSNR above 25~dB across distinct trajectories and driving speeds.
Between the medium- and high-speed revisits, its PSNR varies by only 0.32~dB in Alleyway and 0.24~dB in Plaza—compared to 0.88~dB and 0.90~dB for RadarSplat—highlighting both high rendering fidelity and strong robustness to ego-motion variations.

\subsection{Ablation Studies}
\label{subsec:ablation_studies}

\input{tab/acquisition_ablation}

We first ablate beamwise acquisition and FMCW Doppler modeling on Boreas in \cref{tab:acquisition_ablation}. When beamwise acquisition is disabled, both Gaussian initialization and rendering fall back to a single shared pose and velocity per scan. Jointly enabling both components yields consistent improvements on held-out views and substantially larger gains in revisit PSNR and SSIM, underscoring the necessity of accurate acquisition modeling when reusing a reconstructed scene across varying trajectories and ego-motion.

\input{tab/artifact_ablation}

With beamwise acquisition and Doppler modeling enabled, we next ablate receiver saturation and repeated-echo modeling in \cref{tab:artifact_ablation}.
Although direct-only rendering achieves comparable overall PSNR, jointly modeling both artifact branches reduces R-CD by approximately 45\% on held-out views and 44\% on revisits. This gap demonstrates that fitting raw radar observations without decomposing structured artifacts fails to recover faithful scene geometry.

Finally, we examine our optimization constraints for disambiguating direct returns from artifacts. As illustrated in \cref{fig:repeat_vacating}, repeat vacating effectively suppresses spurious direct-return support in regions explained by repeated echoes. Quantitative ablations in the supplementary material (\cref{tab:supp_repeat_vacating_ablation,tab:supp_stop_gradient_ablation}) further confirm that repeat vacating improves geometric precision, whereas the artifact-source stop-gradient preserves recall and lowers R-CD with negligible impact on overall PSNR.

\begin{figure}[t]
    \centering
    \includegraphics[width=\columnwidth]{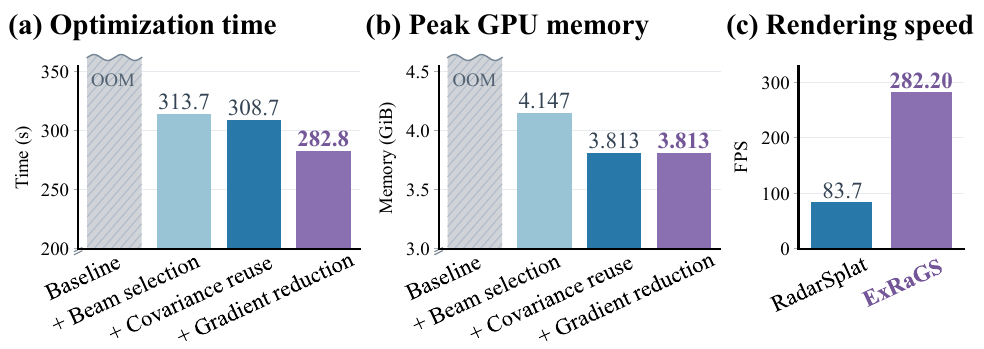}
    \caption{\textbf{Rendering and optimization efficiency.}
    (a, b) Optimization time and peak GPU memory when progressively adding beam selection, covariance reuse, and gradient reduction to the exhaustive Gaussian--beam baseline. Hatched columns denote out-of-memory failures.
    (c) Full-scan rendering throughput of RadarSplat and \algname on the same GPU.}
    \label{fig:efficiency}
\end{figure}

\subsection{Efficiency}
\label{subsec:efficiency}

\cref{fig:efficiency} evaluates the runtime and memory benefits of our rasterization design. While exhaustive Gaussian--beam pairing runs out of memory, introducing beam selection makes training feasible within GPU memory limits; covariance reuse then lowers peak memory consumption, and gradient reduction further accelerates optimization (\cref{fig:efficiency}a,b).
Even with beamwise acquisition and both structured-artifact branches enabled, \algname achieves approximately $3.4\times$ the full-scan rendering throughput of RadarSplat (\cref{fig:efficiency}c).

%% file: tab/heldout_benchmark.tex
\begin{table}[t]
    \centering
    \caption{Radar synthesis and geometric reconstruction under held-out evaluation on Boreas and Oxford Radar RobotCar. The best result and the runner-up are highlighted in \textbf{bold} and \underline{underline}, respectively.}
    \label{tab:heldout_benchmark}
    \begingroup
    \footnotesize
    \setlength{\tabcolsep}{3pt}
    \begin{tabular}{@{}cl*{6}{c}@{}}
        \toprule 
        & \multirow{2}{*}{Method} & \multicolumn{3}{c}{Radar Synthesis} & \multicolumn{3}{c}{Scene Reconstruction} \\
        \cmidrule(lr){3-5}\cmidrule(l){6-8}
        & & PSNR$\uparrow$ & SSIM$\uparrow$ & LPIPS$\downarrow$ & RMSE$\downarrow$ & R-CD$\downarrow$ & F1$\uparrow$ \\
        \midrule
        \multirow{4}{*}{\rotatebox[origin=c]{90}{Boreas}}
        & Radar Fields & 22.98 & 0.192 & 0.584 & \underline{1.72} & \underline{0.0453} & 0.714 \\
        & RadarSplat & 26.41 & 0.513 & \underline{0.370} & 1.98 & 0.0454 & 0.752 \\
        & RadarSplat$^{\dagger}$ & \underline{26.64} & \underline{0.525} & 0.432 & 1.89 & 0.0460 & \underline{0.768} \\
        & \cellcolor{blue!7}\algname
        & \cellcolor{blue!7}\textbf{27.12} & \cellcolor{blue!7}\textbf{0.541} & \cellcolor{blue!7}\textbf{0.323}
        & \cellcolor{blue!7}\textbf{1.59} & \cellcolor{blue!7}\textbf{0.0348} & \cellcolor{blue!7}\textbf{0.811} \\
        \midrule
        \multirow{4}{*}{\rotatebox[origin=c]{90}{Oxford}}
        & Radar Fields & 23.54 & 0.248 & 0.534 & \underline{2.49} & \underline{0.0912} & \underline{0.647} \\
        & RadarSplat & 26.14 & 0.523 & \underline{0.427} & 2.91 & 0.1069 & 0.608 \\
        & RadarSplat$^{\dagger}$ & \underline{26.32} & \underline{0.533} & 0.480 & 2.97 & 0.1101 & 0.638 \\
        & \cellcolor{blue!7}\algname
        & \cellcolor{blue!7}\textbf{26.89} & \cellcolor{blue!7}\textbf{0.560} & \cellcolor{blue!7}\textbf{0.373}
        & \cellcolor{blue!7}\textbf{1.98} & \cellcolor{blue!7}\textbf{0.0585} & \cellcolor{blue!7}\textbf{0.775} \\
        \bottomrule
    \end{tabular}%
    \par\vspace{3pt}
    \begin{minipage}{\columnwidth}
        \scriptsize
        PSNR: dB; RMSE and R-CD: m.
        $\dagger$: with beamwise pose and Doppler precorrection.
    \end{minipage}
    \endgroup
\end{table}

%% file: tab/revisit_benchmark.tex
\begin{table}[t]
    \centering
    \caption{Radar synthesis under target-reference and frozen-scene revisit evaluation on Boreas and Oxford Radar RobotCar. The best result and the runner-up within each evaluation setting are highlighted in \textbf{bold} and \underline{underline}, respectively.}
    \label{tab:revisit_benchmark}
    \begingroup
    \footnotesize
    \setlength{\tabcolsep}{3pt}
    \begin{tabular}{@{}cllccccc}
        \toprule
        & \multirow{2}{*}[-0.5ex]{Method} & \multirow{2}{*}[-0.5ex]{Protocol} & \multicolumn{3}{c}{PSNR$\uparrow$} & \multirow{2}{*}[-0.5ex]{SSIM$\uparrow$} & \multirow{2}{*}[-0.5ex]{LPIPS$\downarrow$} \\
        \cmidrule(lr){4-6}
        & & & overall & sat & rep & & \\
        \midrule
        \multirow{8}{*}{\rotatebox[origin=c]{90}{Boreas}} &  & \textcolor{black!55}{Reference} & {\scriptsize \textcolor{black!55}{23.34}} & {\scriptsize \textcolor{black!55}{18.37}} & {\scriptsize \textcolor{black!55}{17.05}} & {\scriptsize \textcolor{black!55}{0.198}} & {\scriptsize \textcolor{black!55}{0.577}} \\
         & \multirow{-2}{*}{Radar Fields} & Revisit & 22.69 & 18.03 & 16.48 & 0.183 & 0.588 \\
         &  & \textcolor{black!55}{Reference} & {\scriptsize \textcolor{black!55}{26.51}} & {\scriptsize \textcolor{black!55}{22.39}} & {\scriptsize \textcolor{black!55}{20.05}} & {\scriptsize \textcolor{black!55}{0.515}} & {\scriptsize \textcolor{black!55}{\underline{0.373}}} \\
         & \multirow{-2}{*}{RadarSplat} & Revisit & 24.36 & 20.86 & 19.18 & 0.464 & \underline{0.402} \\
         &  & \textcolor{black!55}{Reference} & {\scriptsize \textcolor{black!55}{\underline{26.92}}} & {\scriptsize \textcolor{black!55}{\underline{22.79}}} & {\scriptsize \textcolor{black!55}{\underline{20.50}}} & {\scriptsize \textcolor{black!55}{\underline{0.535}}} & {\scriptsize \textcolor{black!55}{0.433}} \\
         & \multirow{-2}{*}{RadarSplat$^{\dagger}$} & Revisit & \underline{25.74} & \underline{22.01} & \underline{19.95} & \underline{0.510} & 0.448 \\
         & \cellcolor{blue!7} & \cellcolor{blue!7}\textcolor{black!55}{Reference} & \cellcolor{blue!7}{\scriptsize \textcolor{black!55}{\textbf{27.35}}} & \cellcolor{blue!7}{\scriptsize \textcolor{black!55}{\textbf{23.74}}} & \cellcolor{blue!7}{\scriptsize \textcolor{black!55}{\textbf{21.27}}} & \cellcolor{blue!7}{\scriptsize \textcolor{black!55}{\textbf{0.548}}} & \cellcolor{blue!7}{\scriptsize \textcolor{black!55}{\textbf{0.325}}} \\
         & \cellcolor{blue!7}\multirow{-2}{*}{\textbf{ExRaGS}} & \cellcolor{blue!7}Revisit & \cellcolor{blue!7}\textbf{26.53} & \cellcolor{blue!7}\textbf{23.11} & \cellcolor{blue!7}\textbf{20.59} & \cellcolor{blue!7}\textbf{0.529} & \cellcolor{blue!7}\textbf{0.345} \\
        \midrule
        \multirow{8}{*}{\rotatebox[origin=c]{90}{Oxford}} &  & \textcolor{black!55}{Reference} & {\scriptsize \textcolor{black!55}{23.50}} & {\scriptsize \textcolor{black!55}{16.71}} & {\scriptsize \textcolor{black!55}{16.55}} & {\scriptsize \textcolor{black!55}{0.246}} & {\scriptsize \textcolor{black!55}{0.507}} \\
         & \multirow{-2}{*}{Radar Fields} & Revisit & 22.30 & 16.19 & 15.93 & 0.212 & 0.565 \\
         &  & \textcolor{black!55}{Reference} & {\scriptsize \textcolor{black!55}{25.78}} & {\scriptsize \textcolor{black!55}{19.99}} & {\scriptsize \textcolor{black!55}{18.87}} & {\scriptsize \textcolor{black!55}{0.514}} & {\scriptsize \textcolor{black!55}{\underline{0.417}}} \\
         & \multirow{-2}{*}{RadarSplat} & Revisit & 22.62 & 17.72 & 17.11 & 0.418 & 0.469 \\
         &  & \textcolor{black!55}{Reference} & {\scriptsize \textcolor{black!55}{\underline{26.02}}} & {\scriptsize \textcolor{black!55}{\underline{20.18}}} & {\scriptsize \textcolor{black!55}{\underline{18.98}}} & {\scriptsize \textcolor{black!55}{\underline{0.527}}} & {\scriptsize \textcolor{black!55}{0.472}} \\
         & \multirow{-2}{*}{RadarSplat$^{\dagger}$} & Revisit & \underline{23.26} & \underline{18.00} & \underline{17.52} & \underline{0.438} & \underline{0.463} \\
         & \cellcolor{blue!7} & \cellcolor{blue!7}\textcolor{black!55}{Reference} & \cellcolor{blue!7}{\scriptsize \textcolor{black!55}{\textbf{26.63}}} & \cellcolor{blue!7}{\scriptsize \textcolor{black!55}{\textbf{21.28}}} & \cellcolor{blue!7}{\scriptsize \textcolor{black!55}{\textbf{19.70}}} & \cellcolor{blue!7}{\scriptsize \textcolor{black!55}{\textbf{0.552}}} & \cellcolor{blue!7}{\scriptsize \textcolor{black!55}{\textbf{0.366}}} \\
         & \cellcolor{blue!7}\multirow{-2}{*}{\textbf{ExRaGS}} & \cellcolor{blue!7}Revisit & \cellcolor{blue!7}\textbf{24.89} & \cellcolor{blue!7}\textbf{19.24} & \cellcolor{blue!7}\textbf{18.45} & \cellcolor{blue!7}\textbf{0.498} & \cellcolor{blue!7}\textbf{0.402} \\
        \bottomrule
    \end{tabular}
    \par\vspace{3pt}
    \begin{minipage}{\columnwidth}
        \scriptsize
        overall: full radar image; sat/rep: detected saturation/repeat artifact regions. PSNR values are in dB. $\dagger$: with beamwise pose and Doppler precorrection.
    \end{minipage}
    \endgroup
\end{table}

%% file: tab/nankou_benchmark.tex
\begin{table}[t]
    \centering
    \caption{Scene-level reconstruction and revisit evaluation on Nankou. Each method is trained on the low-speed traversal and evaluated on the medium- and high-speed traversals without further optimization. The best result and the runner-up for each scene and traversal are highlighted in \textbf{bold} and \underline{underline}, respectively.}
    \label{tab:nankou_benchmark}
    \begingroup
    \footnotesize
    \setlength{\tabcolsep}{3pt}
    \begin{tabular}{@{}cl*{6}{c}@{}}
        \toprule
        & \multirow{2}{*}[-0.5ex]{Method} & \multicolumn{3}{c}{Medium speed} & \multicolumn{3}{c}{High speed} \\
        \cmidrule(lr){3-5}\cmidrule(l){6-8}
        & & PSNR$\uparrow$ & SSIM$\uparrow$ & R-CD$\downarrow$ & PSNR$\uparrow$ & SSIM$\uparrow$ & R-CD$\downarrow$ \\
        \midrule
        \multirow{3}{*}{\rotatebox[origin=c]{90}{\scriptsize Alleyway}} & Radar Fields & 18.13 & 0.082 & \underline{1.1365} & 18.04 & 0.081 & \underline{1.1579} \\
         & RadarSplat & \underline{23.43} & \underline{0.433} & 1.5408 & \underline{22.55} & \underline{0.415} & 1.4942 \\
         & \cellcolor{blue!7}\algname & \cellcolor{blue!7}\textbf{25.40} & \cellcolor{blue!7}\textbf{0.470} & \cellcolor{blue!7}\textbf{1.0363} & \cellcolor{blue!7}\textbf{25.08} & \cellcolor{blue!7}\textbf{0.461} & \cellcolor{blue!7}\textbf{1.0129} \\
        \midrule
        \multirow{3}{*}{\rotatebox[origin=c]{90}{\scriptsize Plaza}} & Radar Fields & 16.31 & 0.065 & \underline{0.0483} & 16.27 & 0.064 & \underline{0.0429} \\
         & RadarSplat & \underline{22.40} & \underline{0.408} & 0.1043 & \underline{21.50} & \underline{0.382} & 0.0982 \\
         & \cellcolor{blue!7}\algname & \cellcolor{blue!7}\textbf{25.47} & \cellcolor{blue!7}\textbf{0.472} & \cellcolor{blue!7}\textbf{0.0370} & \cellcolor{blue!7}\textbf{25.23} & \cellcolor{blue!7}\textbf{0.462} & \cellcolor{blue!7}\textbf{0.0340} \\
        \bottomrule
    \end{tabular}
    \par\vspace{3pt}
    \begin{minipage}{\columnwidth}
        \scriptsize
        PSNR: dB; R-CD: m. The two revisits follow different trajectories.
    \end{minipage}
    \endgroup
\end{table}

%% file: tab/acquisition_ablation.tex
\begin{table}[t]
    \centering
    \caption{Ablation of beamwise acquisition and Doppler in direct-return formation on Boreas. Best and runner-up results are highlighted in \textbf{bold} and \underline{underline}, respectively, using unrounded values.}
    \label{tab:acquisition_ablation}
    \begingroup
    \footnotesize
    \setlength{\tabcolsep}{2pt}
    \begin{tabular}{@{}cc*{6}{c}@{}}
        \toprule
        \multirow{2}{*}{Beamwise} & \multirow{2}{*}{Doppler} & \multicolumn{3}{c}{Held-out} & \multicolumn{3}{c}{Frozen-scene revisit} \\
        \cmidrule(lr){3-5}\cmidrule(l){6-8}
        & & PSNR$\uparrow$ & SSIM$\uparrow$ & R-CD$\downarrow$ & PSNR$\uparrow$ & SSIM$\uparrow$ & R-CD$\downarrow$ \\
        \midrule
        & & 27.00 & 0.537 & \underline{0.0355} & 25.38 & 0.494 & 0.0481 \\
        & $\checkmark$ & 27.02 & 0.538 & 0.0356 & \underline{25.81} & 0.503 &  \underline{0.0462} \\
        $\checkmark$ & & \underline{27.10} & \underline{0.541} & 0.0361 & 25.71 & \underline{0.508} & 0.0486 \\
        \rowcolor{blue!7}
        $\checkmark$ & $\checkmark$ & \textbf{27.12} & \textbf{0.541} & \textbf{0.0348} & \textbf{26.53} & \textbf{0.529} & \textbf{0.0461} \\
        \bottomrule
    \end{tabular}%
    \par\vspace{3pt}
    \begin{minipage}{\columnwidth}
        \scriptsize
        $\checkmark$: enabled; blank: disabled. Both artifact branches remain enabled. PSNR: dB; R-CD: m.
    \end{minipage}
    \endgroup
\end{table}

%% file: tab/artifact_ablation.tex
\begin{table}[t]
    \centering
    \caption{Ablation of structured artifact generation on Boreas. Best and runner-up results are highlighted in \textbf{bold} and \underline{underline}, respectively, using unrounded values.}
    \label{tab:artifact_ablation}
    \begingroup
    \footnotesize
    \setlength{\tabcolsep}{2pt}
    \begin{tabular}{@{}cc*{6}{c}@{}}
        \toprule
        \multirow{2}{*}{Saturation} & \multirow{2}{*}{Repeat} & \multicolumn{3}{c}{Held-out} & \multicolumn{3}{c}{Frozen-scene revisit} \\
        \cmidrule(lr){3-5}\cmidrule(l){6-8}
        & & PSNR$\uparrow$ & SSIM$\uparrow$ & R-CD$\downarrow$ & PSNR$\uparrow$ & SSIM$\uparrow$ & R-CD$\downarrow$ \\
        \midrule
        & & 27.03 & 0.534 & 0.0633 & 26.44 & 0.520 & 0.0816 \\
        & $\checkmark$ & 26.71 & 0.525 & \underline{0.0413} & 26.21 & 0.513 & 0.0669 \\
        $\checkmark$ & & \textbf{27.13} & \underline{0.540} & 0.0422 & \underline{26.51} & \underline{0.527} & \underline{0.0537} \\
        \rowcolor{blue!7}
        $\checkmark$ & $\checkmark$ & \underline{27.12} & \textbf{0.541} & \textbf{0.0348} & \textbf{26.53} & \textbf{0.529} & \textbf{0.0461} \\
        \bottomrule
    \end{tabular}%
    \par\vspace{3pt}
    \begin{minipage}{\columnwidth}
        \scriptsize
        $\checkmark$: enabled; blank: disabled. Beamwise acquisition and Doppler remain enabled. Disabling repeat also makes the repeat-vacating loss zero. PSNR: dB; R-CD: m.
    \end{minipage}
    \endgroup
\end{table}

%% file: sec/6_conclusion.tex
\section{Conclusion}
\label{sec:conclusion}

We presented \algname, a Gaussian scene reconstruction framework that explains radar observations through a unified model of direct returns and structured artifacts.
Our approach pairs an efficient beamwise rasterizer, which accounts for continuous acquisition motion and FMCW range--Doppler coupling, with shared Gaussian sources that capture saturation-like baselines and repeated echoes.
Trained directly on raw radar intensities with gradient and regularization constraints, \algname disentangles scene geometry from these sensing effects without occupancy pseudo-label supervision.
Experiments on Boreas and Oxford Radar RobotCar demonstrate superior view synthesis and geometric reconstruction, while frozen-scene revisit and the scene-level Nankou evaluations confirm scene reuse across trajectories and speeds without further optimization.

While our current formulation assumes static scenes and does not explicitly model dynamic objects or higher-order reflection paths beyond the repeated echoes, extending \algname to dynamic objects and higher-order reflections is a promising avenue for future work.

%% file: sec/X_suppl.tex
\clearpage
\appendix
\setcounter{equation}{0}
\renewcommand{\theequation}{S\arabic{equation}}
\renewcommand{\theHequation}{supp.\arabic{equation}}
\setcounter{figure}{0}
\renewcommand{\thefigure}{S\arabic{figure}}
\renewcommand{\theHfigure}{supp.\arabic{figure}}
\setcounter{table}{0}
\renewcommand{\thetable}{S\arabic{table}}
\renewcommand{\theHtable}{supp.\arabic{table}}
\floatstyle{ruled}
\newfloat{algorithm}{tbp}{loa}
\floatname{algorithm}{Algorithm}
\renewcommand{\thealgorithm}{S\arabic{algorithm}}
% Keep the wide imaging figure on the first supplementary page.
% The title styling follows \maketitlesupplementary in cvpr.sty.
\twocolumn[{
    \centering
    \Large
    \textbf{\thetitle}\\
    \vspace{0.5em}Supplementary Material\\
    \vspace{1.0em}
    \begin{minipage}{\textwidth}
        \centering
        \includegraphics[width=\linewidth]{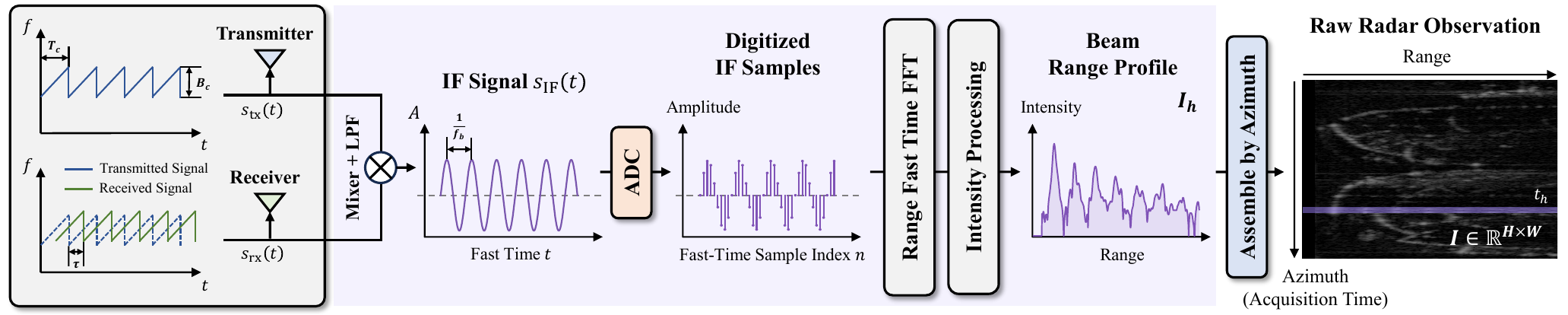}
        \captionsetup{hypcap=false}
        \captionof{figure}{\textbf{Image formation in mechanically scanning FMCW radar.}
        Mixing, low-pass filtering, and ADC sampling produce digitized IF signals.
        Fast-time FFT and intensity processing yield beam range profiles, which are assembled by azimuth into a polar observation.
        The purple profile is measured from the highlighted beam in the Boreas observation; the chirp and IF waveforms are schematic.}
        \label{fig:supp_radar_imaging}
    \end{minipage}
    \vspace{1.0em}
}]

\section{Mechanically Scanning FMCW Radar Imaging}
\label{sec:supp_radar_imaging}

\cref{fig:supp_radar_imaging} illustrates how a mechanically scanning millimeter-wave radar forms a polar intensity observation.
We describe the basic FMCW processing chain using an ideal complex-signal representation~\cite{bortsRadarFieldsFrequencySpace2024}.
Within one chirp, the unit-amplitude transmitted waveform is
\begin{equation}
    s_{\mathrm{tx}}(t)
    = \exp\!\left\{\mathrm{j}2\pi
      \left(f_0t+\frac{\kappa}{2}t^2\right)\right\},
    \label{eq:supp_tx_chirp}
\end{equation}
for $0\leq t<T_{\mathrm c}$, where $f_0$ is the starting frequency and $\kappa=B_{\mathrm c}/T_{\mathrm c}$ is the chirp slope determined by bandwidth $B_{\mathrm c}$ and duration $T_{\mathrm c}$.
Here, $t$ denotes fast time within the chirp.

For a stationary radar--reflector pair separated by range $r$, the echo is a delayed and scaled copy of the transmitted waveform:
\begin{equation}
    s_{\mathrm{rx}}(t)=a\,s_{\mathrm{tx}}(t-\tau),
    \qquad \tau=\frac{2r}{c},
    \label{eq:supp_delayed_echo}
\end{equation}
where $a$ is a complex echo gain and $c$ is the speed of light.
Mixing with the transmit reference and low-pass filtering retain the difference-frequency component.
Over the valid overlap of the transmitted and received chirps, its complex representation is
\begin{equation}
    \begin{aligned}
        s_{\mathrm{IF}}(t)
        &=s_{\mathrm{tx}}(t)s_{\mathrm{rx}}^*(t) \\
        &=a^*\exp\!\left\{\mathrm{j}
          \left(2\pi\kappa\tau t+\phi_\tau\right)\right\},
    \end{aligned}
    \label{eq:supp_dechirped_signal}
\end{equation}
where $\phi_\tau=2\pi(f_0\tau-\kappa\tau^2/2)$ is constant within the chirp and $({\cdot})^*$ denotes complex conjugation.
The resulting beat frequency is $f_{\mathrm b}=\kappa\tau=2\kappa r/c$.
Under this ideal linear model, multiple reflectors contribute a superposition of beat components associated with their respective propagation delays.

The ADC digitizes the IF waveform along fast time.
For a valid sampling window starting at $t_0$, write $x[\ell]=s_{\mathrm{IF}}(t_0+\ell/f_{\mathrm s})$, where $f_{\mathrm s}$ is the sampling rate and $\ell=0,\ldots,L-1$ indexes the samples.
A windowed one-dimensional FFT gives the range spectrum,
\begin{equation}
    X[k]=\sum_{\ell=0}^{L-1}w[\ell]x[\ell]
    \exp\!\left(-\mathrm{j}\frac{2\pi k\ell}{N_{\mathrm{FFT}}}\right),
    \label{eq:supp_range_fft}
\end{equation}
where $w[\ell]$ is a window function and $N_{\mathrm{FFT}}\geq L$ is the transform length.
For the retained nonnegative-frequency bins, the nominal range mapping is
\begin{equation}
    f_k=\frac{k f_{\mathrm s}}{N_{\mathrm{FFT}}},
    \qquad
    r_k^{\mathrm{obs}}=\frac{c f_k}{2\kappa}.
    \label{eq:supp_frequency_to_range}
\end{equation}
Thus, the frequency-domain response is indexed by apparent range.
Sensor-specific intensity processing produces a beam range profile $I_h\in\mathbb R^W$ from these spectral measurements.

As the antenna rotates, successive beam profiles are acquired at times $t_h$ and encoder azimuths $\theta_h$.
Collecting $H$ profiles over one rotation and arranging them by acquisition azimuth forms a polar image $I\in\mathbb R^{H\times W}$, with $I_{h,k}=I_h[k]$.
Rows index azimuth beams and columns index range bins, as illustrated by the highlighted profile in \cref{fig:supp_radar_imaging}.
Each pixel records sensor-processed return intensity, while each row retains its own acquisition time and direction.

\begin{figure}[t]
    \centering
    \includegraphics[width=\columnwidth]{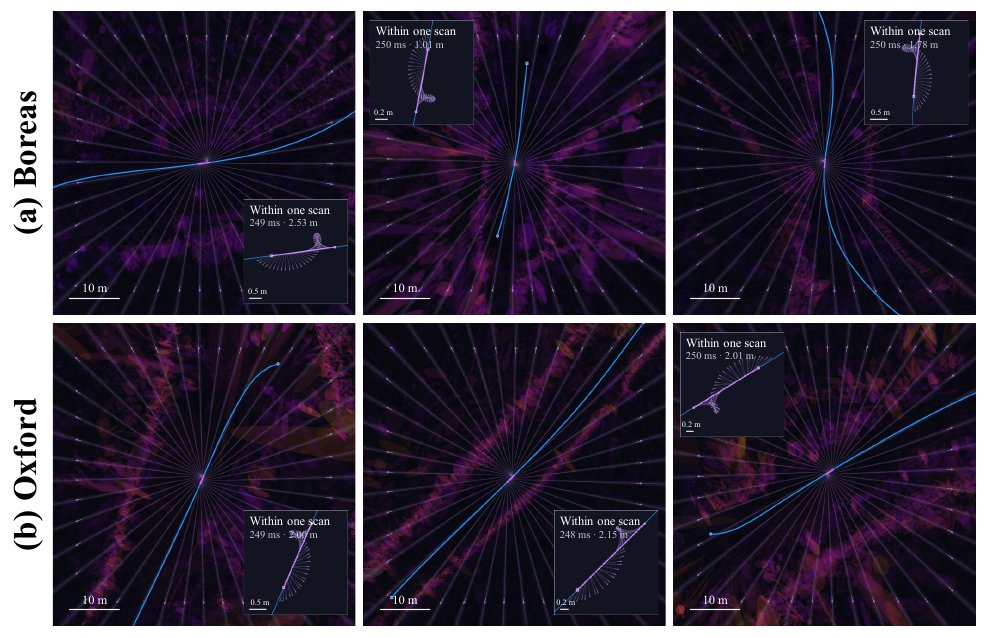}
    \caption{\textbf{Beamwise acquisition under ego-motion.}
    Examples from (a) Boreas and (b) Oxford Radar RobotCar show sampled beams at their individual acquisition poses.
    Blue curves indicate the radar trajectory, while insets magnify the sensor motion during a single scan.}
    \label{fig:supp_beamwise_acquisition}
\end{figure}

\section{Direct-Return Formation}
\label{sec:supp_direct_return_formation}

We provide additional details on the direct-return model in \cref{subsec:direct_return_formation}, covering trajectory interpolation, polar projection, FMCW range--Doppler coupling, and efficient rasterization.

\subsection{Trajectory Interpolation}
\label{subsec:supp_trajectory_interpolation}

We interpolate the supplied radar trajectory in $\mathrm{SE}(3)$ to query the pose and velocity at each beam timestamp $t_{n,h}$.
\Cref{fig:supp_beamwise_acquisition} illustrates how beam origins and directions evolve within a scan.
Let $E_j\in\mathrm{SE}(3)$ denote the discrete trajectory pose at timestamp $s_j$. Assuming a constant body-frame twist over each interval $t\in[s_j, s_{j+1}]$, the interpolated pose is given by
\begin{equation}
    \begin{aligned}
        \Xi_j
        &= \frac{\log(E_j^{-1}E_{j+1})}{s_{j+1}-s_j}, \\
        E(t)
        &= E_j\exp\!\left((t-s_j)\Xi_j\right).
    \end{aligned}
    \label{eq:supp_pose_query}
\end{equation}
Let $\mathbf b_j=(b_{j,x},b_{j,y},b_{j,z})^{\top}$ denote the translational component of the relative twist $\log(E_j^{-1}E_{j+1})$. The corresponding horizontal velocity in the radar frame is
\begin{equation}
    \mathbf v(t)
    = \frac{1}{s_{j+1}-s_j}
      \begin{bmatrix}
          b_{j,x}\\
          b_{j,y}
      \end{bmatrix}.
    \label{eq:supp_velocity_query}
\end{equation}
We use the pose and velocity estimates obtained by interpolation at each beam timestamp $t_{n,h}$ for geometric projection and FMCW range-shift modeling.

\paragraph{Scene Coordinates.}
Given a fixed reference pose $E_{\mathrm{ref}}$, we define the planar radar pose $T(t)$ by extracting the horizontal translation and yaw from $E_{\mathrm{ref}}^{-1}E(t)$, which serves as the shared scene frame for both training and novel-view synthesis.

\subsection{Beamwise Polar Projection}
\label{subsec:supp_beamwise_polar_projection}

Let $T(t_{n,h})=(R_{n,h},\mathbf p_{n,h})$ denote the transform from radar coordinates to the scene frame at beam timestamp $t_{n,h}$.
Embedding this planar pose in three dimensions, we express the mean and covariance of Gaussian $i$ in the corresponding radar frame as
\begin{equation}
    \begin{aligned}
        \mathbf q_{i,n,h}
        &= R_{n,h}^{\top}(\boldsymbol\mu_i-\mathbf p_{n,h}), \\
        \Sigma^{R}_{i,n,h}
        &= R_{n,h}^{\top}\Sigma_iR_{n,h}.
    \end{aligned}
    \label{eq:beam_gaussian_transform}
\end{equation}
For a radar-frame center $\mathbf q=(x,y,z)^{\top}$, define $r=\|\mathbf q\|_2$ and $\varphi=\operatorname{atan2}(y,x)$.
Linearizing the bin-scaled polar map about each transformed center gives
\begin{equation}
    \begin{aligned}
        \pi(\mathbf q)
        &= (r/\Delta_r,\,\varphi/\Delta_\theta)^{\top}, \\
        C_{i,n,h}
        &= J_{i,n,h}\Sigma^{R}_{i,n,h}J_{i,n,h}^{\top}
        + \epsilon I_2,
    \end{aligned}
    \label{eq:beam_polar_projection}
\end{equation}
where $\Delta_r$ and $\Delta_\theta$ are the range and angular sampling resolutions, and $\epsilon$ is a fixed covariance floor.
The projection Jacobian $J_{i,n,h}=J(\mathbf q_{i,n,h})$ is obtained from
\begin{equation}
    J(\mathbf q)=
    \begin{bmatrix}
        \frac{x}{\Delta_r r}
        &\frac{y}{\Delta_r r}
        &\frac{z}{\Delta_r r}\\[4pt]
        \frac{-y}{\Delta_\theta(x^2+y^2)}
        &\frac{x}{\Delta_\theta(x^2+y^2)}
        &0
    \end{bmatrix}.
    \label{eq:supp_polar_jacobian}
\end{equation}

For range bin $k\in\{0,\ldots,W-1\}$ of beam $h$, the residual and Gaussian response are
\begin{equation}
    \begin{aligned}
        \mathbf e_{i,n,h,k}
        &= \begin{bmatrix}
            r^{\mathrm{obs}}_{i,n,h}/\Delta_r-k \\
            \operatorname{wrap}(\varphi_{i,n,h}-\theta_{n,h})/\Delta_\theta
        \end{bmatrix}, \\
        K_{i,n,h,k}
        &= \exp\!\left(
            -\tfrac12
            \mathbf e_{i,n,h,k}^{\top}
            C_{i,n,h}^{-1}
            \mathbf e_{i,n,h,k}
        \right),
    \end{aligned}
    \label{eq:beam_gaussian_kernel}
\end{equation}
where $\operatorname{wrap}$ returns the shortest signed angular difference.
To render beam $h$ at its measured azimuth $\theta_{n,h}$, we evaluate the 1D range profile of each projected Gaussian with range center $r^{\mathrm{obs}}_{i,n,h}$ (\cref{eq:beam_doppler_shift}). Along this fixed-azimuth slice, the angular residual and covariance $C_{i,n,h}$ remain constant across range bins $k$, whereas the range residual varies linearly with $k$. Retaining the full $2\times 2$ covariance in \cref{eq:beam_gaussian_kernel} preserves the range--azimuth coupling of each Gaussian footprint.
Because each slice depends on the beam's acquisition state at $t_{n,h}$, a Gaussian contributing to multiple beams is reprojected separately under each beam's pose and velocity.

\begin{figure*}[t]
    \centering
    \includegraphics[width=\textwidth]{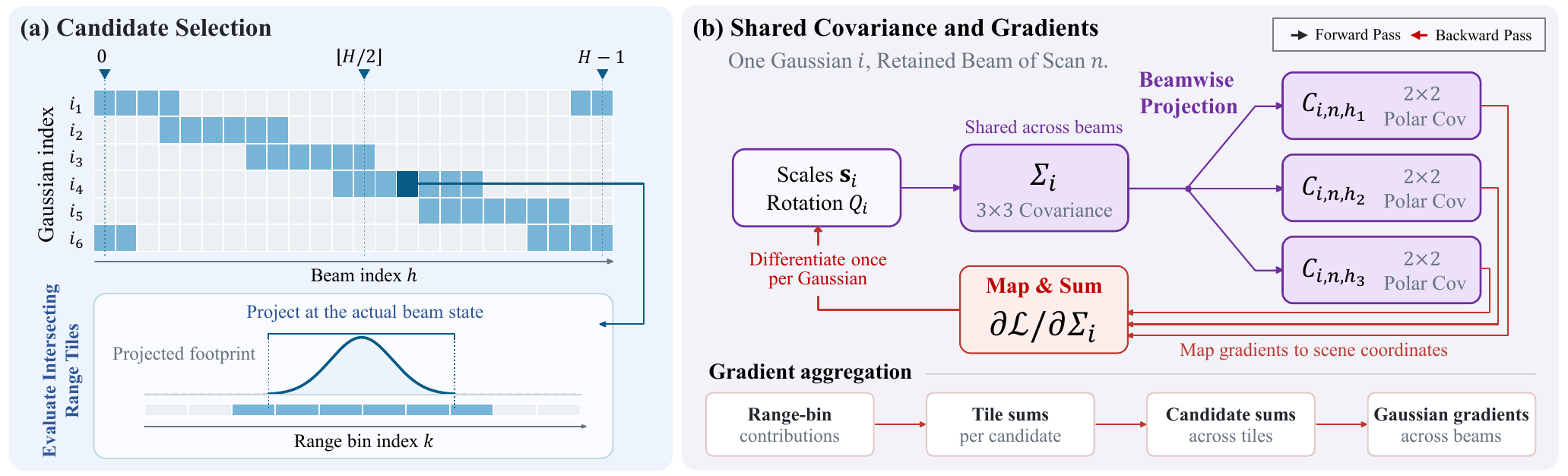}
    \caption{\textbf{Efficient beamwise rasterization.} \textbf{(a) Candidate selection and tile culling:} Candidate beam bands estimated from sparse probe poses restrict exact projection and kernel evaluation to retained Gaussian--beam pairs and intersecting range tiles. \textbf{(b) Covariance reuse and gradient aggregation:} The scene-frame covariance $\Sigma_i$ is computed once and shared across candidate beams, while per-beam covariance gradients are accumulated at $\Sigma_i$ before backpropagating to scale and rotation parameters.}
    \label{fig:supp_efficient_rasterization}
\end{figure*}

\subsection{FMCW Range-Shift Derivation}
\label{subsec:supp_fmcw_range_shift}

Following the FMCW signal model in \cref{sec:supp_radar_imaging}, consider an up-chirp with frequency slope $\kappa=B_{\mathrm c}/T_{\mathrm c}$, carrier frequency $f_{\mathrm c}$, and wavelength $\lambda=c/f_{\mathrm c}$.
Let $u$ denote the radial range rate (with $u>0$ indicating recession). To first order, the Doppler shift $f_{\mathrm D}$ and beat frequency $f_{\mathrm b}$ satisfy
\begin{equation}
    \begin{aligned}
        f_{\mathrm D} &= -\frac{2u}{\lambda},\\
        f_{\mathrm b}
        &\simeq \frac{2\kappa r}{c}-f_{\mathrm D}.
    \end{aligned}
    \label{eq:supp_doppler_beat}
\end{equation}
Mapping $f_{\mathrm b}$ to range under the static-scene assumption yields the apparent range:
\begin{equation}
    \begin{aligned}
        r^{\mathrm{obs}}
        &= \frac{c f_{\mathrm b}}{2\kappa}
         \simeq r+\beta_{\mathrm F}u,\\
        \beta_{\mathrm F}
        &= \frac{f_{\mathrm c}}{\kappa}
         = \frac{f_{\mathrm c}T_{\mathrm c}}{B_{\mathrm c}}.
    \end{aligned}
    \label{eq:supp_fmcw_range_shift}
\end{equation}
where the coupling coefficient $\beta_{\mathrm F}$ has units of seconds.
Note that under our recession-positive convention ($u>0$), \cref{eq:supp_fmcw_range_shift} serves as a forward model that maps true geometric range $r$ to apparent range $r^{\mathrm{obs}}$, whereas Burnett~\etal~\cite{burnettWeNeedCompensate2021a} formulate the inverse correction from measured to geometric range under an approach-positive convention.
While the nominal Navtech radar parameters ($f_{\mathrm c}=76.5$\,GHz, $B_{\mathrm c}=1$\,GHz, and $T_{\mathrm c}\simeq1/1600$\,s) give $\beta_{\mathrm F}\simeq0.0478$\,s, we adopt the calibrated value $\beta_{\mathrm F}=0.049$\,s from Burnett~\etal~\cite{burnettWeNeedCompensate2021a} across all datasets for consistency.

For a static scene, the radial range rate along beam direction $\mathbf d_{n,h}$ is $u_{n,h}=-\mathbf d_{n,h}^{\top}\mathbf v(t_{n,h})$ (\cref{eq:beam_doppler_shift}).
All Gaussians evaluated on beam $h$ thus share a uniform range offset $\beta_{\mathrm F}u_{n,h}$ that shifts their projected range centers without altering their geometric covariances.
These Doppler-shifted centers $r^{\mathrm{obs}}_{i,n,h}$ directly anchor the structured artifact branches: the saturation source is evaluated at $r^{\mathrm{obs}}_{i,n,h}$, and the order-$m$ repeat lobe is placed at $m r^{\mathrm{obs}}_{i,n,h}$.

\subsection{Efficient Rasterization}
\label{subsec:supp_efficient_rasterization}

Because beamwise rendering evaluates each scene Gaussian across multiple acquisition states within a scan, exhaustive pairing incurs substantial compute and memory overhead.
We mitigate this cost through probe-based candidate pruning, scene-covariance caching, and tile-level gradient reduction (\cref{fig:supp_efficient_rasterization}).

\paragraph{Candidate Selection.}
A Gaussian typically contributes to only a narrow angular neighborhood, so exhaustive pairing spends computation and memory on many pairs outside its projected support.
To avoid dense allocation over all $N_G \times H$ Gaussian--beam pairs, we first evaluate each Gaussian at a small number of probe poses per scan to estimate its projected angular center and extent.
Accounting for azimuthal wrap-around, these estimates define a compact candidate beam interval for each Gaussian.
Only the retained Gaussian--beam pairs are allocated in memory, projected under their exact acquisition states, and evaluated within the 1D range tiles intersecting their footprints (with discrete candidate and tile assignments treated as fixed during backpropagation).

\paragraph{Covariance Reuse.}
While each retained pair requires a beam-specific 2D covariance $C_{i,n,h}$ via \cref{eq:beam_gaussian_transform,eq:beam_polar_projection}, the 3D scene-frame covariance $\Sigma_i$ depends only on the Gaussian's scale and rotation parameters.
Recomputing and storing this shared covariance separately for every pair incurs redundant computation and memory usage.
We therefore compute and cache $\Sigma_i$ once per Gaussian in the forward pass and reuse it across all candidate beams.
Symmetrically, during backpropagation, gradients with respect to $C_{i,n,h}$ are first mapped back and accumulated into $\partial\mathcal L/\partial\Sigma_i$ across all retained beams before propagating to the scale and rotation parameters once per Gaussian.

\paragraph{Gradient Aggregation.}
Each beam's range profile is partitioned into contiguous 1D range tiles.
Neighboring bins contribute to the same candidate gradients, but aggregating these contributions through shared memory incurs repeated memory accesses and synchronization.
During the backward pass, bin-level gradient contributions within each tile are first reduced in registers to a single tile-local gradient per Gaussian--beam pair, and then accumulated across tiles and candidate beams into the global per-Gaussian gradient buffers.
This register-based reduction reduces synchronization and shared-memory traffic.

\section{Structured Artifact Generation}
\label{sec:supp_structured_generation}

We detail the physical rationale and empirical observations underlying the structured-artifact models in \cref{subsec:structured_generation}.

\subsection{Modeling Rationale}
\label{subsec:supp_artifact_rationale}

\begin{figure}[t]
    \centering
    \includegraphics[width=\columnwidth]{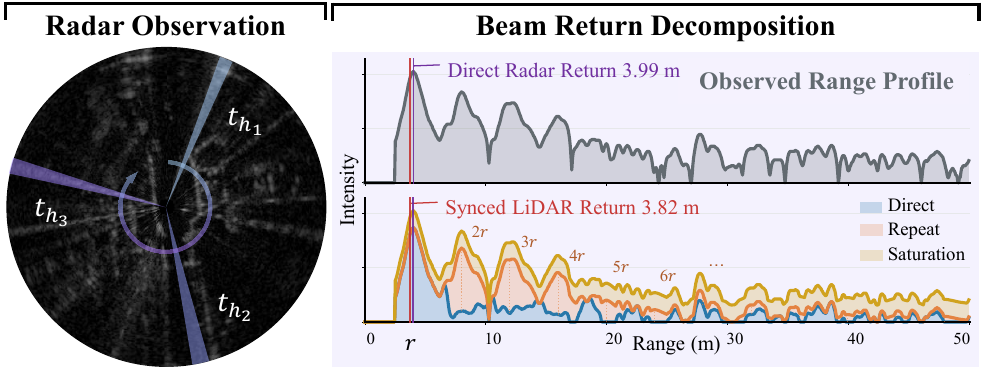}
    \caption{\textbf{Beam return decomposition.} For the highlighted beam at $t_{h_3}$, we show an illustrative decomposition into direct returns, repeated echoes, and a saturation-like baseline.
    The synchronized LiDAR return (red) provides a geometric reference.}
    \label{fig:return_decomposition}
\end{figure}

An observed beam profile and its illustrative decomposition are shown in \cref{fig:return_decomposition}.
Scene returns can excite structured responses beyond their direct range support through receiver saturation and repeated propagation~\cite{kungRadarSplatRadarGaussian2025b,zhangScanDenoisingNormal2023a}.
We therefore associate artifact sources with the Gaussians that produce these returns, linking artifact generation to the same scene structure and beamwise acquisition conditions.
For saturation, the scene return provides the excitation to the receiver; for repeated echoes, it anchors the spatially related responses.

The shared propensities $\pi_i^{\mathrm{sat}}$ and $\pi_i^{\mathrm{rep}}$ describe each source's persistent tendency to generate these responses.
Sharing them across observations constrains each Gaussian to one set of artifact parameters, while its projected direct-return contributions determine the excitation under each beam's pose and velocity.
Applying the propensities before summation in \cref{eq:artifact_source_response} preserves this source-level association and allows the model to synthesize view-dependent artifacts under novel acquisition conditions.

\subsection{Saturation-Like Baseline}
\label{subsec:supp_saturation_baseline}

The saturation branch summarizes the propensity-weighted range profile into a beam-level excitation $z_{n,h}$ using $\operatorname{TopMean}_q$ (\cref{eq:saturation_baseline}), emphasizing strong returns while reducing dependence on a single peak by averaging the top $q$ range bins.
We then map this excitation to a smooth, bounded lift $1-\exp(-z_{n,h})$, which vanishes at zero excitation and increases monotonically, and apply the lift across the valid range defined by $\mathbf V_n$ to represent the beam-wide baseline elevation.

\subsection{Repeated Echoes}
\label{subsec:supp_repeated_echoes}

\begin{figure}[t]
    \centering
    \includegraphics[width=\columnwidth]{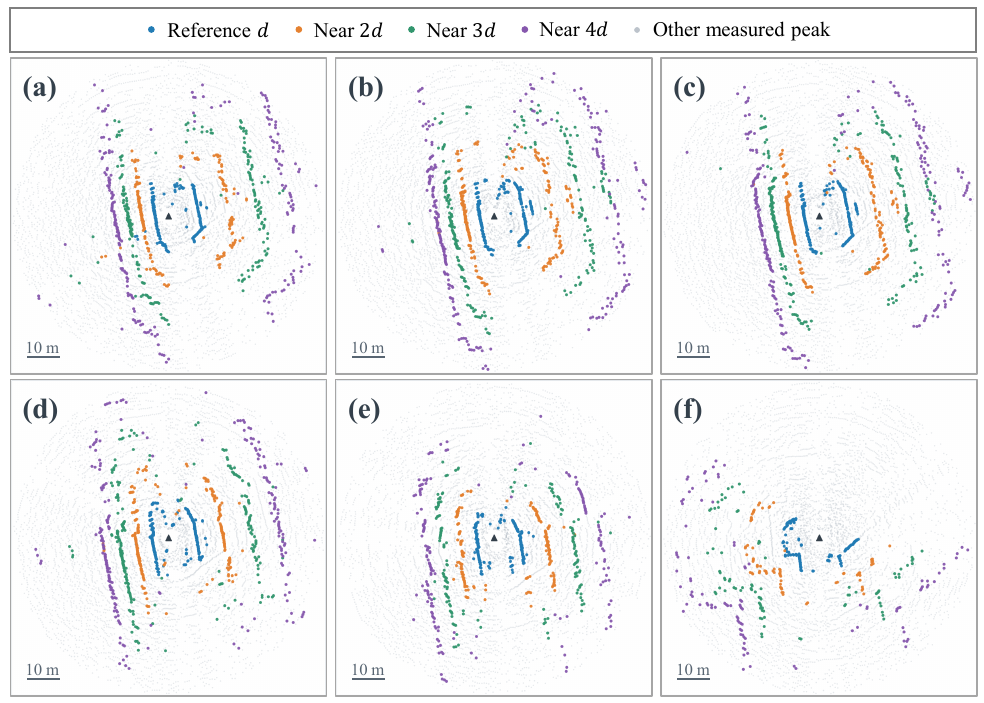}
    \caption{\textbf{Observed repeated-echo contours.}
    Six scans of the same Boreas scene are shown in Cartesian coordinates.
    Blue marks reference peaks at range $d$ along each beam; orange, green, and purple mark independently detected peaks near $2d$, $3d$, and $4d$.
    Gray points denote other measured peaks; black triangles mark the radar origin.}
    \label{fig:supp_repeat_contours}
\end{figure}

We examine repeated echoes in a 40-scan Boreas segment (sequence \texttt{2021-09-02-11-42}, frames 27--66). We detect intensity peaks independently along each measured beam profile and select the strongest peak within $[3, 12.5]$\,m as the reference reflector at range $d$.
As shown in \cref{fig:supp_repeat_contours}, measured peaks near $2d$, $3d$, and $4d$ trace corresponding contours across neighboring azimuths and successive observations of the same scene.

\begin{figure}[t]
    \centering
    \includegraphics[width=\columnwidth]{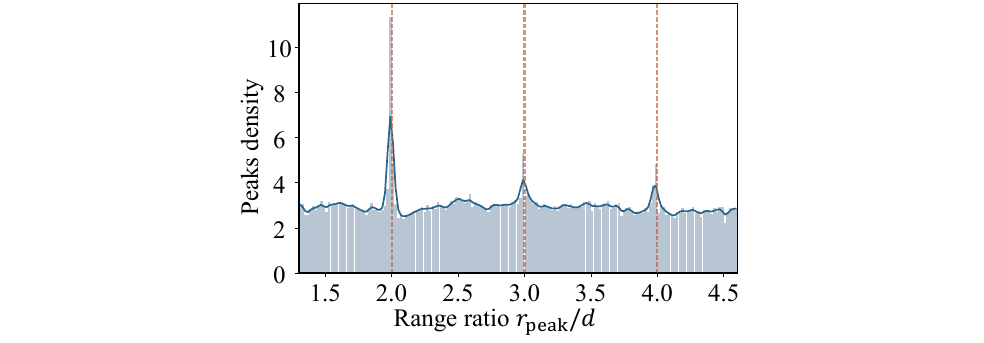}
    \caption{\textbf{Distribution of measured peak-range ratios.}
    Peak density is the histogram count normalized by the number of beams that can observe each ratio bin and by its width.
    The curve shows the smoothed histogram; dashed lines mark integer ratios.}
    \label{fig:supp_repeat_range_ratios}
\end{figure}

Across all 7,611 beams containing a valid reference peak in this segment, we collect all 73,913 unfiltered peak-range ratios $r_{\mathrm{peak}}/d\in[1.3,4.6]$. 
The resulting distribution in \cref{fig:supp_repeat_range_ratios} has its three most prominent modes near 2, 3, and 4. Together with the spatial contours in \cref{fig:supp_repeat_contours}, this empirical regularity supports modeling repeated echoes with centers aligned with the source azimuth and placed at integer multiples of the apparent range.

Physically, an idealized return that repeats the same radar--reflector round trip $m$ times has equivalent range $r_m\simeq mr$ and range rate $u_m\simeq mu$.
Under the FMCW mapping in \cref{eq:supp_fmcw_range_shift}, its apparent range is therefore
\begin{equation}
    \begin{aligned}
        r_m^{\mathrm{obs}}
        &\simeq r_m+\beta_{\mathrm F}u_m \\
        &\simeq m(r+\beta_{\mathrm F}u)
         =m r^{\mathrm{obs}}.
    \end{aligned}
    \label{eq:supp_repeat_apparent_range}
\end{equation}
Consequently, centering the order-$m$ repeat lobe at $m r^{\mathrm{obs}}_{i,n,h}$ in \cref{eq:artifact_source_response} naturally accounts for the multiplied Doppler shift $m\beta_{\mathrm F}u_{n,h}$.

Finally, we approximate each repeat lobe by a translated copy of the projected source kernel, retaining its azimuth and covariance $C_{i,n,h}$ across orders.
This shared-footprint approximation couples the local response shapes to the same projected Gaussian.
The propensity $\pi_i^{\mathrm{rep}}$ governs the overall repeat strength of Gaussian $i$, while the fixed weights $w_m$ in \cref{eq:repeat_response} describe relative attenuation across orders.

\section{Optimization and Inference}
\label{sec:supp_learning}

We supplement \cref{subsec:optimization_inference} with the occupancy representation, exact loss definitions, and inference procedures.

\subsection{Occupancy Representation}
\label{subsec:supp_occupancy_representation}

Both the direct-return intensity $D$ and the opacity mass $M$ are accumulated from the same projected Gaussian kernels (\cref{eq:direct_beam_rendering,eq:occupancy_readout}). The intensity weights $c_i$ determine the radiometric contribution of each source to $D$, whereas $M=\sum_i\alpha_i$ accumulates their spatial support through geometry and opacity. The occupancy regularizer therefore constrains this support independently of the direct-return intensities and artifact propensities.

Because overlapping Gaussian contributions can yield $M>1$, the exponential mapping $O=1-\exp(-\beta_{\mathrm O}M)$ in \cref{eq:bounded_occupancy} converts the accumulated mass into a support measure in $[0,1)$, retaining an approximately linear response $O\approx\beta_{\mathrm O}M$ at low mass and saturating as overlap increases.
During training, $M$ is evaluated under the same beam poses and FMCW range shifts as the observation prediction, so the occupancy penalties constrain support in the corresponding measurement coordinates.

\subsection{Learning Objective}
\label{subsec:supp_learning_objective}

Let $\mathcal T$ be the training scan indices and $N_{\mathrm T}=|\mathcal T|$.
For a per-bin quantity $X$, the aggregation operators in the main paper are
\begin{equation}
    \begin{aligned}
        \langle X\rangle
        &= \frac{\gamma}{N_{\mathrm T}}\sum_{n\in\mathcal T}
           \frac{1}{HW}\sum_{h,k}X_{n,h,k}, \\
        \langle X\rangle_V
        &= \frac{\gamma}{N_{\mathrm T}}\sum_{n\in\mathcal T}
           \frac{\sum_{h,k}V_{n,k}X_{n,h,k}}
                {\max(H\sum_k V_{n,k},1)},
    \end{aligned}
    \label{eq:supp_loss_aggregation}
\end{equation}
where $V_{n,k}$ excludes the near-range blind zone and $\gamma$ is a fixed scale factor. Averaging within each scan and normalizing by $N_{\mathrm T}$ keeps the weighting convention independent of the number of training scans.
The image reconstruction loss is
\begin{equation}
    \begin{aligned}
        \mathcal L_{\mathrm{rec}}
        &= (1-\lambda_{\mathrm{ssim}})
           \langle |\widehat I-I|\rangle \\
        &\quad + \lambda_{\mathrm{ssim}}\frac{\gamma}{N_{\mathrm T}}
        \sum_{n\in\mathcal T}\bigl[1-\operatorname{SSIM}(\widehat I_n,I_n)\bigr].
    \end{aligned}
    \label{eq:supp_reconstruction_loss}
\end{equation}
For the image-domain regularizers, $\mathcal L_{\mathrm{occ}}$ uses the masked operator $\langle\cdot\rangle_V$ to evaluate support outside the near-range blind zone, with base-two entropy $H_2(O)=-O\log_2 O-(1-O)\log_2(1-O)$ and $H_2(0)=H_2(1)=0$.
Repeat vacating in \cref{eq:repeat_vacating} uses the full-image operator $\langle\cdot\rangle$, as does reconstruction, and weights the direct-return penalty with a soft mask that reaches $U=1/2$ at $A^{\mathrm{rep}}=\tau_{\mathrm v}$ and approaches one for stronger repeat responses.

For positive Gaussian scales $s_{i,d}$, $d\in\{1,2,3\}$, let $\bar s_i=\tfrac13\sum_d s_{i,d}$.
The scale penalty is
\begin{equation}
    \begin{aligned}
        \mathcal L_{\mathrm{scale}}
        &= \frac{\lambda_{\mathrm{size}}}{3N_G}
           \sum_{i,d}\max(s_{i,d}-s_{\max},0) \\
        &\quad + \frac{\lambda_{\mathrm{iso}}}{3N_G}
           \sum_{i,d}|s_{i,d}-\bar s_i|.
    \end{aligned}
    \label{eq:supp_scale_regularization}
\end{equation}
The two terms penalize scales above $s_{\max}$ and deviations from the mean scale of each Gaussian, respectively.

We optimize $(\mathcal G,\Pi)$ with \cref{eq:learning_objective} by accumulating gradients over all training scans and including the scene-level saturation and scale penalties once before a single parameter update.

\subsection{Reconstruction and Synthesis}
\label{subsec:supp_reconstruction_synthesis}

For observation synthesis, we query the target pose and velocity at each beam timestamp and express the poses in the fixed scene frame defined in \cref{subsec:supp_trajectory_interpolation}.
The frozen parameters $(\mathcal G,\Pi)$ then generate the direct, saturation, and repeat responses under these acquisition states, yielding the full prediction in \cref{eq:beam_observation}.

\begin{algorithm}[t]
    \caption{Scene Reconstruction and Radar Synthesis}
    \label{alg:supp_scene_optimization}
    \small
    \newcommand{\suppalgstep}[2]{\item\hspace*{#1em}\parbox[t]{\dimexpr\linewidth-#1em\relax}{#2}}
    \textbf{Input:} Training scans $\{I_n\}_{n\in\mathcal T}$ and beam states $\{\mathbf a_{n,h}\}$; target states $\{\mathbf a_{\star,h}\}$; geometry query pose $T_\star$.\par
    \textbf{Output:} Shared scene $(\mathcal G,\Pi)$, synthesized scan $\widehat I_\star$, and BEV occupancy $O_\star^{\mathrm{BEV}}$.
    \begin{enumerate}[label=\arabic*:,leftmargin=1.6em,labelsep=0.4em,itemsep=2pt,topsep=4pt,parsep=0pt]
        \suppalgstep{0}{Initialize $\mathcal G$ by intensity-weighted sampling and beamwise back-projection; initialize $\Pi$.}
        \suppalgstep{0}{$\Theta\gets(\mathcal G,\Pi)$}
        \suppalgstep{0}{\textbf{for} each optimization iteration \textbf{do}}
        \suppalgstep{1}{$\mathbf g\gets\mathbf 0$}
        \suppalgstep{1}{\textbf{for} each training scan $n\in\mathcal T$ \textbf{do}}
        \suppalgstep{2}{Project $\mathcal G$ under $\{\mathbf a_{n,h}\}_h$ and evaluate $\alpha_{i,n}^{(m)}$ for $m\in\{1\}\cup\mathcal M$.}
        \suppalgstep{2}{$D_n\gets\sum_i c_i\alpha_{i,n}^{(1)}$,\quad $M_n\gets\sum_i\alpha_{i,n}^{(1)}$}
        \suppalgstep{2}{\textit{Source stop-gradient:}\par $L_n^{(b,m)}\gets\sum_i\pi_i^b\operatorname{sg}\!\left(c_i\alpha_{i,n}^{(m)}\right)$}
        \suppalgstep{2}{Form $A_n^{\mathrm{sat}}$ and $A_n^{\mathrm{rep}}$ from $L_n^{(b,m)}$ using \cref{eq:saturation_baseline,eq:repeat_response}.}
        \suppalgstep{2}{$\widehat I_n\gets D_n+A_n^{\mathrm{sat}}+A_n^{\mathrm{rep}}$}
        \suppalgstep{2}{$O_n\gets 1-\exp(-\beta_{\mathrm O}M_n)$}
        \suppalgstep{2}{\textit{Repeat-mask stop-gradient:}\par $U_n\gets\operatorname{sg}\!\left(\dfrac{(A_n^{\mathrm{rep}})^2}{(A_n^{\mathrm{rep}})^2+\tau_{\mathrm v}^2}\right)$}
        \suppalgstep{2}{Compute $\ell_n$ from $(\widehat I_n,I_n,O_n,U_nD_n)$.}
        \suppalgstep{2}{$\mathbf g\gets\mathbf g+\dfrac{\gamma}{N_{\mathrm T}}\nabla_\Theta\ell_n$}
        \suppalgstep{1}{\textbf{end for}}
        \suppalgstep{1}{$\mathbf g\gets\mathbf g+\nabla_\Theta\!\left(\lambda_{\mathrm{sat}}\mathcal L_{\mathrm{sat}}+\mathcal L_{\mathrm{scale}}\right)$}
        \suppalgstep{1}{$\Theta\gets\operatorname{AdamUpdate}(\Theta,\mathbf g)$ \quad\textit{One update}}
        \suppalgstep{0}{\textbf{end for}}
        \suppalgstep{0}{Freeze $(\mathcal G,\Pi)$.}
        \suppalgstep{0}{\textbf{Observation synthesis:}}
        \suppalgstep{1}{$\widehat I_\star\gets\operatorname{Stack}_h\!\left[\mathcal S(\mathcal G,\Pi;\mathbf a_{\star,h})\right]$}
        \suppalgstep{0}{\textbf{Geometry reconstruction:}}
        \suppalgstep{1}{Evaluate $M_\star$ with all beams at $T_\star$ and FMCW range shifts disabled.}
        \suppalgstep{1}{$O_\star\gets 1-\exp(-\beta_{\mathrm O}M_\star)$}
        \suppalgstep{1}{$O_\star^{\mathrm{BEV}}\gets\operatorname{BilinearBEV}(O_\star)$}
    \end{enumerate}
\end{algorithm}

For geometry reconstruction, we query the scene's spatial support in a single radar frame by recomputing $M$ with all beams at the same pose and FMCW range shifts disabled.
We preserve the occupancy definition used during training by applying the bounded mapping in \cref{eq:bounded_occupancy} with the same $\beta_{\mathrm O}$ before bilinearly resampling the resulting polar occupancy onto a Cartesian BEV grid.

\section{Pseudocode}
\label{sec:supp_pseudocode}

\Cref{alg:supp_scene_optimization} summarizes scene optimization and the two inference procedures.
Within each scan, we suppress the beam and range-bin indices in $\alpha_{i,n}^{(m)}$ and $L_n^{(b,m)}$, which denote polar response arrays evaluated under the individual beam states.
Source responses are formed for $(b,m)=(\mathrm{sat},1)$ and $(\mathrm{rep},m)$ with $m\in\mathcal M$.
The single-scan loss $\ell_n$ combines reconstruction, occupancy regularization, and weighted repeat vacating from \cref{sec:supp_learning} using only spatial means within scan $n$; the cross-scan factor $\gamma/N_{\mathrm T}$ is applied once when accumulating gradients.

\section{Detailed Experimental Setup}
\label{sec:supp_experimental_setup}

\subsection{Datasets}
\label{subsec:supp_datasets}

We supplement the dataset descriptions in \cref{subsec:experimental_setup} with the selected weather and lighting conditions, acquisition settings, and recording sizes, which are summarized in \cref{tab:supp_dataset_settings}.

\input{tab/suppl/dataset_settings}

% Segment groups: tools/boreas_segments_radarsplat.txt; corroborated by
% https://github.com/umautobots/radarsplat#prepare-dataset
We use the 13 source segments selected by RadarSplat~\cite{kungRadarSplatRadarGaussian2025b} from 5 Boreas sequences~\cite{burnettBoreasMultiseasonAutonomous2023}, with 40 consecutive scans per segment. The selection comprises 7 segments from 2 sunny sequences, 2 rainy segments, 2 snowy segments, and 2 nighttime segments. It therefore covers both adverse weather and changes in illumination, including daylight and nighttime driving.

% Segment groups: tools/orr_segments_radarsplat.txt. Four sequence conditions are corroborated by Table I of https://www.cs.ox.ac.uk/files/12836/RadarLoc.pdf.
% The remaining 2019-01-10-14-50-05 overcast label is our protocol grouping, consistent with the official preview; it is not an official weather annotation.
Similarly, we select 13 segments of 40 consecutive scans from 5 Oxford Radar RobotCar sequences recorded in January 2019~\cite{barnesOxfordRadarRobotCar2020a}. These comprise 6 segments from 2 sunny sequences, 3 from a rainy sequence, and 4 from 2 overcast sequences. This selection extends the evaluation across weather conditions to a second urban driving dataset acquired with a different scanning-radar model.

\begin{figure}[t]
    \centering
    \includegraphics[width=\columnwidth]{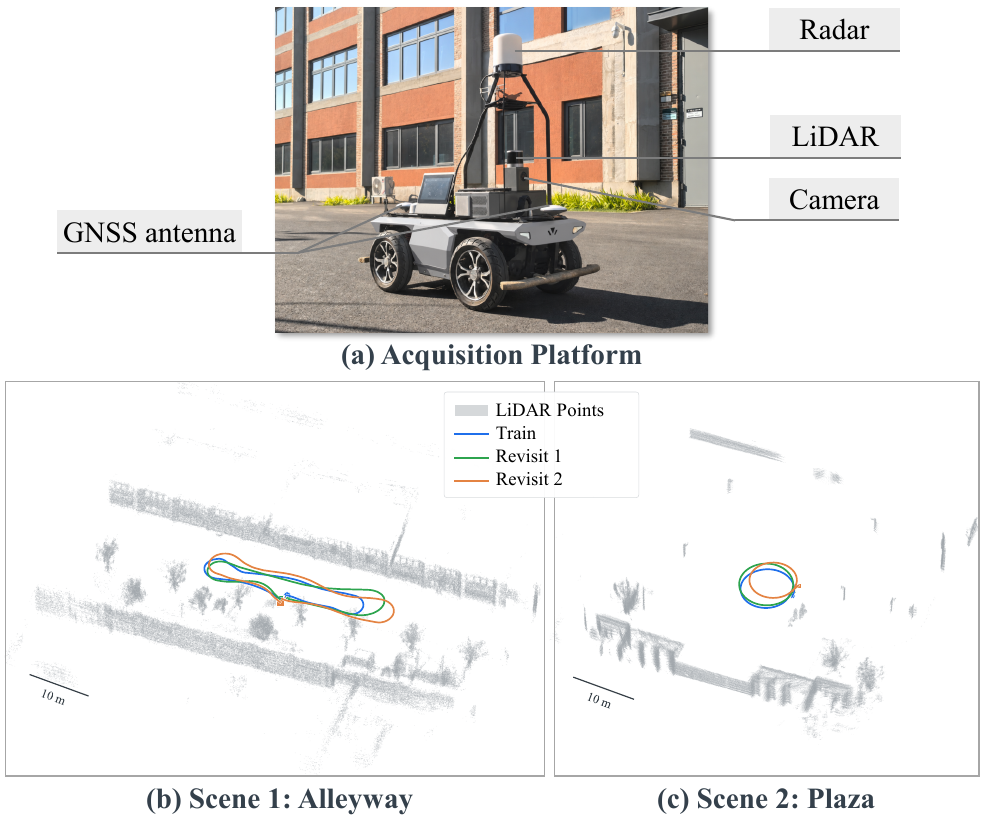}
    \caption{\textbf{Nankou data collection.}
    (a) Mobile platform equipped with scanning radar, LiDAR, and a GNSS receiver.
    (b,c) Alleyway and Plaza, with the mapping trajectory (blue) and two revisit trajectories (green and orange) overlaid on LiDAR point clouds (gray).
    The Gaussian map is reconstructed from the first traversal and evaluated on the two revisits without further optimization.}
    \label{fig:supp_nankou_experiment}
\end{figure}

Our Nankou recordings cover two scenes, \emph{Alleyway} and \emph{Plaza}, acquired using a mobile collection cart equipped with scanning radar, LiDAR, and a GNSS receiver. Each scene contains 3 traversals along different trajectories at low ($\approx0.5$~m/s), medium ($\approx2.0$~m/s), and high ($\approx2.5$~m/s) speeds, providing repeated observations for scene-level reconstruction and revisit evaluation. After trimming stationary intervals at the beginning and end of the recordings, Alleyway contains 560 radar scans in its mapping traversal and 210 and 147 scans in its 2 revisits; the corresponding counts for Plaza are 270, 102, and 57. \Cref{fig:supp_nankou_experiment} shows the acquisition platform and the mapping and revisit trajectories overlaid on LiDAR point clouds for both scenes.

\subsection{Evaluation Protocols}
\label{subsec:supp_evaluation_protocols}

\begin{figure*}[t]
    \centering
    \includegraphics[width=\textwidth]{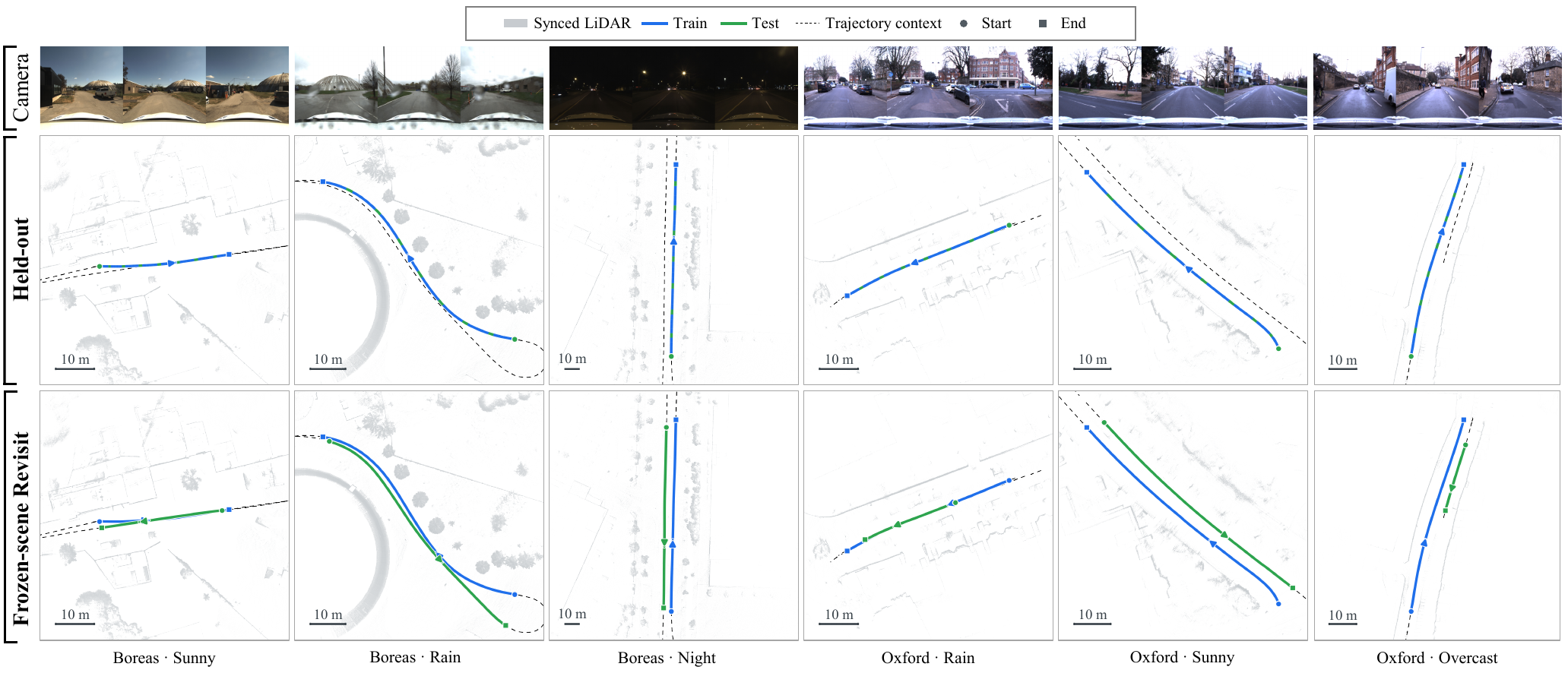}
    \caption{\textbf{Held-out and frozen-scene revisit evaluation on Boreas and Oxford.}
    Representative camera views (top) show acquisition conditions.
    Held-out evaluation (middle) reserves every fifth scan for testing within the same segment.
    Frozen-scene revisit (bottom) trains on all source scans and evaluates a temporally disjoint traversal of the same location, keeping scene and artifact-source parameters fixed.
    Blue and green mark training and test scans, respectively; gray points show synchronized LiDAR, and arrows indicate travel direction.}
    \label{fig:supp_evaluation_protocol}
\end{figure*}

\Cref{fig:supp_evaluation_protocol} illustrates the held-out and frozen-scene revisit protocols on representative Boreas and Oxford scenes across weather and lighting conditions.

\input{tab/suppl/acquisition_state_differences}

\paragraph{Revisit Segments Extraction.}
For frozen-scene revisit, we pair each source segment with a temporally disjoint visit to a 25\,m corridor around its trajectory within the same sequence.
We obtain 13 source--target pairs for Boreas and 11 for Oxford; the two Oxford sources without a valid target are excluded from revisit comparisons.
The selected revisits exhibit substantial differences in acquisition state relative to their sources (\cref{tab:supp_acquisition_state_differences}).
The table reports planar position distances, absolute wrapped heading differences, and absolute differences in planar speed between spatially matched source and target scans.

\paragraph{Target-Window Reference.}
The target-window reference applies the standard held-out protocol to the target segment and evaluates the same test scans as frozen-scene revisit, providing a reference for reconstruction quality when training observations from the target traversal are available.

\paragraph{Efficiency Evaluation.}
We benchmark training efficiency on a representative Boreas segment (32 training scans, 16,000 Gaussians) using a single NVIDIA RTX~4090 GPU. We report the pure optimization time for 2,000 iterations. Peak memory consumption is recorded as the maximum GPU memory allocated by PyTorch during training, encompassing the cached scans, model parameters, computation graphs, and optimizer states. Each configuration is evaluated over a complete training run with explicit GPU synchronization at all timing boundaries.

For inference, we evaluate rendering throughput for individual $400\times839$ polar scans on the same scene and hardware. The measured runtime includes both beamwise acquisition-state construction and full scan synthesis with both artifact branches enabled, while excluding non-rendering overhead such as data and model loading, metric evaluation, and file export. After GPU warm-up, we report the median throughput across 5 independent runs.

\subsection{Metrics}
\label{subsec:supp_metrics}

We expand on the metrics introduced in \cref{subsec:experimental_setup}, clarifying their definitions and evaluation purposes, with particular attention to artifact-region PSNR and the rationale for using F1 in place of Acc.

Scores are first averaged over scans within each evaluation segment or traversal. We then weight segments equally for Boreas and Oxford, and the two revisit traversals equally within each Nankou scene.

\paragraph{Image Synthesis Metrics.}
Peak signal-to-noise ratio (PSNR) measures pixelwise intensity fidelity, assessing how accurately synthesized returns reproduce measured radar signal strengths.
For intensities normalized to $[0,1]$, PSNR is $-10\log_{10}(\mathrm{MSE})$ in dB, where MSE is the mean squared prediction error.

Structural similarity (SSIM)~\cite{wangImageQualityAssessment2004} compares local luminance, contrast, and structure to assess preservation of the shapes and spatial arrangement of radar returns.
We use an $11\times11$ Gaussian window with standard deviation $1.5$.

Learned perceptual image patch similarity (LPIPS)~\cite{zhangUnreasonableEffectivenessDeep2018} measures similarity in pretrained AlexNet feature space, complementing pixelwise intensity and local structural comparisons.
Each single-channel polar image is replicated into three channels for this metric.

Higher PSNR and SSIM and lower LPIPS indicate better synthesis. All three metrics are computed over the full normalized polar arrays, with predictions clipped to $[0,1]$ and bins below $2.5$\,m zeroed in both images.

Because full-image averages can dilute errors localized to corrupted azimuths, we additionally report $\mathrm{PSNR}_{\mathrm{sat}}$ and $\mathrm{PSNR}_{\mathrm{rep}}$ on observations affected by saturation-like baselines and repeated echoes, respectively. Following the fixed FFT-based preprocessing detectors in RadarSplat~\cite{kungRadarSplatRadarGaussian2025b}, saturation- and repeat-affected beams are identified from the measured scans, independently of predictions.
Specifically, for the unnormalized FFT magnitude of each observed range profile, saturation requires a DC-to-half-spectrum magnitude ratio above $0.21$; repeat detection requires a ratio above $0.2$ and a half-spectrum peak above $30$ after excluding frequency indices $0$, $1$, and $2$.
Let $\Omega_n^b$, $b\in\{\mathrm{sat},\mathrm{rep}\}$, contain all range bins in the configured $2.5$--$50$\,m interval on valid beams detected for type $b$ in scan $n$.
With $\widehat I_n^{\mathrm c}=\operatorname{clip}(\widehat I_n,0,1)$, we define
\begin{equation}
    \begin{aligned}
        \mathrm{MSE}_{n,b}
        &= \frac{1}{|\Omega_n^b|}
           \sum_{(h,k)\in\Omega_n^b}
           \bigl(\widehat I^{\mathrm c}_{n,h,k}-I_{n,h,k}\bigr)^2, \\
        \mathrm{PSNR}_{n,b}
        &= -10\log_{10}\!\left(\mathrm{MSE}_{n,b}\right).
    \end{aligned}
    \label{eq:supp_artifact_psnr}
\end{equation}
These scores compare the complete prediction $\widehat I_n=D_n+A_n^{\mathrm{sat}}+A_n^{\mathrm{rep}}$ with the measured scan and require no ground-truth artifact decomposition.
The two beam sets may overlap; all eligible range bins on a selected beam contribute, and scans with an empty region are omitted for that metric; we average per-scan dB scores across valid scans and segments rather than pooling squared errors.

\paragraph{Geometry Reconstruction Metrics.}
We evaluate geometric reconstruction against synchronized LiDAR point clouds. Following RadarSplat~\cite{kungRadarSplatRadarGaussian2025b}, we exclude the two snowy Boreas segments, where snowfall renders LiDAR measurements unreliable.
For each evaluated scan, we render canonical occupancy at the scan reference pose with FMCW range shifts disabled and resample it onto a $0.1$\,m BEV grid. Let $\mathcal P$ contain the centers of cells with occupancy greater than $0.5$, and let $\mathcal Q$ contain radar-visible synchronized LiDAR points projected into BEV. After field-of-view and range filtering, LiDAR points are retained if their BEV projections lie within $0.1$\,m of measured radar support with intensity above $0.15$. We write $d(\mathbf x,\mathcal Q)=\min_{\mathbf q\in\mathcal Q}\|\mathbf x-\mathbf q\|_2$ for the nearest-neighbor distance.

Root mean squared error (RMSE) evaluates the spatial accuracy of reconstructed geometry by measuring how closely reconstructed points align with the LiDAR reference:
\begin{equation}
    \begin{aligned}
        E(\mathcal P,\mathcal Q)
        &= \frac{1}{|\mathcal P|}\sum_{\mathbf p\in\mathcal P}
           d(\mathbf p,\mathcal Q)^2, \\
        \mathrm{RMSE} &= \sqrt{E(\mathcal P,\mathcal Q)}.
    \end{aligned}
    \label{eq:supp_geometry_rmse}
\end{equation}
While the squared distances emphasize larger spatial deviations, this directional metric does not directly measure missing reference geometry.

Relative Chamfer distance (R-CD) assesses overall geometric agreement, accounting for both reconstruction accuracy and reference coverage. Our evaluator first sums the two directional mean squared distances and then normalizes by the diagonal length $D_{\mathcal Q}$ of the reference point cloud's axis-aligned bounding box:
\begin{equation}
    \begin{aligned}
        \mathrm{CD} &= E(\mathcal P,\mathcal Q)+E(\mathcal Q,\mathcal P), \\
        \mathrm{R\text{-}CD} &= \mathrm{CD}/D_{\mathcal Q}.
    \end{aligned}
    \label{eq:supp_relative_chamfer}
\end{equation}
Here, $E(\mathcal P,\mathcal Q)$ penalizes spurious or displaced predictions, while $E(\mathcal Q,\mathcal P)$ penalizes missed reference surfaces. Both RMSE and R-CD have units of meters, with lower values indicating better geometric alignment.

The F1 score evaluates geometric correctness and completeness at a fixed spatial tolerance of $\tau=0.5$~m:
\begin{equation}
    \begin{aligned}
        \mathrm{Prec}_{\tau}
        &= \frac{|\{\mathbf p\in\mathcal P:d(\mathbf p,\mathcal Q)<\tau\}|}
                 {|\mathcal P|}, \\
        \mathrm{Rec}_{\tau}
        &= \frac{|\{\mathbf q\in\mathcal Q:d(\mathbf q,\mathcal P)<\tau\}|}
                 {|\mathcal Q|}, \\
        \mathrm{F1}_{\tau}
        &= \frac{2\,\mathrm{Prec}_{\tau}\,\mathrm{Rec}_{\tau}}
                 {\mathrm{Prec}_{\tau}+\mathrm{Rec}_{\tau}}.
    \end{aligned}
    \label{eq:supp_geometry_f1}
\end{equation}
Precision measures the fraction of reconstructed points supported by LiDAR, whereas recall measures the fraction of reference points covered by the reconstruction; $\mathrm{F1}_{\tau}$ is set to zero when both fractions vanish.

Accuracy (Acc) in RadarSplat~\cite{kungRadarSplatRadarGaussian2025b} measures the fraction of matched points pooled across the reconstructed and reference point clouds:
\begin{equation}
    \mathrm{Acc}_{\tau}
    = \frac{|\mathcal P|\,\mathrm{Prec}_{\tau}
           +|\mathcal Q|\,\mathrm{Rec}_{\tau}}
           {|\mathcal P|+|\mathcal Q|}.
    \label{eq:supp_geometry_accuracy}
\end{equation}
Thus, Acc is a point-count-weighted arithmetic mean: dense predictions emphasize precision, while a much denser LiDAR reference emphasizes recall. The relative point counts can differ substantially because the prediction samples occupied BEV cells whereas the reference retains LiDAR returns.
For example, for a held-out scan from a Boreas sequence, our full model yields $26{,}269$ reconstructed points and $642{,}163$ radar-visible LiDAR points, with precision $0.696$ and recall $0.922$. The reference therefore contributes $96.1\%$ of the weight, yielding Acc $0.913$, close to recall despite the lower precision; F1 is $0.793$. F1 removes this explicit weighting by point count and penalizes imbalance between precision and recall, although both fractions still depend on point sampling.

\cref{tab:supp_geometry_scores} compares these scores on both datasets. On Boreas, RadarSplat achieves the highest Acc. despite lower precision than \algname; F1 instead favors the more balanced reconstruction. The Oxford results show that Acc. does not uniformly favor recall, consistent with its dependence on relative point counts.

\input{tab/suppl/heldout_benchmark}

\subsection{Implementation Details}
\label{subsec:supp_implementation_details}

\input{tab/suppl/initialization_optimization}

\paragraph{Initialization and Optimization.}
\cref{tab:supp_initialization_optimization} details our initialization and optimization hyperparameters. We initialize Gaussian centers by sampling radar bins proportionally to their measured intensities and back-projecting them via the corresponding beam poses, with direct-return intensities set directly to the sampled measurements. 
Initial scales are set by computing the mean squared distance to the three nearest neighbors within each scan, scaling by the factor in \cref{tab:supp_initialization_optimization}, and taking the square root. 

We jointly optimize the shared Gaussian map and artifact-source parameters across all training scans within each segment or scene. At each optimization step, we accumulate rendering gradients across groups of up to 4 scans and apply the scene-level saturation and scale regularizers once before updating the shared parameters. Under the held-out protocol, each 40-scan segment is partitioned into 32 training scans (forming 8 groups of 4 per update) and 8 evaluation scans. For scene-level reconstruction,  we implement multi-GPU training by distributing rendering groups across devices and synchronizing the accumulated gradients at each step.

To evaluate repeatability, we conduct five independent training runs from scratch using random seeds $\{0,1,2,3,4\}$ under identical data splits, hyperparameters, and evaluation settings. For each metric, we first aggregate scores per run following \cref{subsec:supp_metrics} and report the sample mean and standard deviation ($\text{mean} \pm \text{std}$) across the five runs. Since the standard deviations are small across all evaluated methods, we report only mean scores in the main paper to conserve space.

\input{tab/suppl/loss_weights}

\paragraph{Model and Loss Settings.}
For each dataset, we keep all model hyperparameters and loss weights fixed across all reported reconstructions, as summarized in \cref{tab:supp_initialization_optimization,tab:supp_loss_weights}, respectively. The loss terms and their normalization are summarized in \cref{subsec:supp_learning_objective}.

\section{Additional Benchmark Results}
\label{sec:supp_additional_benchmark_results}

\subsection{Baseline Implementations}
\label{subsec:supp_baseline_implementations}

\paragraph{Radar Fields.}
We reproduce Radar Fields~\cite{bortsRadarFieldsFrequencySpace2024} using the official released implementation under our evaluation protocols.

\paragraph{RadarSplat.}
For RadarSplat~\cite{kungRadarSplatRadarGaussian2025b}, we resolve coordinate inconsistencies in the released code by jointly transforming Gaussian means and covariances into the radar frame and computing spherical-harmonic viewing directions in the shared map frame, while also rectifying contribution accumulation across rasterization batches. These fixes strictly preserve RadarSplat's original Gaussian representation, radar image-formation model, and single-pose-per-scan formulation. 
All results reported for RadarSplat in the main paper are obtained using this corrected implementation.

\paragraph{RadarSplat$^{\dagger}$.}
To construct RadarSplat$^{\dagger}$, we further apply external beamwise pose and Doppler precorrection to the input scans. Using per-beam timestamps, encoder azimuths, and the continuous radar trajectory, we compensate for ego-motion and FMCW range shifts ($\beta_{\mathrm F}=0.049$~s) under a static-scene assumption, resampling each scan onto a polar grid aligned with its reference timestamp. We then regenerate occupancy and multipath supervision in this corrected domain using only the training observations, excluding unsupported regions from the training losses. RadarSplat is trained on these precorrected scans while retaining a single rendering pose per scan. For synthesis evaluation, predicted scans are resampled back onto the original acquisition grid and evaluated over the full scan extent, setting out-of-support predictions to zero. Geometric accuracy is evaluated using the occupancy predicted at the reference pose.
Under the frozen-scene revisit protocol, both the Gaussian map and source-derived multipath estimates remain frozen without fitting target observations.

\subsection{Detailed Held-Out Results}
\label{subsec:supp_heldout_results}

\input{tab/suppl/heldout_geometry_scores.tex}

\input{tab/suppl/revisit_benchmark}
\input{tab/suppl/nankou_benchmark}

\cref{tab:supp_heldout_benchmark} extends the main held-out evaluation by reporting artifact-region synthesis metrics ($\mathrm{PSNR}_{\mathrm{sat}}$ and $\mathrm{PSNR}_{\mathrm{rep}}$) alongside standard deviations across the five runs. \algname achieves the highest $\mathrm{PSNR}_{\mathrm{sat}}$ on both datasets, surpassing the strongest baseline by 0.99~dB on Boreas and 0.91~dB on Oxford, while also yielding the best $\mathrm{PSNR}_{\mathrm{rep}}$ on Boreas and competitive performance on Oxford. This confirms that our synthesis gains hold consistently across beams affected by structured artifacts. For BEV geometry, \algname reduces R-CD relative to RadarSplat$^{\dagger}$ by approximately 24\% on Boreas and 47\% on Oxford, demonstrating that substantial geometric improvements persist even after equipping the baseline with beamwise acquisition precorrection.

\cref{tab:supp_geometry_scores} further breaks down these geometric gains into precision, recall, F1, and accuracy (Acc). \algname attains the best precision and F1 on both benchmarks—boosting precision over RadarSplat$^{\dagger}$ by 10.2 and 22.9 percentage points on Boreas and Oxford, respectively—while maintaining recall above 0.86. Thus, a smaller fraction of our predicted points lacks LiDAR support. By contrast, Acc weights precision and recall by the respective point counts of the predicted and reference point clouds. Because the LiDAR reference is substantially denser than the radar reconstruction, Acc is heavily biased toward recall, which explains RadarSplat's high Acc on Boreas despite its low precision. The F1 score removes this point-count bias to directly balance geometric precision and completeness, where \algname consistently outperforms all baselines.

\input{tab/suppl/artifact_ablation}

\input{tab/suppl/scene_support_ablation}

\subsection{Detailed Frozen-Scene Revisit Results}
\label{subsec:supp_revisit_results}

\cref{tab:supp_revisit_benchmark} demonstrates that \algname's advantages under frozen-scene revisit extend beyond radar view synthesis to BEV geometric reconstruction. \algname achieves the lowest R-CD and highest F1 across both datasets, confirming that our frozen Gaussian representation preserves faithful scene geometry across independent traversals. Notably, on Oxford, \algname reaches a revisit F1 of 0.690—surpassing even the target-trained RadarSplat$^{\dagger}$ reference (0.599) without any optimization on target observations. Together with the gains on artifact-affected beams ($\mathrm{PSNR}_{\mathrm{sat}}$ and $\mathrm{PSNR}_{\mathrm{rep}}$), these geometric results validate the joint transferability of our reconstructed scene geometry and learned artifact sources. Across the five independent runs, \cref{tab:supp_heldout_benchmark,tab:supp_revisit_benchmark} exhibit consistently small standard deviations, particularly for synthesis metrics; for conciseness, we report only mean scores in subsequent tables.

\subsection{Detailed Nankou Results}
\label{subsec:supp_nankou_results}

\cref{tab:supp_nankou_benchmark} provides a full breakdown of synthesis and geometric metrics for scene-level map reuse on Nankou.  Across all four scene--revisit pairs, \algname achieves the best PSNR, SSIM, F1, and R-CD. Compared with RadarSplat$^{\dagger}$, \algname improves PSNR by
1.79--3.58~dB and reduces R-CD by approximately 12--20\%, demonstrating that explicit acquisition precorrection alone cannot bridge the geometric gap at this larger scene scale. Within each scene, reusing a single frozen map with \algname yields stable SSIM and R-CD across both revisit speeds while consistently outperforming all baselines in F1. 
This confirms robust scene-level map reuse across diverse trajectories and driving speeds without traversal-specific optimization.

\section{Additional Ablation Studies}
\label{sec:supp_constraint_ablations}

\subsection{Detailed Ablation of Structured Artifact Generation}
\label{subsec:supp_artifact_ablation}

\cref{tab:supp_artifact_ablation} expands upon the main artifact ablation (\cref{tab:artifact_ablation}) by reporting the artifact-region synthesis metrics ($\mathrm{PSNR}_{\mathrm{sat}}$ and $\mathrm{PSNR}_{\mathrm{rep}}$), which evaluate full-scan predictions over beams affected by saturation or repeated echoes.
Enabling saturation modeling consistently boosts $\mathrm{PSNR}_{\mathrm{sat}}$ under both held-out and frozen-scene revisit protocols, while further adding the repeat branch improves $\mathrm{PSNR}_{\mathrm{rep}}$ by 0.15~dB on held-out views and 0.63~dB on revisits. Under both protocols, the full model achieves the best $\mathrm{PSNR}_{\mathrm{rep}}$ and SSIM as well as the lowest RMSE and R-CD. This confirms that jointly modeling both artifact branches enhances synthesis in artifact-contaminated regions while recovering more accurate geometry, with benefits that persist when all scene and source parameters are frozen for independent traversals.

\subsection{Ablation of Optimization Constraints}
\label{subsec:supp_optimization_constraints}

\paragraph{Scene Support Regularization.}
\cref{tab:supp_scene_support_ablation} isolates occupancy sparsity and entropy regularization by disabling each term individually and jointly.
While each regularizer independently improves geometric accuracy, their combination yields the lowest RMSE and R-CD alongside the highest precision and F1 under both protocols. Compared with disabling both terms, the full model boosts F1 from 0.703 to 0.811 on held-out views and from 0.661 to 0.766 on revisits, while leaving overall PSNR and SSIM virtually unchanged. 
Here, the substantial precision gains outweigh the slight trade-off in recall, achieving a markedly better balance between geometric correctness and completeness. This demonstrates that explicitly regularizing scene support recovers clean geometry beyond raw-intensity fitting, without occupancy pseudo-label supervision.

\begin{figure}[t]
    \centering
    \includegraphics[width=\columnwidth]{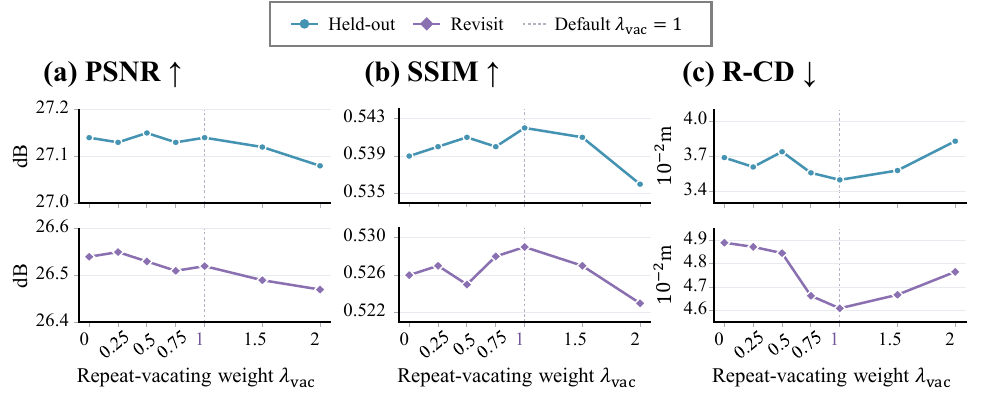}
    \caption{\textbf{Sensitivity to the repeat-vacating weight on Boreas.} Both artifact branches remain enabled, with $\lambda_{\mathrm{vac}}=0$ disabling only the repeat-vacating penalty. Dotted lines mark the default $\lambda_{\mathrm{vac}}=1$.}
    \label{fig:supp_repeat_vacating_sensitivity}
\end{figure}

\input{tab/suppl/constraint_ablation}

\paragraph{Repeat Vacating.}
With both artifact branches retained, enabling repeat vacating consistently improves SSIM and R-CD across both protocols (\cref{tab:supp_repeat_vacating_ablation}). Specifically, R-CD drops by approximately 6\% on held-out views and 6\% on revisits, while overall PSNR remains nearly unchanged. Consistent with the visual evidence in \cref{fig:repeat_vacating}, preventing the direct-return branch from fitting repeated echoes effectively suppresses spurious scene support while preserving the fit to measured radar intensities. 
We further evaluate the sensitivity to the repeat-vacating weight $\lambda_{\mathrm{vac}}$ in \cref{fig:supp_repeat_vacating_sensitivity}. Our default setting ($\lambda_{\mathrm{vac}}=1$) achieves the peak SSIM and lowest R-CD under both protocols, whereas overall PSNR remains largely insensitive across the evaluated range. Further increasing the weight degrades both SSIM and R-CD, supporting a moderate repeat-vacating penalty that improves geometric accuracy while maintaining radar synthesis quality.

\paragraph{Artifact-Source Stop-Gradient.}
In \cref{tab:supp_stop_gradient_ablation}, we ablate the stop-gradient on artifact-source responses, allowing artifact-branch gradients to backpropagate into Gaussian geometry, opacity, and direct-return intensities while keeping the repeat-vacating mask detached. Retaining this stop-gradient reduces R-CD by approximately 10\% on held-out views and 16\% on revisits, accompanied by slight gains in synthesis quality. The pronounced geometric improvement on revisits highlights the importance of decoupling artifact-propensity learning from geometry updates: preventing artifact gradients from reshaping the shared Gaussian map preserves structural integrity when generalizing to new acquisition conditions.

\input{tab/suppl/candidate_beam_selection}

\begin{figure}[t]
    \centering
    \includegraphics[width=\columnwidth]{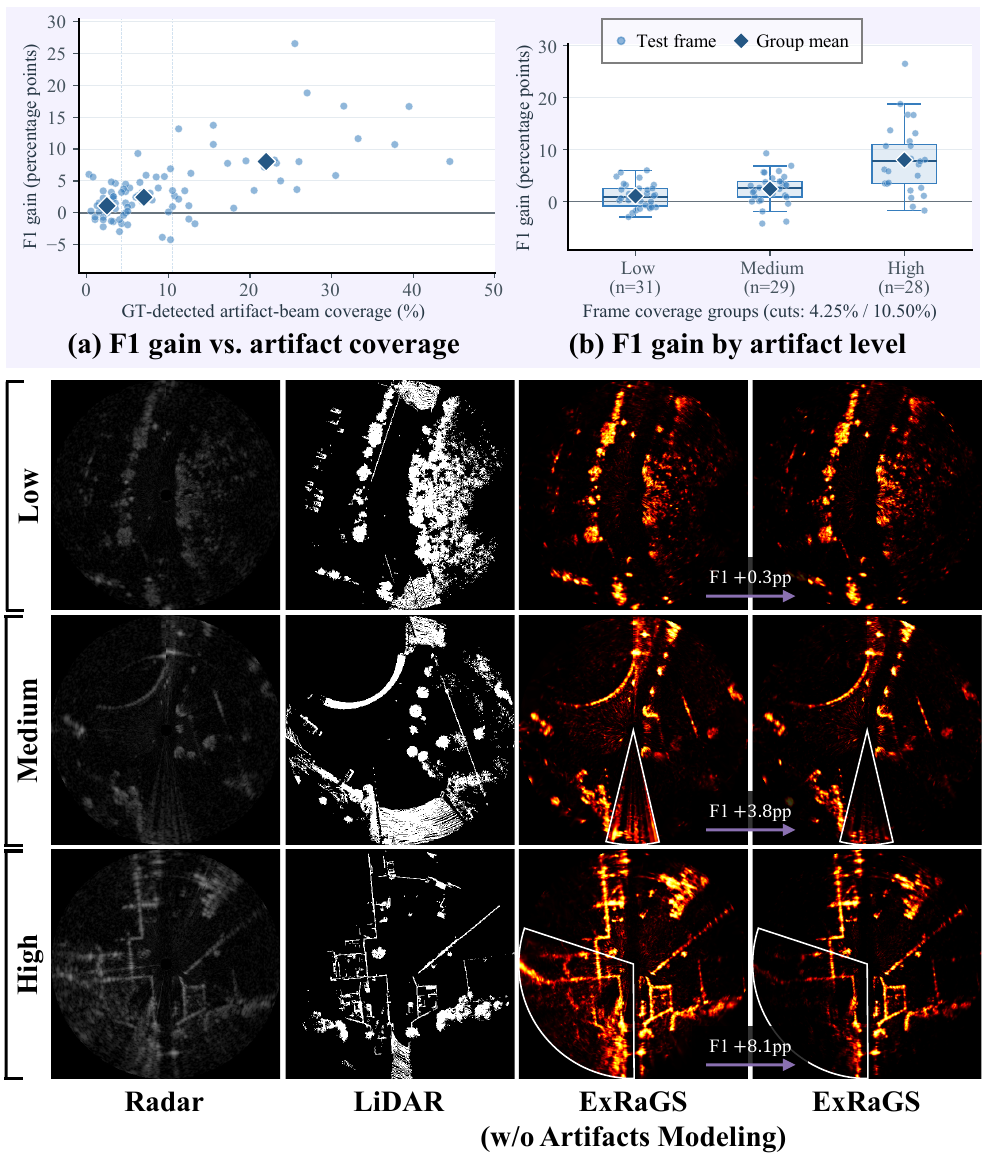}
    \caption{\textbf{Geometric benefits of artifact modeling on Boreas.}     Comparison between the full model and the direct-only variant across 88 held-out scans from 11 segments. F1 improvements scale with detected artifact-beam coverage. The highlighted regions show reduced spurious scene support while preserving structures supported by LiDAR.}
    \label{fig:supp_artifact_gain}
\end{figure}

\begin{figure*}[t]
    \centering
    \includegraphics[width=\textwidth]{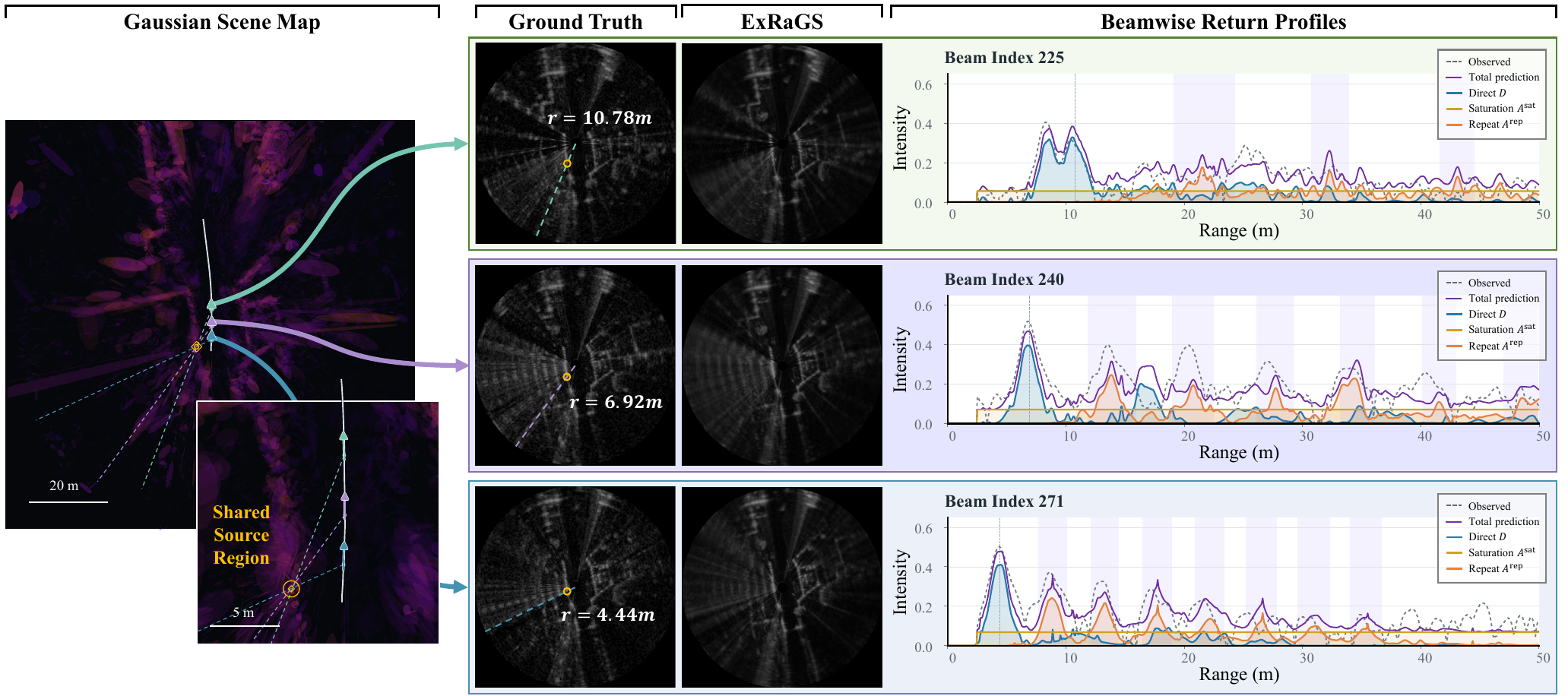}
    \caption{\textbf{View-dependent returns from a shared source region.} All three held-out views are rendered from the same frozen scene and artifact parameters. Shaded bands indicate the full width at half maximum of the predicted repeat lobes associated with the tracked source region, while the plotted profiles include returns from the entire scene.}
    \label{fig:supp_artifact_generation}
\end{figure*}

\paragraph{Candidate Beam Selection.}
We quantify the approximation error of candidate beam selection by comparing its rendered outputs against exhaustive Gaussian--beam pairing under identical checkpoints and acquisition states.
We evaluate three held-out scans per checkpoint, for a total of 39 scans across 13 checkpoints on each dataset. As reported in \cref{tab:supp_candidate_beam_selection}, candidate selection prunes roughly 96\% of Gaussian--beam pairs at the cost of negligible rendering discrepancy (mean RMSE below $6.5\times10^{-5}$ on both datasets). Although localized differences remain, the approximation preserves forward-rendering fidelity across scenes.

\section{Discussion}
\label{sec:supp_discussion}

\subsection{Artifact Prevalence and Geometric Gains}
\label{subsec:supp_artifact_prevalence}

We stratify the held-out frames by detected artifact-beam coverage to analyze where explicit artifact modeling helps most (\cref{fig:supp_artifact_gain}).
Relative to the direct-only baseline, mean F1 gains scale from 1.11 to 2.46 and 8.06 percentage points across the low-, medium-, and high-coverage groups, respectively. Even at low coverage, the average benefit still remains positive. Qualitatively, suppressing spurious scene responses becomes increasingly pronounced at medium and high coverage. These trends confirm that explicitly modeling artifacts prevents sensing corruptions from being absorbed into the reconstructed scene geometry. This distinction also explains why the full model achieves lower R-CD under both protocols even though the saturation-only variant attains a slightly higher $\mathrm{PSNR}_{\mathrm{sat}}$ (\cref{tab:supp_artifact_ablation}): fitting corrupted beam intensities more closely does not guarantee faithful scene geometry.

\subsection{View-Dependent Returns from Shared Sources}
\label{subsec:supp_cross_view_returns}

In \cref{fig:supp_artifact_generation}, we track a fixed source region across three held-out views rendered from the same frozen scene.
As the apparent range to the source varies across viewpoints, the direct return shifts accordingly while its associated repeat lobes move to roughly integer multiples of that range, bringing more repeat orders into the visible window at closer distances. Alongside these localized peaks, the saturation branch accounts for the beam-wide baseline elevation.
Their sum reproduces the dominant structures of the observed profiles without any parameter updates. Because scene geometry and source propensities remain fixed, these coordinated shifts are driven solely by the beamwise acquisition state, confirming that coupling artifact generation to shared scene sources generalizes across views.

\begin{figure*}[t]
    \centering
    \includegraphics[width=\textwidth]{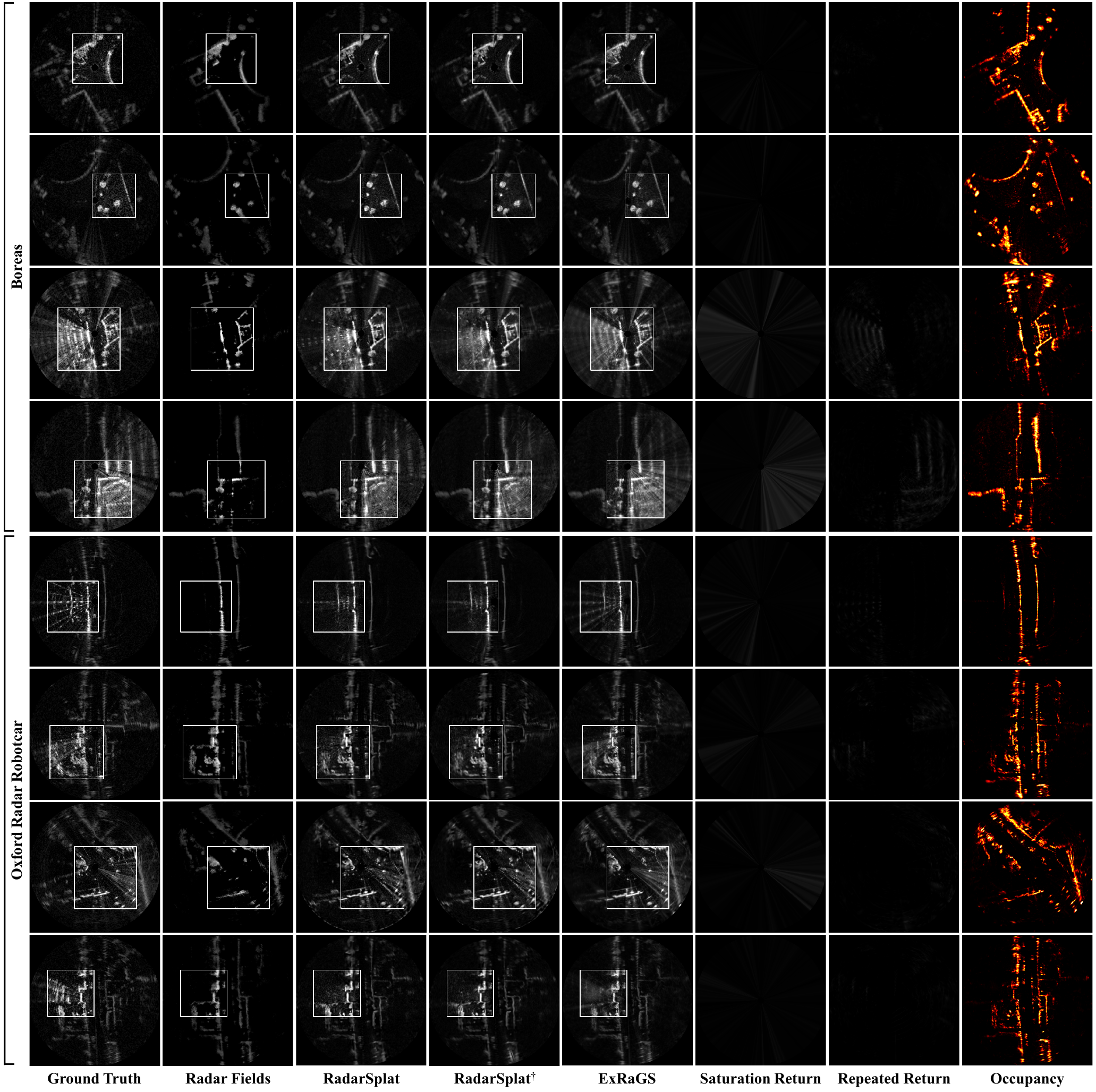}
    \caption{\textbf{Additional held-out radar synthesis on Boreas and Oxford Radar RobotCar.} White boxes mark corresponding regions in the measured and synthesized scans. The three rightmost columns show our predicted saturation and repeat contributions and the occupancy inferred from the same Gaussian scene.}
    \label{fig:supp_heldout_visualization}
\end{figure*}

\subsection{Held-Out View Visualizations}
\label{subsec:supp_heldout_artifact_fidelity}

\cref{fig:supp_heldout_visualization} provides qualitative held-out comparisons between synthesized and measured scans from the same training segments, supplementing the quantitative results in \cref{tab:heldout_benchmark}. Even on these short segments, \algname reproduces structured artifacts more faithfully than the baselines. In the third Boreas example, Radar Fields recovers the primary reflectors but fails to capture the repeated echo arcs to the left of the sensor. In the first Oxford example, both RadarSplat—which estimates its multipath source map separately from scene geometry—and its motion-precorrected variant RadarSplat$^{\dagger}$ underestimate the leftward radial streaks. By contrast, by rendering artifacts directly from the shared Gaussians modeling direct returns, \algname more closely matches the spatial extent of these streaks.
Conversely, in the first two Boreas examples where structured artifacts are weak, both predicted artifact branches remain faint, preserving a clean, dark background between reflectors.

\begin{figure*}[t]
    \centering
    \includegraphics[width=\textwidth]{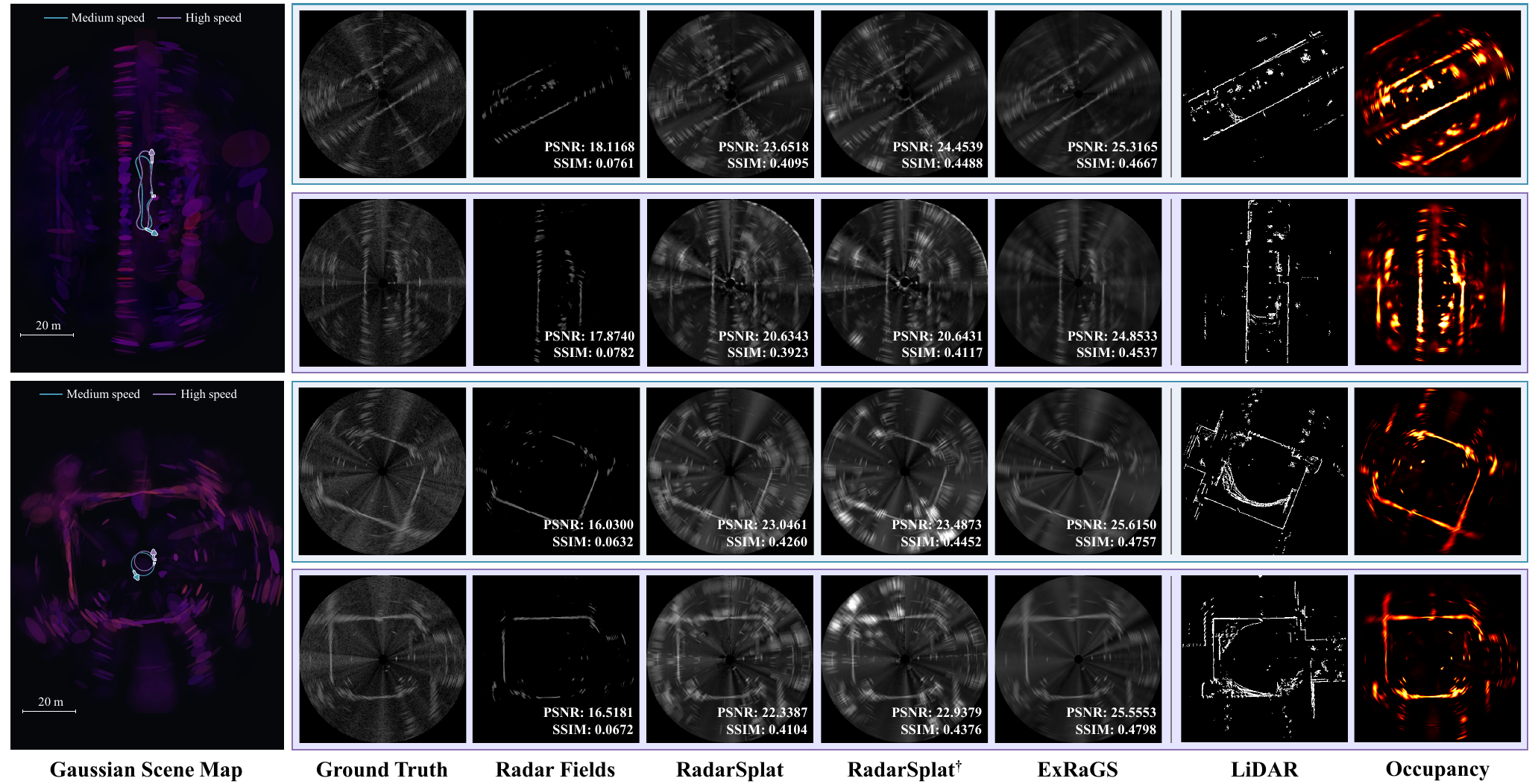}
    \caption{\textbf{Additional scene-level reconstruction and reuse on Nankou.} For both Alleyway (top) and Plaza (bottom), the medium-speed (blue) and high-speed (purple) views are synthesized from a map fitted to the low-speed traversal. The scores in each panel refer to the displayed scan.}
    \label{fig:supp_nankou_visualization}
\end{figure*}

\subsection{Real-World Revisit Visualizations}
\label{subsec:supp_real_world_visualizations}

\cref{fig:supp_nankou_visualization} expands the Alleyway comparison in \cref{fig:nankou_visualization} to both Nankou scenes while adding Radar Fields and RadarSplat$^{\dagger}$. Compared with the sensors on Boreas and Oxford, the RAS3 radar has a wider azimuth beamwidth ($2.8^\circ$ vs.\ $1.8^\circ$; \cref{tab:supp_dataset_settings}), resulting in coarser angular resolution. Consequently, the measured returns suffer from noticeable azimuthal blurring alongside heavier background clutter.

Under these conditions, Radar Fields recovers only the strongest boundaries while leaving much of the surrounding scene dark, missing the radial streaks present in the measurements. RadarSplat, which estimates its multipath source map independently of the scene Gaussians, produces overly bright echo bands along the Plaza perimeter—particularly on the high-speed revisit. Beamwise motion compensation in RadarSplat$^{\dagger}$ narrows the gap with the measured scans, but these excess bands persist. By contrast, \algname couples artifact generation to the same Gaussians modeling direct returns, reproducing the interior radial streaks on both Plaza revisits while preserving the continuous perimeter boundaries.

\begin{figure}[t]
    \centering
    \includegraphics[width=\columnwidth]{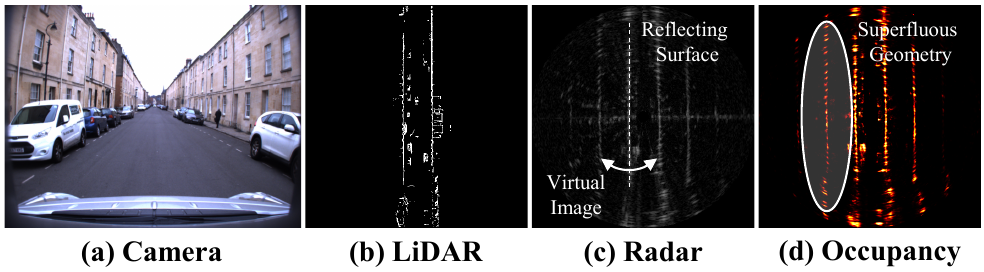}
    \caption{\textbf{A radar virtual image reconstructed as scene geometry.} The dashed line in (c) marks the reflecting surface, while the ellipse in (d) highlights the mirrored copy of a structure visible in the LiDAR scan (b).}
    \label{fig:supp_reflection_limitation}
\end{figure}

\subsection{Limitations}
\label{subsec:supp_limitations}

\algname accounts for sensor motion within each scan but assumes a time-invariant scene, which prevents it from faithfully reconstructing moving objects. 
Even in static scenes, millimeter-wave radar can produce multipath returns that fall outside our artifact model. In \cref{fig:supp_reflection_limitation}, a structure visible in LiDAR also appears in the radar scan as a virtual image behind a reflecting facade. Because our repeat model places echoes at integer multiples of the source range, it does not account for this reflected path; as a result, the model absorbs the return into scene geometry, creating a duplicate structure at the virtual image location.
We plan to extend \algname to handle dynamic objects and general specular reflections in future work.

%% file: tab/suppl/dataset_settings.tex
\begin{table}[t]
    \centering
    \caption{\textbf{Dataset settings.} Range limits denote the interval used in our experiments.}
    \label{tab:supp_dataset_settings}
    \begingroup
    \footnotesize
    \begin{tabular}{@{}lccc@{}}
        \toprule
        & Boreas & Oxford & Nankou \\
        \midrule
        Radar Model & CIR304-H & CTS350-X & RAS3 \\
        Sequences Used & 5 & 5 & 6 \\
        Segments / Scenes & 13 segments & 13 segments & 2 scenes \\
        Azimuth Beams & 400 & 400 & 400 \\
        Azimuth Beamwidth ($^\circ$) & 1.8 & 1.8 & 2.8 \\
        Range Resolution (m) & 0.0596 & 0.0432 & 0.0403 \\
        Used Range (m) & 2.5--50 & 2.5--50 & 2.5--50 \\
        Update Rate (Hz) & 4 & 4 & 4 \\
        Positioning System & GNSS/INS & GNSS/INS & GNSS \\
        Pose Rate (Hz) & 200 & 50 & 10 \\
        \bottomrule
    \end{tabular}
    \endgroup
\end{table}

%% file: tab/suppl/acquisition_state_differences.tex
\begin{table}[t]
    \centering
    \caption{\textbf{Source--revisit acquisition-state differences.} Each target test scan is matched to the spatially nearest source scan, with states compared at their scan reference times. We report within-pair median differences, averaged equally across pairs. Nankou contributes two revisits for each of its two scenes.}
    \label{tab:supp_acquisition_state_differences}
    \begingroup
    \footnotesize
    \setlength{\tabcolsep}{4pt}
    \renewcommand{\arraystretch}{1.05}
    \begin{tabular}{@{}lcccc@{}}
        \toprule
        Dataset & Pairs & \shortstack{Position gap\\(m)} & \shortstack{Heading gap\\($^\circ$)} & \shortstack{Speed gap\\(m/s)} \\
        \midrule
        Boreas & 13 & 3.036 & 176.75 & 1.825 \\
        Oxford & 11 & 2.276 & 130.11 & 1.278 \\
        Nankou & 4 & 0.666 & 13.35 & 1.153 \\
        \bottomrule
    \end{tabular}
    \endgroup
\end{table}

%% file: tab/suppl/heldout_benchmark.tex
\begin{table*}[t]
    \centering
    \caption{Detailed held-out radar synthesis and geometric reconstruction results on Boreas and Oxford Radar RobotCar. The best result and the runner-up are highlighted in \textbf{bold} and \underline{underline}, respectively, ranked before rounding.}
    \label{tab:supp_heldout_benchmark}
    \begingroup
    \footnotesize
    \setlength{\tabcolsep}{3pt}
    \newcommand{\heldoutstat}[2]{#1\,{\scriptsize$\pm$\,#2}}
    \begin{tabular}{@{}cl*{8}{c}@{}}
        \toprule
        & \multirow{2}{*}{Method} & \multicolumn{5}{c}{Radar Synthesis} & \multicolumn{3}{c}{Scene Reconstruction} \\
        \cmidrule(lr){3-7}\cmidrule(l){8-10}
        & & PSNR$\uparrow$ & $\mathrm{PSNR}_{\mathrm{sat}}\uparrow$ & $\mathrm{PSNR}_{\mathrm{rep}}\uparrow$ & SSIM$\uparrow$ & LPIPS$\downarrow$
        & RMSE$\downarrow$ & R-CD$\downarrow$ & F1$\uparrow$ \\
        \midrule
        \multirow{4}{*}{\rotatebox[origin=c]{90}{Boreas}}
        & Radar Fields
        & \heldoutstat{22.98}{0.02} & \heldoutstat{18.07}{0.03} & \heldoutstat{15.92}{0.03} & \heldoutstat{0.192}{0.001} & \heldoutstat{0.584}{0.001}
        & \heldoutstat{\underline{1.72}}{0.08} & \heldoutstat{\underline{0.0453}}{0.0092}   & \heldoutstat{0.714}{0.019} \\
        & RadarSplat
        & \heldoutstat{26.41}{0.02} & \heldoutstat{\underline{22.61}}{0.02} & \heldoutstat{\underline{19.59}}{0.07} & \heldoutstat{0.513}{0.000} & \heldoutstat{\underline{0.370}}{0.001}
        & \heldoutstat{1.98}{0.00} & \heldoutstat{0.0454}{0.0004}   & \heldoutstat{0.752}{0.000} \\
        & RadarSplat$^{\dagger}$
        & \heldoutstat{\underline{26.64}}{0.02} & \heldoutstat{22.58}{0.02} & \heldoutstat{19.28}{0.04} & \heldoutstat{\underline{0.525}}{0.001} & \heldoutstat{0.432}{0.001}
        & \heldoutstat{1.89}{0.01} & \heldoutstat{0.0460}{0.0004}   & \heldoutstat{\underline{0.768}}{0.000} \\
        & \cellcolor{blue!7}\algname
        & \cellcolor{blue!7}\heldoutstat{\textbf{27.12}}{0.01} & \cellcolor{blue!7}\heldoutstat{\textbf{23.60}}{0.02} & \cellcolor{blue!7}\heldoutstat{\textbf{20.03}}{0.03}
        & \cellcolor{blue!7}\heldoutstat{\textbf{0.541}}{0.000} & \cellcolor{blue!7}\heldoutstat{\textbf{0.323}}{0.000}
        & \cellcolor{blue!7}\heldoutstat{\textbf{1.59}}{0.02} & \cellcolor{blue!7}\heldoutstat{\textbf{0.0348}}{0.0015}
          & \cellcolor{blue!7}\heldoutstat{\textbf{0.811}}{0.002} \\
        \midrule
        \multirow{4}{*}{\rotatebox[origin=c]{90}{Oxford}}
        & Radar Fields
        & \heldoutstat{23.54}{0.03} & \heldoutstat{16.96}{0.03} & \heldoutstat{16.68}{0.08} & \heldoutstat{0.248}{0.001} & \heldoutstat{0.534}{0.002}
        & \heldoutstat{\underline{2.49}}{0.11} & \heldoutstat{\underline{0.0912}}{0.0086}   & \heldoutstat{\underline{0.647}}{0.006} \\
        & RadarSplat
        & \heldoutstat{26.14}{0.02} & \heldoutstat{\underline{20.49}}{0.03} & \heldoutstat{\textbf{20.64}}{0.04} & \heldoutstat{0.523}{0.001} & \heldoutstat{\underline{0.427}}{0.002}
        & \heldoutstat{2.91}{0.00} & \heldoutstat{0.1069}{0.0003}   & \heldoutstat{0.608}{0.000} \\
        & RadarSplat$^{\dagger}$
        & \heldoutstat{\underline{26.32}}{0.02} & \heldoutstat{20.25}{0.03} & \heldoutstat{19.48}{0.03} & \heldoutstat{\underline{0.533}}{0.001} & \heldoutstat{0.480}{0.002}
        & \heldoutstat{2.97}{0.00} & \heldoutstat{0.1101}{0.0002}   & \heldoutstat{0.638}{0.001} \\
        & \cellcolor{blue!7}\algname
        & \cellcolor{blue!7}\heldoutstat{\textbf{26.89}}{0.00} & \cellcolor{blue!7}\heldoutstat{\textbf{21.40}}{0.02} & \cellcolor{blue!7}\heldoutstat{\underline{20.53}}{0.01}
        & \cellcolor{blue!7}\heldoutstat{\textbf{0.560}}{0.000} & \cellcolor{blue!7}\heldoutstat{\textbf{0.373}}{0.000}
        & \cellcolor{blue!7}\heldoutstat{\textbf{1.98}}{0.03} & \cellcolor{blue!7}\heldoutstat{\textbf{0.0585}}{0.0017}
          & \cellcolor{blue!7}\heldoutstat{\textbf{0.775}}{0.002} \\
        \bottomrule
    \end{tabular}%
    \par\vspace{3pt}
    \begin{minipage}{\textwidth}
        \scriptsize
        PSNR: dB; RMSE and R-CD: m. $\dagger$: with beamwise pose and Doppler precorrection.
    \end{minipage}
    \endgroup
\end{table*}

%% file: tab/suppl/initialization_optimization.tex
\begin{table}[t]
    \centering
    \caption{\textbf{Model and optimization settings.}
    Paired values denote Boreas/Oxford and Nankou, respectively; other values are shared.
    LR denotes learning rate.}
    \label{tab:supp_initialization_optimization}
    \begingroup
    \footnotesize
    \setlength{\tabcolsep}{2.5pt}
    \begin{tabular}{@{}clcc@{}}
        \toprule
        & \textbf{Setting} & \textbf{Notation} & \textbf{Value} \\
        \midrule
        \multirow{11}{*}{\rotatebox{90}{\textbf{Model}}}
        & Gaussians per training scan & $N_G/N_{\mathrm T}$ & $500\,/\,50$ \\
        & SH degree & -- & $0$ \\
        & Scale initialization factor & -- & $0.1$ \\
        & Initial opacity & $o_i$ & $0.1$ \\
        & Initial saturation propensity & $\pi_i^{\mathrm{sat}}$ & $0.005$ \\
        & Initial repeat propensity & $\pi_i^{\mathrm{rep}}$ & $0.1$ \\
        & Doppler coefficient (s) & $\beta_{\mathrm F}$ & $0.049$ \\
        & Occupancy coefficient & $\beta_{\mathrm O}$ & $1$ \\
        & Saturation pooling size & $q$ & $8$ \\
        & Repeat orders & $\mathcal M$ & $\{2,\ldots,8\}$ \\
        & Repeat weights & $w_m$ & $0.85^{m-2}$ \\
        \midrule
        \multirow{11}{*}{\rotatebox{90}{\textbf{Optimization}}}
        & Optimizer & -- & Adam \\
        & Iterations & -- & $2{,}000$ \\
        & Loss normalization factor & $\gamma$ & $32$ \\
        & Repeat-mask threshold & $\tau_{\mathrm v}$ & $0.02$ \\
        & Scale threshold (m) & $s_{\max}$ & $0.2$ \\
        & Position LR & -- & $9.6\!\times\!10^{-2}\!\to\!9.6\!\times\!10^{-4}$ \\
        & Scale LR & -- & $6\!\times\!10^{-3}$ \\
        & Rotation LR & -- & $10^{-3}$ \\
        & Intensity (SH DC) LR & -- & $2.5\!\times\!10^{-3}$ \\
        & Opacity LR & -- & $5\!\times\!10^{-2}$ \\
        & Artifact propensity LR & -- & $5\!\times\!10^{-2}$ \\
        \bottomrule
    \end{tabular}
    \endgroup
\end{table}

%% file: tab/suppl/loss_weights.tex
% Saved full-model configs: Boreas 2026-08-25-12-13-49,
% Oxford 2026-09-14-05-05-38, Nankou 2026-10-22-14-08-41.
\begin{table}[t]
    \centering
    \caption{\textbf{Loss weights settings.}}
    \label{tab:supp_loss_weights}
    \begingroup
    \footnotesize
    \setlength{\tabcolsep}{3pt}
    \begin{tabular}{@{}lcccc@{}}
        \toprule
        \textbf{Loss term} & \textbf{Notation} & \textbf{Boreas} & \textbf{Oxford} & \textbf{Nankou} \\
        \midrule
        SSIM & $\lambda_{\mathrm{ssim}}$ & $0.2$ & $0.2$ & $0.2$ \\
        Occupancy sparsity & $\lambda_{\mathrm{sp}}$ & $5\!\times\!10^{-4}$ & $1.2\!\times\!10^{-3}$ & $2\!\times\!10^{-3}$ \\
        Occupancy entropy & $\lambda_{\mathrm{ent}}$ & $5\!\times\!10^{-4}$ & $1.2\!\times\!10^{-3}$ & $2\!\times\!10^{-3}$ \\
        Repeat vacating & $\lambda_{\mathrm{vac}}$ & $1$ & $1$ & $1$ \\
        Saturation sparsity & $\lambda_{\mathrm{sat}}$ & $0.1$ & $0.1$ & $0.3$ \\
        Scale size & $\lambda_{\mathrm{size}}$ & $0.1$ & $0.1$ & $0.1$ \\
        Scale isotropy & $\lambda_{\mathrm{iso}}$ & $0.1$ & $0.1$ & $0.1$ \\
        \bottomrule
    \end{tabular}
    \endgroup
\end{table}

%% file: tab/suppl/heldout_geometry_scores.tex
\begin{table}[t]
    \centering
    \caption{Held-out geometric precision, recall, accuracy, and F1 on Boreas and Oxford Radar RobotCar. The best and second-best scores are shown in \textbf{bold} and \underline{underline}.}
    \label{tab:supp_geometry_scores}
    \begingroup
    \footnotesize
    \setlength{\tabcolsep}{3pt}
    \begin{tabular}{@{}clcccc@{}}
        \toprule
        & Method & Prec.$\uparrow$ & Recall$\uparrow$ & Acc.$\uparrow$ & F1$\uparrow$ \\
        \midrule
        \multirow{4}{*}{\rotatebox[origin=c]{90}{Boreas}} & Radar Fields & 0.630 & 0.846 & 0.826 & 0.714 \\
         & RadarSplat & 0.625 & \textbf{0.953} & \textbf{0.914} & 0.752 \\
         & RadarSplat$^{\dagger}$ & \underline{0.657} & \underline{0.932} & \underline{0.904} & \underline{0.768} \\
         & \cellcolor{blue!7}\algname & \cellcolor{blue!7}\textbf{0.759} & \cellcolor{blue!7}0.876 & \cellcolor{blue!7}0.870 & \cellcolor{blue!7}\textbf{0.811} \\
        \midrule
        \multirow{4}{*}{\rotatebox[origin=c]{90}{Oxford}} & Radar Fields & \underline{0.526} & 0.895 & \underline{0.689} & \underline{0.647} \\
         & RadarSplat & 0.450 & \underline{0.962} & 0.641 & 0.608 \\
         & RadarSplat$^{\dagger}$ & 0.482 & \textbf{0.967} & 0.664 & 0.638 \\
         & \cellcolor{blue!7}\algname & \cellcolor{blue!7}\textbf{0.711} & \cellcolor{blue!7}0.867 & \cellcolor{blue!7}\textbf{0.824} & \cellcolor{blue!7}\textbf{0.775} \\
        \bottomrule
    \end{tabular}
    \par\vspace{3pt}
    \begin{minipage}{\columnwidth}
        \scriptsize
        Boreas Snow is excluded. $\dagger$: with beamwise pose and Doppler precorrection.
    \end{minipage}
    \endgroup
\end{table}

%% file: tab/suppl/revisit_benchmark.tex
\begin{table*}[t]
    \centering
    \caption{Detailed target-reference and frozen-scene revisit results on Boreas and Oxford Radar RobotCar. The best result and the runner-up within each dataset and protocol are highlighted in \textbf{bold} and \underline{underline}, respectively, ranked before rounding.}
    \label{tab:supp_revisit_benchmark}
    \begingroup
    \footnotesize
    \setlength{\tabcolsep}{3pt}
    \newcommand{\revisitstat}[2]{#1\,{\scriptsize$\pm$\,#2}}
    \begin{tabular}{@{}cll*{8}{c}@{}}
        \toprule
        & \multirow{2}{*}{Method} & \multirow{2}{*}{Protocol} & \multicolumn{5}{c}{Radar Synthesis} & \multicolumn{3}{c}{Scene Reconstruction} \\
        \cmidrule(lr){4-8}\cmidrule(l){9-11}
        & & & PSNR$\uparrow$ & $\mathrm{PSNR}_{\mathrm{sat}}\uparrow$ & $\mathrm{PSNR}_{\mathrm{rep}}\uparrow$ & SSIM$\uparrow$ & LPIPS$\downarrow$ & RMSE$\downarrow$ & R-CD$\downarrow$ & F1$\uparrow$ \\
        \midrule
        \multirow{8}{*}{\rotatebox[origin=c]{90}{Boreas}} &  & \textcolor{black!55}{Reference} & \textcolor{black!55}{\revisitstat{23.34}{0.01}} & \textcolor{black!55}{\revisitstat{18.37}{0.03}} & \textcolor{black!55}{\revisitstat{17.05}{0.05}} & \textcolor{black!55}{\revisitstat{0.198}{0.001}} & \textcolor{black!55}{\revisitstat{0.577}{0.001}} & \textcolor{black!55}{\revisitstat{2.03}{0.13}} & \textcolor{black!55}{\revisitstat{0.0549}{0.0041}} & \textcolor{black!55}{\revisitstat{0.723}{0.008}} \\
         & \multirow{-2}{*}{Radar Fields} & Revisit & \revisitstat{22.69}{0.02} & \revisitstat{18.03}{0.03} & \revisitstat{16.48}{0.05} & \revisitstat{0.183}{0.001} & \revisitstat{0.588}{0.002} & \revisitstat{\textbf{1.62}}{0.05} & \revisitstat{0.1048}{0.0164} & \revisitstat{0.642}{0.012} \\
         &  & \textcolor{black!55}{Reference} & \textcolor{black!55}{\revisitstat{26.51}{0.01}} & \textcolor{black!55}{\revisitstat{22.39}{0.01}} & \textcolor{black!55}{\revisitstat{20.05}{0.08}} & \textcolor{black!55}{\revisitstat{0.515}{0.000}} & \textcolor{black!55}{\revisitstat{\underline{0.373}}{0.001}} & \textcolor{black!55}{\revisitstat{1.79}{0.00}} & \textcolor{black!55}{\revisitstat{\underline{0.0421}}{0.0002}} & \textcolor{black!55}{\revisitstat{0.770}{0.000}} \\
         & \multirow{-2}{*}{RadarSplat} & Revisit & \revisitstat{24.36}{0.01} & \revisitstat{20.86}{0.03} & \revisitstat{19.18}{0.03} & \revisitstat{0.464}{0.000} & \revisitstat{\underline{0.402}}{0.001} & \revisitstat{1.86}{0.01} & \revisitstat{0.0477}{0.0005} & \revisitstat{0.729}{0.000} \\
         &  & \textcolor{black!55}{Reference} & \textcolor{black!55}{\revisitstat{\underline{26.92}}{0.01}} & \textcolor{black!55}{\revisitstat{\underline{22.79}}{0.02}} & \textcolor{black!55}{\revisitstat{\underline{20.50}}{0.02}} & \textcolor{black!55}{\revisitstat{\underline{0.535}}{0.000}} & \textcolor{black!55}{\revisitstat{0.433}{0.000}} & \textcolor{black!55}{\revisitstat{\underline{1.72}}{0.00}} & \textcolor{black!55}{\revisitstat{0.0425}{0.0003}} & \textcolor{black!55}{\revisitstat{\underline{0.787}}{0.000}} \\
         & \multirow{-2}{*}{RadarSplat$^{\dagger}$} & Revisit & \revisitstat{\underline{25.74}}{0.06} & \revisitstat{\underline{22.01}}{0.04} & \revisitstat{\underline{19.95}}{0.03} & \revisitstat{\underline{0.510}}{0.000} & \revisitstat{0.448}{0.001} & \revisitstat{\underline{1.71}}{0.00} & \revisitstat{\underline{0.0468}}{0.0003} & \revisitstat{\underline{0.757}}{0.000} \\
         & \cellcolor{blue!7} & \cellcolor{blue!7}\textcolor{black!55}{Reference} & \cellcolor{blue!7}\textcolor{black!55}{\revisitstat{\textbf{27.35}}{0.01}} & \cellcolor{blue!7}\textcolor{black!55}{\revisitstat{\textbf{23.74}}{0.02}} & \cellcolor{blue!7}\textcolor{black!55}{\revisitstat{\textbf{21.27}}{0.08}} & \cellcolor{blue!7}\textcolor{black!55}{\revisitstat{\textbf{0.548}}{0.000}} & \cellcolor{blue!7}\textcolor{black!55}{\revisitstat{\textbf{0.325}}{0.000}} & \cellcolor{blue!7}\textcolor{black!55}{\revisitstat{\textbf{1.54}}{0.03}} & \cellcolor{blue!7}\textcolor{black!55}{\revisitstat{\textbf{0.0379}}{0.0009}} & \cellcolor{blue!7}\textcolor{black!55}{\revisitstat{\textbf{0.823}}{0.001}} \\
         & \cellcolor{blue!7}\multirow{-2}{*}{\algname} & \cellcolor{blue!7}Revisit & \cellcolor{blue!7}\revisitstat{\textbf{26.53}}{0.00} & \cellcolor{blue!7}\revisitstat{\textbf{23.11}}{0.02} & \cellcolor{blue!7}\revisitstat{\textbf{20.59}}{0.15} & \cellcolor{blue!7}\revisitstat{\textbf{0.529}}{0.000} & \cellcolor{blue!7}\revisitstat{\textbf{0.345}}{0.000} & \cellcolor{blue!7}\revisitstat{1.78}{0.02} & \cellcolor{blue!7}\revisitstat{\textbf{0.0461}}{0.0006} & \cellcolor{blue!7}\revisitstat{\textbf{0.766}}{0.001} \\
        \midrule
        \multirow{8}{*}{\rotatebox[origin=c]{90}{Oxford}} &  & \textcolor{black!55}{Reference} & \textcolor{black!55}{\revisitstat{23.50}{0.01}} & \textcolor{black!55}{\revisitstat{16.71}{0.01}} & \textcolor{black!55}{\revisitstat{16.55}{0.01}} & \textcolor{black!55}{\revisitstat{0.246}{0.001}} & \textcolor{black!55}{\revisitstat{0.507}{0.001}} & \textcolor{black!55}{\revisitstat{4.32}{0.12}} & \textcolor{black!55}{\revisitstat{0.2108}{0.0076}} & \textcolor{black!55}{\revisitstat{0.574}{0.008}} \\
         & \multirow{-2}{*}{Radar Fields} & Revisit & \revisitstat{22.30}{0.02} & \revisitstat{16.19}{0.03} & \revisitstat{15.93}{0.02} & \revisitstat{0.212}{0.001} & \revisitstat{0.565}{0.002} & \revisitstat{\underline{3.05}}{0.07} & \revisitstat{0.1659}{0.0118} & \revisitstat{0.519}{0.010} \\
         &  & \textcolor{black!55}{Reference} & \textcolor{black!55}{\revisitstat{25.78}{0.01}} & \textcolor{black!55}{\revisitstat{19.99}{0.04}} & \textcolor{black!55}{\revisitstat{18.87}{0.03}} & \textcolor{black!55}{\revisitstat{0.514}{0.000}} & \textcolor{black!55}{\revisitstat{\underline{0.417}}{0.001}} & \textcolor{black!55}{\revisitstat{\underline{3.22}}{0.00}} & \textcolor{black!55}{\revisitstat{\underline{0.1158}}{0.0001}} & \textcolor{black!55}{\revisitstat{0.584}{0.000}} \\
         & \multirow{-2}{*}{RadarSplat} & Revisit & \revisitstat{22.62}{0.01} & \revisitstat{17.72}{0.02} & \revisitstat{17.11}{0.03} & \revisitstat{0.418}{0.000} & \revisitstat{0.469}{0.001} & \revisitstat{3.37}{0.01} & \revisitstat{0.1402}{0.0008} & \revisitstat{0.479}{0.001} \\
         &  & \textcolor{black!55}{Reference} & \textcolor{black!55}{\revisitstat{\underline{26.02}}{0.01}} & \textcolor{black!55}{\revisitstat{\underline{20.18}}{0.02}} & \textcolor{black!55}{\revisitstat{\underline{18.98}}{0.02}} & \textcolor{black!55}{\revisitstat{\underline{0.527}}{0.001}} & \textcolor{black!55}{\revisitstat{0.472}{0.000}} & \textcolor{black!55}{\revisitstat{3.31}{0.00}} & \textcolor{black!55}{\revisitstat{0.1226}{0.0002}} & \textcolor{black!55}{\revisitstat{\underline{0.599}}{0.000}} \\
         & \multirow{-2}{*}{RadarSplat$^{\dagger}$} & Revisit & \revisitstat{\underline{23.26}}{0.02} & \revisitstat{\underline{18.00}}{0.04} & \revisitstat{\underline{17.52}}{0.03} & \revisitstat{\underline{0.438}}{0.001} & \revisitstat{\underline{0.463}}{0.000} & \revisitstat{3.19}{0.02} & \revisitstat{\underline{0.1258}}{0.0007} & \revisitstat{\underline{0.537}}{0.003} \\
         & \cellcolor{blue!7} & \cellcolor{blue!7}\textcolor{black!55}{Reference} & \cellcolor{blue!7}\textcolor{black!55}{\revisitstat{\textbf{26.63}}{0.01}} & \cellcolor{blue!7}\textcolor{black!55}{\revisitstat{\textbf{21.28}}{0.04}} & \cellcolor{blue!7}\textcolor{black!55}{\revisitstat{\textbf{19.70}}{0.04}} & \cellcolor{blue!7}\textcolor{black!55}{\revisitstat{\textbf{0.552}}{0.000}} & \cellcolor{blue!7}\textcolor{black!55}{\revisitstat{\textbf{0.366}}{0.000}} & \cellcolor{blue!7}\textcolor{black!55}{\revisitstat{\textbf{2.13}}{0.07}} & \cellcolor{blue!7}\textcolor{black!55}{\revisitstat{\textbf{0.0637}}{0.0044}} & \cellcolor{blue!7}\textcolor{black!55}{\revisitstat{\textbf{0.764}}{0.004}} \\
         & \cellcolor{blue!7}\multirow{-2}{*}{\algname} & \cellcolor{blue!7}Revisit & \cellcolor{blue!7}\revisitstat{\textbf{24.89}}{0.00} & \cellcolor{blue!7}\revisitstat{\textbf{19.24}}{0.02} & \cellcolor{blue!7}\revisitstat{\textbf{18.45}}{0.02} & \cellcolor{blue!7}\revisitstat{\textbf{0.498}}{0.000} & \cellcolor{blue!7}\revisitstat{\textbf{0.402}}{0.001} & \cellcolor{blue!7}\revisitstat{\textbf{2.74}}{0.12} & \cellcolor{blue!7}\revisitstat{\textbf{0.1091}}{0.0154} & \cellcolor{blue!7}\revisitstat{\textbf{0.690}}{0.003} \\
        \bottomrule
    \end{tabular}%
    \par\vspace{3pt}
    \begin{minipage}{\textwidth}
        \scriptsize
        PSNR: dB; RMSE and R-CD: m. $\dagger$: with beamwise pose and Doppler precorrection.
    \end{minipage}
    \endgroup
\end{table*}

%% file: tab/suppl/nankou_benchmark.tex
\begin{table*}[t]
    \centering
    \caption{Detailed scene-level reconstruction and reuse results on Nankou. Models trained on the low-speed traversal are evaluated on the medium- and high-speed traversals without further optimization. The best result and the runner-up among available results for each scene and traversal are highlighted in \textbf{bold} and \underline{underline}, respectively, ranked before rounding.}
    \label{tab:supp_nankou_benchmark}
    \begingroup
    \footnotesize
    \setlength{\tabcolsep}{3pt}
    \begin{tabular}{@{}cl*{12}{c}@{}}
        \toprule
        & \multirow{2}{*}[-0.5ex]{Method} & \multicolumn{6}{c}{Medium speed} & \multicolumn{6}{c}{High speed} \\
        \cmidrule(lr){3-8}\cmidrule(l){9-14}
        & & PSNR$\uparrow$ & SSIM$\uparrow$ & LPIPS$\downarrow$ & RMSE$\downarrow$ & R-CD$\downarrow$ & F1$\uparrow$ & PSNR$\uparrow$ & SSIM$\uparrow$ & LPIPS$\downarrow$ & RMSE$\downarrow$ & R-CD$\downarrow$ & F1$\uparrow$ \\
        \midrule
        \multirow{4}{*}{\rotatebox[origin=c]{90}{\scriptsize Alleyway}} & Radar Fields & 18.13 & 0.082 & 0.759 & \textbf{10.39} & \underline{1.1365} & \underline{0.489} & 18.04 & 0.081 & 0.761 & \underline{10.59} & \underline{1.1579} & \underline{0.515} \\
         & RadarSplat & 23.43 & 0.433 & \textbf{0.672} & 13.00 & 1.5408 & 0.331 & 22.55 & 0.415 & \textbf{0.679} & 12.84 & 1.4942 & 0.356 \\
         & RadarSplat$^{\dagger}$ & \underline{23.61} & \underline{0.447} & \underline{0.705} & 11.93 & 1.3016 & 0.447 & \underline{22.82} & \underline{0.431} & \underline{0.710} & 11.68 & 1.2407 & 0.468 \\
         & \cellcolor{blue!7}\algname & \cellcolor{blue!7}\textbf{25.40} & \cellcolor{blue!7}\textbf{0.470} & \cellcolor{blue!7}0.725 & \cellcolor{blue!7}\underline{10.66} & \cellcolor{blue!7}\textbf{1.0363} & \cellcolor{blue!7}\textbf{0.579} & \cellcolor{blue!7}\textbf{25.08} & \cellcolor{blue!7}\textbf{0.461} & \cellcolor{blue!7}0.726 & \cellcolor{blue!7}\textbf{10.56} & \cellcolor{blue!7}\textbf{1.0129} & \cellcolor{blue!7}\textbf{0.596} \\
        \midrule
        \multirow{4}{*}{\rotatebox[origin=c]{90}{\scriptsize Plaza}} & Radar Fields & 16.31 & 0.065 & 0.782 & 1.64 & 0.0483 & 0.477 & 16.27 & 0.064 & 0.782 & 1.56 & 0.0429 & 0.511 \\
         & RadarSplat & 22.40 & 0.408 & \textbf{0.645} & 3.21 & 0.1043 & 0.413 & 21.50 & 0.382 & \textbf{0.652} & 3.17 & 0.0982 & 0.441 \\
         & RadarSplat$^{\dagger}$ & \underline{22.77} & \underline{0.433} & \underline{0.697} & \underline{1.31} & \underline{0.0421} & \underline{0.579} & \underline{21.65} & \underline{0.412} & \underline{0.703} & \underline{1.36} & \underline{0.0389} & \underline{0.606} \\
         & \cellcolor{blue!7}\algname & \cellcolor{blue!7}\textbf{25.47} & \cellcolor{blue!7}\textbf{0.472} & \cellcolor{blue!7}0.745 & \cellcolor{blue!7}\textbf{0.71} & \cellcolor{blue!7}\textbf{0.0370} & \cellcolor{blue!7}\textbf{0.695} & \cellcolor{blue!7}\textbf{25.23} & \cellcolor{blue!7}\textbf{0.462} & \cellcolor{blue!7}0.749 & \cellcolor{blue!7}\textbf{0.67} & \cellcolor{blue!7}\textbf{0.0340} & \cellcolor{blue!7}\textbf{0.724} \\
        \bottomrule
    \end{tabular}%
    \par\vspace{3pt}
    \begin{minipage}{\textwidth}
        \scriptsize
        PSNR: dB; RMSE and R-CD: m. $\dagger$: with beamwise pose and Doppler precorrection.
    \end{minipage}
    \endgroup
\end{table*}

%% file: tab/suppl/artifact_ablation.tex
\begin{table*}[t]
    \centering
    \caption{Detailed ablation of structured artifact generation on Boreas. Best and runner-up results are highlighted in \textbf{bold} and \underline{underline}, respectively, using unrounded values.}
    \label{tab:supp_artifact_ablation}
    \begingroup
    \footnotesize
    \setlength{\tabcolsep}{3pt}
    \begin{tabular}{@{}cc*{12}{c}@{}}
        \toprule
        \multirow{2}{*}{Saturation} & \multirow{2}{*}{Repeat} & \multicolumn{6}{c}{Held-out} & \multicolumn{6}{c}{Frozen-scene revisit} \\
        \cmidrule(lr){3-8}\cmidrule(l){9-14}
        & & PSNR$\uparrow$ & $\mathrm{PSNR}_{\mathrm{sat}}\uparrow$ & $\mathrm{PSNR}_{\mathrm{rep}}\uparrow$ & SSIM$\uparrow$ & RMSE$\downarrow$ & R-CD$\downarrow$ & PSNR$\uparrow$ & $\mathrm{PSNR}_{\mathrm{sat}}\uparrow$ & $\mathrm{PSNR}_{\mathrm{rep}}\uparrow$ & SSIM$\uparrow$ & RMSE$\downarrow$ & R-CD$\downarrow$ \\
        \midrule
         &  & 27.03 & 23.40 & 19.78 & 0.534 & 2.44 & 0.0633 & 26.44 & 22.89 & 19.69 & 0.520 & 2.73 & 0.0816 \\
         & $\checkmark$ & 26.71 & 22.66 & 19.33 & 0.525 & \underline{1.75} & \underline{0.0413} & 26.21 & 22.23 & 19.36 & 0.513 & 2.12 & 0.0669 \\
        $\checkmark$ &  & \textbf{27.13} & \textbf{23.68} & \underline{19.88} & \underline{0.540} & 1.84 & 0.0422 & \underline{26.51} & \textbf{23.14} & \underline{19.96} & \underline{0.527} & \underline{2.04} & \underline{0.0537} \\
        \rowcolor{blue!7}
        $\checkmark$ & $\checkmark$ & \underline{27.12} & \underline{23.60} & \textbf{20.03} & \textbf{0.541} & \textbf{1.59} & \textbf{0.0348} & \textbf{26.53} & \underline{23.11} & \textbf{20.59} & \textbf{0.529} & \textbf{1.78} & \textbf{0.0461} \\
        \bottomrule
    \end{tabular}
    \par\vspace{3pt}
    \begin{minipage}{\textwidth}
        \scriptsize
        $\checkmark$: enabled; blank: disabled. Beamwise acquisition and Doppler remain enabled. Disabling repeat also makes the repeat-vacating loss zero. PSNR: dB; R-CD: m.
    \end{minipage}
    \endgroup
\end{table*}

%% file: tab/suppl/scene_support_ablation.tex
\begin{table*}[t]
    \centering
    \caption{Ablation of scene support regularization on Boreas. Best and runner-up results are highlighted in \textbf{bold} and \underline{underline}, respectively, using unrounded values.}
    \label{tab:supp_scene_support_ablation}
    \begingroup
    \footnotesize
    \setlength{\tabcolsep}{3pt}
    \begin{tabular}{@{}cc*{14}{c}@{}}
        \toprule
        \multirow{2}{*}{Sparsity} & \multirow{2}{*}{Entropy} & \multicolumn{7}{c}{Held-out} & \multicolumn{7}{c}{Frozen-scene revisit} \\
        \cmidrule(lr){3-9}\cmidrule(l){10-16}
        & & PSNR$\uparrow$ & SSIM$\uparrow$ & RMSE$\downarrow$ & R-CD$\downarrow$ & Prec.$\uparrow$ & Recall$\uparrow$ & F1$\uparrow$ & PSNR$\uparrow$ & SSIM$\uparrow$ & RMSE$\downarrow$ & R-CD$\downarrow$ & Prec.$\uparrow$ & Recall$\uparrow$ & F1$\uparrow$ \\
        \midrule
         &  & \textbf{27.12} & 0.541 & 3.09 & 0.0895 & 0.554 & \textbf{0.974} & 0.703 & 26.52 & 0.528 & 3.14 & 0.0914 & 0.513 & \textbf{0.947} & 0.661 \\
         & $\checkmark$ & 27.12 & 0.541 & \underline{1.87} & \underline{0.0381} & 0.690 & \underline{0.947} & 0.797 & 26.52 & 0.528 & \underline{2.02} & \underline{0.0461} & 0.643 & \underline{0.917} & 0.753 \\
        $\checkmark$ &  & \underline{27.12} & \underline{0.541} & 1.97 & 0.0427 & \underline{0.720} & 0.916 & \underline{0.804} & \underline{26.52} & \underline{0.529} & 2.10 & 0.0491 & \underline{0.664} & 0.879 & \underline{0.754} \\
        \rowcolor{blue!7}
        $\checkmark$ & $\checkmark$ & 27.12 & \textbf{0.541} & \textbf{1.59} & \textbf{0.0348} & \textbf{0.761} & 0.875 & \textbf{0.811} & \textbf{26.53} & \textbf{0.529} & \textbf{1.73} & \textbf{0.0461} & \textbf{0.707} & 0.843 & \textbf{0.766} \\
        \bottomrule
    \end{tabular}
    \par\vspace{3pt}
    \begin{minipage}{\textwidth}
        \scriptsize
        $\checkmark$: enabled; blank: disabled. PSNR: dB; RMSE and R-CD: m.
    \end{minipage}
    \endgroup
\end{table*}

%% file: tab/suppl/constraint_ablation.tex
\begin{table}[t]
    \centering
    \caption{Ablation of repeat vacating on Boreas. Best and runner-up results are highlighted in \textbf{bold} and \underline{underline}, respectively, using unrounded values.}
    \label{tab:supp_repeat_vacating_ablation}
    \begingroup
    \footnotesize
    \setlength{\tabcolsep}{2pt}
    \begin{tabular}{@{}c*{6}{c}@{}}
        \toprule
        Vacating & PSNR$\uparrow$ & SSIM$\uparrow$ & R-CD$\downarrow$ & Prec.$\uparrow$ & Recall$\uparrow$ & F1$\uparrow$ \\
        \midrule
        & \multicolumn{6}{l@{}}{\textit{Held-out}} \\[2pt]
        & \textbf{27.14} & \underline{0.540} & \underline{0.0369} & \underline{0.747} & \textbf{0.894} & \underline{0.811} \\
        \rowcolor{blue!7}
        $\checkmark$ & \underline{27.12} & \textbf{0.541} & \textbf{0.0348} & \textbf{0.762} & \underline{0.877} & \textbf{0.811} \\
        \midrule
        & \multicolumn{6}{l@{}}{\textit{Frozen-scene revisit}} \\[2pt]
        & \textbf{26.54} & \underline{0.527} & \underline{0.0489} & \underline{0.690} & \textbf{0.858} & \underline{0.762} \\
        \rowcolor{blue!7}
        $\checkmark$ & \underline{26.53} & \textbf{0.529} & \textbf{0.0461} & \textbf{0.709} & \underline{0.845} & \textbf{0.768} \\
        \bottomrule
    \end{tabular}
    \par\vspace{3pt}
    \begin{minipage}{\columnwidth}
        \scriptsize
        $\checkmark$: $\lambda_{\mathrm{vac}}=1$; blank: $\lambda_{\mathrm{vac}}=0$. PSNR: dB; R-CD: m.
    \end{minipage}
    \endgroup
\end{table}

\begin{table}[t]
    \centering
    \caption{Ablation of artifact-source stop-gradient on Boreas. Best and runner-up results are highlighted in \textbf{bold} and \underline{underline}, respectively, using unrounded values.}
    \label{tab:supp_stop_gradient_ablation}
    \begingroup
    \footnotesize
    \setlength{\tabcolsep}{2pt}
    \begin{tabular}{@{}c*{6}{c}@{}}
        \toprule
        SG & PSNR$\uparrow$ & SSIM$\uparrow$ & R-CD$\downarrow$ & Prec.$\uparrow$ & Recall$\uparrow$ & F1$\uparrow$ \\
        \midrule
        & \multicolumn{6}{l@{}}{\textit{Held-out}} \\[2pt]
        & \underline{27.08} & \underline{0.541} & \underline{0.0388} & \textbf{0.773} & \underline{0.826} & \underline{0.795} \\
        \rowcolor{blue!7}
        $\checkmark$ & \textbf{27.12} & \textbf{0.541} & \textbf{0.0348} & \underline{0.761} & \textbf{0.877} & \textbf{0.811} \\
        \midrule
        & \multicolumn{6}{l@{}}{\textit{Frozen-scene revisit}} \\[2pt]
        & \underline{26.49} & \underline{0.527} & \underline{0.0552} & \textbf{0.723} & \underline{0.789} & \underline{0.750} \\
        \rowcolor{blue!7}
        $\checkmark$ & \textbf{26.53} & \textbf{0.529} & \textbf{0.0461} & \underline{0.708} & \textbf{0.845} & \textbf{0.767} \\
        \bottomrule
    \end{tabular}
    \par\vspace{3pt}
    \begin{minipage}{\columnwidth}
        \scriptsize
        $\checkmark$: enabled; blank: disabled. SG denotes artifact-source stop-gradient. PSNR: dB; R-CD: m.
    \end{minipage}
    \endgroup
\end{table}

%% file: tab/suppl/candidate_beam_selection.tex
\begin{table}[t]
    \centering
    \caption{Accuracy of candidate beam selection on Boreas and Oxford Radar RobotCar.}
    \label{tab:supp_candidate_beam_selection}
    \begingroup
    \footnotesize
    \setlength{\tabcolsep}{3pt}
    \begin{tabular}{@{}lcccc@{}}
        \toprule
        \multirow{2}{*}{Dataset} & \multirow{2}{*}{Retained (\%)} & \multicolumn{3}{c}{Rendering difference} \\
        \cmidrule(l){3-5}
        & & MAE$\downarrow$ & RMSE$\downarrow$ & Max. abs.$\downarrow$ \\
        \midrule
        Boreas & 3.91 & $4.41\!\times\!10^{-6}$ & $4.47\!\times\!10^{-5}$ & 0.0217 \\
        Oxford & 3.98 & $3.03\!\times\!10^{-6}$ & $6.46\!\times\!10^{-5}$ & 0.0745 \\
        \bottomrule
    \end{tabular}
    \par\vspace{3pt}
    \begin{minipage}{\columnwidth}
        \scriptsize
        Retained: percentage of all Gaussian--beam pairs kept after selection. Errors are computed between candidate-selected predictions and exhaustive pairing. MAE and RMSE are averaged over scans; Max. abs. denotes the largest per-pixel absolute difference across all scans.
    \end{minipage}
    \endgroup
\end{table}

%% file: main.bib
@inproceedings{barnesOxfordRadarRobotCar2020a,
  title = {The {{Oxford Radar RobotCar Dataset}}: {{A Radar Extension}} to the {{Oxford RobotCar Dataset}}},
  shorttitle = {The {{Oxford Radar RobotCar Dataset}}},
  booktitle = {2020 {{IEEE International Conference}} on {{Robotics}} and {{Automation}} ({{ICRA}})},
  author = {Barnes, Dan and Gadd, Matthew and Murcutt, Paul and Newman, Paul and Posner, Ingmar},
  year = 2020,
  month = may,
  pages = {6433--6438},
  issn = {2577-087X},
  doi = {10.1109/ICRA40945.2020.9196884},
  urldate = {2026-09-30}
}

@inproceedings{bialerRadSimRealBridgingGap2024a,
  title = {{{RadSimReal}}: {{Bridging}} the {{Gap Between Synthetic}} and {{Real Data}} in {{Radar Object Detection With Simulation}}},
  shorttitle = {{{RadSimReal}}},
  booktitle = {2024 {{IEEE}}/{{CVF Conference}} on {{Computer Vision}} and {{Pattern Recognition}} ({{CVPR}})},
  author = {Bialer, Oded and Haitman, Yuval},
  year = 2024,
  month = jun,
  pages = {15407--15416},
  issn = {2575-7075},
  doi = {10.1109/CVPR52733.2024.01459},
  urldate = {2026-10-01}
}

@inproceedings{bijelicSeeingFogSeeing2020,
  title = {Seeing {{Through Fog Without Seeing Fog}}: {{Deep Multimodal Sensor Fusion}} in {{Unseen Adverse Weather}}},
  shorttitle = {Seeing {{Through Fog Without Seeing Fog}}},
  booktitle = {2020 {{IEEE}}/{{CVF Conference}} on {{Computer Vision}} and {{Pattern Recognition}} ({{CVPR}})},
  author = {Bijelic, Mario and Gruber, Tobias and Mannan, Fahim and Kraus, Florian and Ritter, Werner and Dietmayer, Klaus and Heide, Felix},
  year = 2020,
  month = jun,
  pages = {11679--11689},
  issn = {2575-7075},
  doi = {10.1109/CVPR42600.2020.01170},
  urldate = {2026-09-30}
}

@inproceedings{bortsCaRaFeCameraRadarRadiance2026,
  title = {{{CaRaFe}}: {{Camera-Radar Radiance Fields}} for {{Scene Reconstruction}}},
  shorttitle = {{{CaRaFe}}},
  booktitle = {ACM SIGGRAPH Conference Papers},
  author = {Borts, David and Ost, Julian and Basu, Shamik and Broedermann, Tim and Ramazzina, Andrea and Sakaridis, Christos and Bijelic, Mario and Heide, Felix},
  year = 2026,
  month = jul,
  series = {{{SIGGRAPH Conference Papers}} '26},
  pages = {1--12},
  publisher = {Association for Computing Machinery},
  address = {New York, NY, USA},
  doi = {10.1145/3799902.3811192},
  urldate = {2026-10-01},
  isbn = {979-8-4007-2554-8}
}

@inproceedings{bortsRadarFieldsFrequencySpace2024,
  title = {Radar {{Fields}}: {{Frequency-Space Neural Scene Representations}} for {{FMCW Radar}}},
  shorttitle = {Radar {{Fields}}},
  booktitle = {ACM SIGGRAPH Conference Papers},
  author = {Borts, David and Liang, Erich and Broedermann, Tim and Ramazzina, Andrea and Walz, Stefanie and Palladin, Edoardo and Sun, Jipeng and Brueggemann, David and Sakaridis, Christos and Van Gool, Luc and Bijelic, Mario and Heide, Felix},
  year = 2024,
  month = jul,
  pages = {1--10},
  publisher = {ACM},
  address = {Denver CO USA},
  doi = {10.1145/3641519.3657510},
  urldate = {2025-09-25},
  isbn = {979-8-4007-0525-0}
}

@article{burnettBoreasMultiseasonAutonomous2023,
  title = {Boreas: {{A}} Multi-Season Autonomous Driving Dataset},
  shorttitle = {Boreas},
  author = {Burnett, Keenan and Yoon, David J and Wu, Yuchen and Li, Andrew Z and Zhang, Haowei and Lu, Shichen and Qian, Jingxing and Tseng, Wei-Kang and Lambert, Andrew and Leung, Keith YK and Schoellig, Angela P and Barfoot, Timothy D},
  year = 2023,
  month = jan,
  journal = {The International Journal of Robotics Research},
  volume = {42},
  number = {1-2},
  pages = {33--42},
  publisher = {SAGE Publications Ltd STM},
  issn = {0278-3649},
  doi = {10.1177/02783649231160195},
  urldate = {2026-09-30}
}

@article{burnettContinuousTimeRadarInertialLidarInertial2025,
  title = {Continuous-{{Time Radar-Inertial}} and {{Lidar-Inertial Odometry Using}} a {{Gaussian Process Motion Prior}}},
  author = {Burnett, Keenan and Schoellig, Angela P. and Barfoot, Timothy D.},
  year = 2025,
  journal = {IEEE Transactions on Robotics},
  volume = {41},
  pages = {1059--1076},
  issn = {1941-0468},
  doi = {10.1109/TRO.2024.3521856},
  urldate = {2026-09-30}
}

@article{burnettWeNeedCompensate2021a,
  title = {Do {{We Need}} to {{Compensate}} for {{Motion Distortion}} and {{Doppler Effects}} in {{Spinning Radar Navigation}}?},
  author = {Burnett, Keenan and Schoellig, Angela P. and Barfoot, Timothy D.},
  year = 2021,
  month = apr,
  journal = {IEEE Robotics and Automation Letters},
  volume = {6},
  number = {2},
  pages = {771--778},
  issn = {2377-3766},
  doi = {10.1109/LRA.2021.3052439},
  urldate = {2026-09-30}
}

@inproceedings{chenRadarSimSimulatingSingleChip2026,
  title = {{{RadarSim}}: {{Simulating Single-Chip Radar Via Multimodal Neural Fields}}},
  shorttitle = {{{RadarSim}}},
  booktitle = {2026 {{International Conference}} on {{3D Vision}} ({{3DV}})},
  author = {Chen, Chuhan and Huang, Tianshu and Prabhakara, Akarsh and Mummadi, Chaithanya Kumar and Cong, Zhongxiao and Rowe, Anthony and O'Toole, Matthew and Ramanan, Deva},
  year = 2026,
  month = mar,
  pages = {1258--1268},
  issn = {2475-7888},
  doi = {10.1109/3DV69130.2026.00124},
  urldate = {2026-10-01}
}

@inproceedings{dellenbachCTICPRealtimeElastic2022a,
  title = {{{CT-ICP}}: {{Real}}-Time {{Elastic LiDAR Odometry}} with {{Loop Closure}}},
  shorttitle = {{{CT-ICP}}},
  booktitle = {2022 {{International Conference}} on {{Robotics}} and {{Automation}} ({{ICRA}})},
  author = {Dellenbach, Pierre and Deschaud, Jean-Emmanuel and Jacquet, Bastien and Goulette, Fran{\c c}ois},
  year = 2022,
  month = may,
  pages = {5580--5586},
  doi = {10.1109/ICRA46639.2022.9811849},
  urldate = {2026-10-01}
}

@inproceedings{guoNeRFReNNeuralRadiance2022a,
  title = {{{NeRFReN}}: {{Neural Radiance Fields}} with {{Reflections}}},
  shorttitle = {{{NeRFReN}}},
  booktitle = {2022 {{IEEE}}/{{CVF Conference}} on {{Computer Vision}} and {{Pattern Recognition}} ({{CVPR}})},
  author = {Guo, Yuan-Chen and Kang, Di and Bao, Linchao and He, Yu and Zhang, Song-Hai},
  year = 2022,
  month = jun,
  pages = {18388--18397},
  issn = {2575-7075},
  doi = {10.1109/CVPR52688.2022.01786},
  urldate = {2026-10-01}
}

@article{harlowNewWaveRobotics2024a,
  title = {A {{New Wave}} in {{Robotics}}: {{Survey}} on {{Recent MmWave Radar Applications}} in {{Robotics}}},
  shorttitle = {A {{New Wave}} in {{Robotics}}},
  author = {Harlow, Kyle and Jang, Hyesu and Barfoot, Timothy D. and Kim, Ayoung and Heckman, Christoffer},
  year = 2024,
  journal = {IEEE Transactions on Robotics},
  volume = {40},
  pages = {4544--4560},
  issn = {1941-0468},
  doi = {10.1109/TRO.2024.3463504},
  urldate = {2026-10-01}
}

@inproceedings{hessSplatADRealTimeLidar2025,
  title = {{{SplatAD}}: {{Real-Time Lidar}} and {{Camera Rendering}} with {{3D Gaussian Splatting}} for {{Autonomous Driving}}},
  shorttitle = {{{SplatAD}}},
  booktitle = {2025 {{IEEE}}/{{CVF Conference}} on {{Computer Vision}} and {{Pattern Recognition}} ({{CVPR}})},
  author = {Hess, Georg and Lindstr{\"o}m, Carl and Fatemi, Maryam and Petersson, Christoffer and Svensson, Lennart},
  year = 2025,
  month = jun,
  pages = {11982--11992},
  issn = {2575-7075},
  doi = {10.1109/CVPR52734.2025.01119},
  urldate = {2026-09-30}
}

@inproceedings{hirsenkornRayLaunchingApproach2017,
  title = {A Ray Launching Approach for Modeling an {{FMCW}} Radar System},
  booktitle = {2017 18th {{International Radar Symposium}} ({{IRS}})},
  author = {Hirsenkorn, Nils and Subkowski, Paul and Hanke, Timo and Schaermann, Alexander and Rauch, Andreas and Rasshofer, Ralph and Biebl, Erwin},
  year = 2017,
  month = jun,
  pages = {1--10},
  issn = {2155-5753},
  doi = {10.23919/IRS.2017.8008120},
  urldate = {2026-10-01}
}

@inproceedings{huangDARTImplicitDoppler2024,
  title = {{{DART}}: {{Implicit Doppler Tomography}} for {{Radar Novel View Synthesis}}},
  shorttitle = {{{DART}}},
  booktitle = {2024 {{IEEE}}/{{CVF Conference}} on {{Computer Vision}} and {{Pattern Recognition}} ({{CVPR}})},
  author = {Huang, Tianshu and Miller, John and Prabhakara, Akarsh and Jin, Tao and Laroia, Tarana and Kolter, Zico and Rowe, Anthony},
  year = 2024,
  month = jun,
  pages = {24118--24129},
  publisher = {IEEE},
  address = {Seattle, WA, USA},
  doi = {10.1109/CVPR52733.2024.02277},
  urldate = {2025-01-18},
  copyright = {https://doi.org/10.15223/policy-029},
  isbn = {979-8-3503-5300-6}
}

@inproceedings{huangNeuralLiDARFields2023,
  title = {Neural {{LiDAR Fields}} for {{Novel View Synthesis}}},
  booktitle = {2023 {{IEEE}}/{{CVF International Conference}} on {{Computer Vision}} ({{ICCV}})},
  author = {Huang, Shengyu and Gojcic, Zan and Wang, Zian and Williams, Francis and Kasten, Yoni and Fidler, Sanja and Schindler, Konrad and Litany, Or},
  year = 2023,
  month = oct,
  pages = {18190--18200},
  issn = {2380-7504},
  doi = {10.1109/ICCV51070.2023.01672},
  urldate = {2026-10-01}
}

@article{kerbl3DGaussianSplatting2023d,
  title = {{{3D Gaussian Splatting}} for {{Real-Time Radiance Field Rendering}}},
  author = {Kerbl, Bernhard and Kopanas, Georgios and Leimkuehler, Thomas and Drettakis, George},
  year = 2023,
  month = jul,
  journal = {ACM Transactions on Graphics (TOG)},
  volume = {42},
  number = {4},
  pages = {139:1--139:14},
  issn = {0730-0301},
  doi = {10.1145/3592433},
  urldate = {2026-09-30}
}

@article{kungRadarOccupancyPrediction2022a,
  title = {Radar {{Occupancy Prediction With Lidar Supervision While Preserving Long-Range Sensing}} and {{Penetrating Capabilities}}},
  author = {Kung, Pou-Chun and Wang, Chieh-Chih and Lin, Wen-Chieh},
  year = 2022,
  month = apr,
  journal = {IEEE Robotics and Automation Letters},
  volume = {7},
  number = {2},
  pages = {2637--2643},
  issn = {2377-3766},
  doi = {10.1109/LRA.2022.3144528},
  urldate = {2026-10-01}
}

@inproceedings{kungRadarSplatRadarGaussian2025b,
  title = {{{RadarSplat}}: {{Radar Gaussian Splatting}} for {{High-Fidelity Data Synthesis}} and {{3D Reconstruction}} of {{Autonomous Driving Scenes}}},
  shorttitle = {{{RadarSplat}}},
  booktitle = {Proceedings of the {{IEEE}}/{{CVF International Conference}} on {{Computer Vision}}},
  author = {Kung, Pou-Chun and Harisha, Skanda and Vasudevan, Ram and Eid, Aline and Skinner, Katherine A.},
  year = 2025,
  pages = {27596--27606},
  urldate = {2026-07-01}
}

@inproceedings{levySeaThruNeRFNeuralRadiance2023,
  title = {{{SeaThru-NeRF}}: {{Neural Radiance Fields}} in {{Scattering Media}}},
  shorttitle = {{{SeaThru-NeRF}}},
  booktitle = {2023 {{IEEE}}/{{CVF Conference}} on {{Computer Vision}} and {{Pattern Recognition}} ({{CVPR}})},
  author = {Levy, Deborah and Peleg, Amit and Pearl, Naama and Rosenbaum, Dan and Akkaynak, Derya and Korman, Simon and Treibitz, Tali},
  year = 2023,
  month = jun,
  pages = {56--65},
  issn = {2575-7075},
  doi = {10.1109/CVPR52729.2023.00014},
  urldate = {2026-10-01}
}

@article{liUSBNeRFUnrollingShutter2024,
  title = {{{USB-NeRF}}: {{Unrolling Shutter Bundle Adjusted Neural Radiance Fields}}},
  shorttitle = {{{USB-NeRF}}},
  author = {Li, Moyang and Wang, Peng and Zhao, Lingzhe and Liao, Bangyan and Liu, Peidong},
  year = 2024,
  month = may,
  journal = {International Conference on Learning Representations},
  volume = {2024},
  pages = {55719--55739},
  urldate = {2026-10-01}
}

@inproceedings{liWaterSplattingFastUnderwater2025,
  title = {{{WaterSplatting}}: {{Fast Underwater 3D Scene Reconstruction Using Gaussian Splatting}}},
  shorttitle = {{{WaterSplatting}}},
  booktitle = {2025 {{International Conference}} on {{3D Vision}} ({{3DV}})},
  author = {Li, Huapeng and Song, Wenxuan and Xu, Tianao and Elsig, Alexandre and Kulhanek, Jonas},
  year = 2025,
  month = mar,
  pages = {969--978},
  issn = {2475-7888},
  doi = {10.1109/3DV66043.2025.00094},
  urldate = {2026-10-01}
}

@inproceedings{luGeRaFNeuralGeometry2025,
  title = {{{GeRaF}}: {{Neural Geometry Reconstruction}} from {{Radio Frequency Signals}}},
  shorttitle = {{{GeRaF}}},
  booktitle = {Advances in {{Neural Information Processing Systems}}},
  author = {Lu, Jiachen and Shanbhag, Hailan and Al Hassanieh, Haitham},
  year = 2025,
  volume = {38, Main Conference},
  pages = {94200--94230},
  publisher = {Curran Associates, Inc.},
  doi = {10.52202/085713-3151},
  urldate = {2026-10-01}
}

@inproceedings{maDeblurNeRFNeuralRadiance2022,
  title = {Deblur-{{NeRF}}: {{Neural Radiance Fields}} from {{Blurry Images}}},
  shorttitle = {Deblur-{{NeRF}}},
  booktitle = {2022 {{IEEE}}/{{CVF Conference}} on {{Computer Vision}} and {{Pattern Recognition}} ({{CVPR}})},
  author = {Ma, Li and Li, Xiaoyu and Liao, Jing and Zhang, Qi and Wang, Xuan and Wang, Jue and Sander, Pedro V.},
  year = 2022,
  month = jun,
  pages = {12851--12860},
  issn = {2575-7075},
  doi = {10.1109/CVPR52688.2022.01252},
  urldate = {2026-10-01}
}

@inproceedings{manivasagamLiDARsimRealisticLiDAR2020a,
  title = {{{LiDARsim}}: {{Realistic LiDAR Simulation}} by {{Leveraging}} the {{Real World}}},
  shorttitle = {{{LiDARsim}}},
  booktitle = {2020 {{IEEE}}/{{CVF Conference}} on {{Computer Vision}} and {{Pattern Recognition}} ({{CVPR}})},
  author = {Manivasagam, Sivabalan and Wang, Shenlong and Wong, Kelvin and Zeng, Wenyuan and Sazanovich, Mikita and Tan, Shuhan and Yang, Bin and Ma, Wei-Chiu and Urtasun, Raquel},
  year = 2020,
  month = jun,
  pages = {11164--11173},
  issn = {2575-7075},
  doi = {10.1109/CVPR42600.2020.01118},
  urldate = {2026-10-01}
}

@inproceedings{martin-bruallaNeRFWildNeural2021,
  title = {{{NeRF}} in the {{Wild}}: {{Neural Radiance Fields}} for {{Unconstrained Photo Collections}}},
  shorttitle = {{{NeRF}} in the {{Wild}}},
  booktitle = {2021 {{IEEE}}/{{CVF Conference}} on {{Computer Vision}} and {{Pattern Recognition}} ({{CVPR}})},
  author = {{Martin-Brualla}, Ricardo and Radwan, Noha and Sajjadi, Mehdi S. M. and Barron, Jonathan T. and Dosovitskiy, Alexey and Duckworth, Daniel},
  year = 2021,
  month = jun,
  pages = {7206--7215},
  issn = {2575-7075},
  doi = {10.1109/CVPR46437.2021.00713},
  urldate = {2026-10-01}
}

@article{mildenhallNeRFRepresentingScenes2021b,
  title = {{{NeRF}}: Representing Scenes as Neural Radiance Fields for View Synthesis},
  shorttitle = {{{NeRF}}},
  author = {Mildenhall, Ben and Srinivasan, Pratul P. and Tancik, Matthew and Barron, Jonathan T. and Ramamoorthi, Ravi and Ng, Ren},
  year = 2021,
  month = dec,
  journal = {Communications of the ACM},
  volume = {65},
  number = {1},
  pages = {99--106},
  issn = {0001-0782},
  doi = {10.1145/3503250},
  urldate = {2026-09-30}
}

@article{mullerInstantNeuralGraphics2022,
  title = {Instant Neural Graphics Primitives with a Multiresolution Hash Encoding},
  author = {M{\"u}ller, Thomas and Evans, Alex and Schied, Christoph and Keller, Alexander},
  year = 2022,
  month = jul,
  journal = {ACM Transactions on Graphics (TOG)},
  volume = {41},
  number = {4},
  pages = {102:1--102:15},
  issn = {0730-0301},
  doi = {10.1145/3528223.3530127},
  urldate = {2026-10-01}
}

@incollection{niuRSNeRFNeuralRadiance2025,
  title = {{{RS-NeRF}}: {{Neural Radiance Fields}} from {{Rolling Shutter Images}}},
  shorttitle = {{{RS-NeRF}}},
  booktitle = {Computer {{Vision}} -- {{ECCV}} 2024},
  author = {Niu, Muyao and Chen, Tong and Zhan, Yifan and Li, Zhuoxiao and Ji, Xiang and Zheng, Yinqiang},
  editor = {Leonardis, Ale{\v s} and Ricci, Elisa and Roth, Stefan and Russakovsky, Olga and Sattler, Torsten and Varol, G{\"u}l},
  year = 2025,
  volume = {15104},
  pages = {163--180},
  publisher = {Springer Nature Switzerland},
  address = {Cham},
  doi = {10.1007/978-3-031-72952-2_10},
  urldate = {2026-10-01},
  isbn = {978-3-031-72951-5 978-3-031-72952-2}
}

@inproceedings{rafidashtiNeuRadarNeuralRadiance2025,
  title = {{{NeuRadar}}: {{Neural Radiance Fields}} for {{Automotive Radar Point Clouds}}},
  shorttitle = {{{NeuRadar}}},
  booktitle = {2025 {{IEEE}}/{{CVF Conference}} on {{Computer Vision}} and {{Pattern Recognition Workshops}} ({{CVPRW}})},
  author = {Rafidashti, Mahan and Lan, Ji and Fatemi, Maryam and Fu, Junsheng and Hammarstrand, Lars and Svensson, Lennart},
  year = 2025,
  month = jun,
  pages = {2479--2489},
  issn = {2160-7516},
  doi = {10.1109/CVPRW67362.2025.00234},
  urldate = {2026-10-01}
}

@inproceedings{ramazzinaScatterNeRFSeeingFog2023,
  title = {{{ScatterNeRF}}: {{Seeing Through Fog}} with {{Physically-Based Inverse Neural Rendering}}},
  shorttitle = {{{ScatterNeRF}}},
  booktitle = {2023 {{IEEE}}/{{CVF International Conference}} on {{Computer Vision}} ({{ICCV}})},
  author = {Ramazzina, Andrea and Bijelic, Mario and Walz, Stefanie and Sanvito, Alessandro and Scheuble, Dominik and Heide, Felix},
  year = 2023,
  month = oct,
  pages = {17911--17922},
  issn = {2380-7504},
  doi = {10.1109/ICCV51070.2023.01646},
  urldate = {2026-10-01}
}

@incollection{seiskariGaussianSplattingMove2025,
  title = {Gaussian {{Splatting}} on the {{Move}}: {{Blur}} and {{Rolling Shutter Compensation}} for {{Natural Camera Motion}}},
  shorttitle = {Gaussian {{Splatting}} on the {{Move}}},
  booktitle = {Computer {{Vision}} -- {{ECCV}} 2024},
  author = {Seiskari, Otto and Ylilammi, Jerry and Kaatrasalo, Valtteri and Rantalankila, Pekka and Turkulainen, Matias and Kannala, Juho and Rahtu, Esa and Solin, Arno},
  editor = {Leonardis, Ale{\v s} and Ricci, Elisa and Roth, Stefan and Russakovsky, Olga and Sattler, Torsten and Varol, G{\"u}l},
  year = 2025,
  volume = {15129},
  pages = {160--177},
  publisher = {Springer Nature Switzerland},
  address = {Cham},
  doi = {10.1007/978-3-031-73209-6_10},
  urldate = {2026-10-01},
  isbn = {978-3-031-73208-9 978-3-031-73209-6}
}

@article{sethuramanSonarSplatNovelView2025,
  title = {{{SonarSplat}}: {{Novel View Synthesis}} of {{Imaging Sonar}} via {{Gaussian Splatting}}},
  shorttitle = {{{SonarSplat}}},
  author = {Sethuraman, Advaith V. and Rucker, Max and Bagoren, Onur and Kung, Pou-Chun and Amutha, Nibarkavi N.B. and Skinner, Katherine A.},
  year = 2025,
  month = dec,
  journal = {IEEE Robotics and Automation Letters},
  volume = {10},
  number = {12},
  pages = {13312--13319},
  issn = {2377-3766},
  doi = {10.1109/LRA.2025.3627089},
  urldate = {2026-10-01}
}

@inproceedings{taoLiDARNeRFNovelLiDAR2024,
  title = {{{LiDAR-NeRF}}: {{Novel LiDAR View Synthesis}} via {{Neural Radiance Fields}}},
  shorttitle = {{{LiDAR-NeRF}}},
  booktitle = {Proceedings of the 32nd {{ACM International Conference}} on {{Multimedia}}},
  author = {Tao, Tang and Gao, Longfei and Wang, Guangrun and Lao, Yixing and Chen, Peng and Zhao, Hengshuang and Hao, Dayang and Liang, Xiaodan and Salzmann, Mathieu and Yu, Kaicheng},
  year = 2024,
  month = oct,
  series = {{{MM}} '24},
  pages = {390--398},
  publisher = {Association for Computing Machinery},
  address = {New York, NY, USA},
  doi = {10.1145/3664647.3681482},
  urldate = {2026-10-01},
  isbn = {979-8-4007-0686-8}
}

@inproceedings{tonderskiNeuRADNeuralRendering2024a,
  title = {{{NeuRAD}}: {{Neural Rendering}} for {{Autonomous Driving}}},
  shorttitle = {{{NeuRAD}}},
  booktitle = {2024 {{IEEE}}/{{CVF Conference}} on {{Computer Vision}} and {{Pattern Recognition}} ({{CVPR}})},
  author = {Tonderski, Adam and Lindstr{\"o}m, Carl and Hess, Georg and Ljungbergh, William and Svensson, Lennart and Petersson, Christoffer},
  year = 2024,
  month = jun,
  pages = {14895--14904},
  issn = {2575-7075},
  doi = {10.1109/CVPR52733.2024.01411},
  urldate = {2026-09-30}
}

@inproceedings{wangBADNeRFBundleAdjusted2023,
  title = {{{BAD-NeRF}}: {{Bundle Adjusted Deblur Neural Radiance Fields}}},
  shorttitle = {{{BAD-NeRF}}},
  booktitle = {2023 {{IEEE}}/{{CVF Conference}} on {{Computer Vision}} and {{Pattern Recognition}} ({{CVPR}})},
  author = {Wang, Peng and Zhao, Lingzhe and Ma, Ruijie and Liu, Peidong},
  year = 2023,
  month = jun,
  pages = {4170--4179},
  issn = {2575-7075},
  doi = {10.1109/CVPR52729.2023.00406},
  urldate = {2026-10-01}
}

@article{wangImageQualityAssessment2004,
  title = {Image Quality Assessment: From Error Visibility to Structural Similarity},
  shorttitle = {Image Quality Assessment},
  author = {Wang, Zhou and Bovik, A.C. and Sheikh, H.R. and Simoncelli, E.P.},
  year = 2004,
  month = apr,
  journal = {IEEE Transactions on Image Processing},
  volume = {13},
  number = {4},
  pages = {600--612},
  issn = {1941-0042},
  doi = {10.1109/TIP.2003.819861},
  urldate = {2026-10-01}
}

@inproceedings{wuDynamicLiDARReSimulation2024,
  title = {Dynamic {{LiDAR Re-Simulation Using Compositional Neural Fields}}},
  booktitle = {2024 {{IEEE}}/{{CVF Conference}} on {{Computer Vision}} and {{Pattern Recognition}} ({{CVPR}})},
  author = {Wu, Hanfeng and Zuo, Xingxing and Leutenegger, Stefan and Litany, Or and Schindler, Konrad and Huang, Shengyu},
  year = 2024,
  month = jun,
  pages = {19988--19998},
  issn = {2575-7075},
  doi = {10.1109/CVPR52733.2024.01889},
  urldate = {2026-10-01}
}

@article{yangNoiseRemovalFMCW2023,
  title = {{Noise Removal of FMCW Scanning Radar for Single Sensor Performance Improvement in Autonomous Driving}},
  author = {Yang, Wooseong and Jeon, Myung-Hwan and Kim, Ayoung},
  year = 2023,
  month = sep,
  journal = {Journal of Korea Robotics Society},
  volume = {18},
  number = {3},
  pages = {271--280},
  issn = {1975-6291, 2287-3961},
  doi = {10.7746/jkros.2023.18.3.271},
  urldate = {2026-10-22}
}

@inproceedings{yangSeaSplatRepresentingUnderwater2025,
  title = {{{SeaSplat}}: {{Representing Underwater Scenes}} with {{3D Gaussian Splatting}} and a {{Physically Grounded Image Formation Model}}},
  shorttitle = {{{SeaSplat}}},
  booktitle = {2025 {{IEEE International Conference}} on {{Robotics}} and {{Automation}} ({{ICRA}})},
  author = {Yang, Daniel and Leonard, John J. and Girdhar, Yogesh},
  year = 2025,
  month = may,
  pages = {7632--7638},
  doi = {10.1109/ICRA55743.2025.11128502},
  urldate = {2026-10-01}
}

@inproceedings{yangUniSimNeuralClosedLoop2023b,
  title = {{{UniSim}}: {{A Neural Closed-Loop Sensor Simulator}}},
  shorttitle = {{{UniSim}}},
  booktitle = {2023 {{IEEE}}/{{CVF Conference}} on {{Computer Vision}} and {{Pattern Recognition}} ({{CVPR}})},
  author = {Yang, Ze and Chen, Yun and Wang, Jingkang and Manivasagam, Sivabalan and Ma, Wei-Chiu and Yang, Anqi Joyce and Urtasun, Raquel},
  year = 2023,
  month = jun,
  pages = {1389--1399},
  issn = {2575-7075},
  doi = {10.1109/CVPR52729.2023.00140},
  urldate = {2026-09-30}
}

@incollection{yanStreetGaussiansModeling2025,
  title = {Street {{Gaussians}}: {{Modeling Dynamic Urban Scenes}} with {{Gaussian Splatting}}},
  shorttitle = {Street {{Gaussians}}},
  booktitle = {Computer {{Vision}} -- {{ECCV}} 2024},
  author = {Yan, Yunzhi and Lin, Haotong and Zhou, Chenxu and Wang, Weijie and Sun, Haiyang and Zhan, Kun and Lang, Xianpeng and Zhou, Xiaowei and Peng, Sida},
  editor = {Leonardis, Ale{\v s} and Ricci, Elisa and Roth, Stefan and Russakovsky, Olga and Sattler, Torsten and Varol, G{\"u}l},
  year = 2025,
  volume = {15131},
  pages = {156--173},
  publisher = {Springer Nature Switzerland},
  address = {Cham},
  doi = {10.1007/978-3-031-73464-9_10},
  urldate = {2026-10-01},
  isbn = {978-3-031-73463-2 978-3-031-73464-9}
}

@article{zhangNeRFactorNeuralFactorization2021,
  title = {{{NeRFactor}}: Neural Factorization of Shape and Reflectance under an Unknown Illumination},
  shorttitle = {{{NeRFactor}}},
  author = {Zhang, Xiuming and Srinivasan, Pratul P. and Deng, Boyang and Debevec, Paul and Freeman, William T. and Barron, Jonathan T.},
  year = 2021,
  month = dec,
  journal = {ACM Transactions on Graphics (TOG)},
  volume = {40},
  number = {6},
  pages = {237:1--237:18},
  issn = {0730-0301},
  doi = {10.1145/3478513.3480496},
  urldate = {2026-10-01}
}

@inproceedings{zhangRF4DNeuralRadar2026,
  title = {{{RF4D}}:{{Neural Radar Fields}} for {{Novel View Synthesis}} in {{Outdoor Dynamic Scenes}}},
  shorttitle = {{{RF4D}}},
  booktitle = {Proceedings of the {{IEEE}}/{{CVF Conference}} on {{Computer Vision}} and {{Pattern Recognition}}},
  author = {Zhang, Jiarui and Li, Zhihao and Wang, Chong and Wen, Bihan},
  year = 2026,
  pages = {15387--15397},
  urldate = {2026-09-30}
}

@article{zhangScanDenoisingNormal2023a,
  title = {Scan {{Denoising}} and {{Normal Distribution Transform}} for {{Accurate Radar Odometry}} and {{Positioning}}},
  author = {Zhang, Rongxi and Zhang, Yuanhui and Fu, Duo and Liu, Kang},
  year = 2023,
  month = mar,
  journal = {IEEE Robotics and Automation Letters},
  volume = {8},
  number = {3},
  pages = {1199--1206},
  issn = {2377-3766},
  doi = {10.1109/LRA.2023.3236570}
}

@inproceedings{zhangUnreasonableEffectivenessDeep2018,
  title = {The {{Unreasonable Effectiveness}} of {{Deep Features}} as a {{Perceptual Metric}}},
  booktitle = {2018 {{IEEE}}/{{CVF Conference}} on {{Computer Vision}} and {{Pattern Recognition}}},
  author = {Zhang, Richard and Isola, Phillip and Efros, Alexei A. and Shechtman, Eli and Wang, Oliver},
  year = 2018,
  month = jun,
  pages = {586--595},
  issn = {2575-7075},
  doi = {10.1109/CVPR.2018.00068},
  urldate = {2026-10-01}
}

@inproceedings{zhengLiDAR4DDynamicNeural2024a,
  title = {{{LiDAR4D}}: {{Dynamic Neural Fields}} for {{Novel Space-Time View LiDAR Synthesis}}},
  shorttitle = {{{LiDAR4D}}},
  booktitle = {2024 {{IEEE}}/{{CVF Conference}} on {{Computer Vision}} and {{Pattern Recognition}} ({{CVPR}})},
  author = {Zheng, Zehan and Lu, Fan and Xue, Weiyi and Chen, Guang and Jiang, Changjun},
  year = 2024,
  month = jun,
  pages = {5145--5154},
  issn = {2575-7075},
  doi = {10.1109/CVPR52733.2024.00492},
  urldate = {2026-09-30}
}

@inproceedings{zhouLiDARRTGaussianbasedRay2025,
  title = {{{LiDAR-RT}}: {{Gaussian}}-Based {{Ray Tracing}} for {{Dynamic LiDAR Re}}-Simulation},
  shorttitle = {{{LiDAR-RT}}},
  booktitle = {2025 {{IEEE}}/{{CVF Conference}} on {{Computer Vision}} and {{Pattern Recognition}} ({{CVPR}})},
  author = {Zhou, Chenxu and Fu, Lvchang and Peng, Sida and Yan, Yunzhi and Zhang, Zhanhua and Chen, Yong and Xia, Jiazhi and Zhou, Xiaowei},
  year = 2025,
  month = jun,
  pages = {1538--1548},
  issn = {2575-7075},
  doi = {10.1109/CVPR52734.2025.00151},
  urldate = {2026-10-01}
}
